\documentclass{article} % For LaTeX2e
\usepackage{iclr2027_conference,times}

\usepackage{amsmath,amsfonts,bm}

\def\eqref#1{equation~\ref{#1}}
\def\1{\bm{1}}

\DeclareMathAlphabet{\mathsfit}{\encodingdefault}{\sfdefault}{m}{sl}
\SetMathAlphabet{\mathsfit}{bold}{\encodingdefault}{\sfdefault}{bx}{n}

\newcommand{\E}{\mathbb{E}}

\newcommand{\R}{\mathbb{R}}

\usepackage{hyperref}
\usepackage{url}

\usepackage{graphicx}
\usepackage{enumitem}
\usepackage{amsmath,amssymb,amsthm,bm}
\usepackage{algorithm}
\usepackage{algorithmic}
\usepackage{graphicx,booktabs,xcolor,multirow}
\usepackage{enumitem}
\usepackage{wrapfig}
\usepackage{microtype}

\newif\ifrevmark \revmarkfalse
\DeclareRobustCommand{\rev}[2]{\ifrevmark{\color{blue}#2}\textsuperscript{\tiny\color{cyan}[#1]}\else#2\fi}
\newcommand{\revcolor}{\ifrevmark\color{blue}\fi}
\newtheorem{proposition}{Proposition}
\newtheorem{theorem}{Theorem}

\newtheorem{assumption}{Assumption}

\newcommand{\risk}{\mathcal{R}}
\newcommand{\erisk}{\widehat{\mathcal{R}}}
\newcommand{\Hyp}{\mathcal{H}}
\newcommand{\Sspan}{\mathcal{S}}
\newcommand{\Qspan}{\mathcal{Q}_t}
\newcommand{\Wspan}{\mathcal{W}_t}

\newcommand{\ip}[2]{\left\langle #1,\, #2 \right\rangle_{F}}
\newcommand{\norm}[1]{\left\lVert #1 \right\rVert_{F}}
\newcommand{\best}[1]{\textbf{#1}}

 \AtBeginDocument{\renewcommand{\eqref}[1]{\textup{(\ref{#1})}}}
\AtBeginDocument{%
  \addtolength{\abovedisplayskip}{-1.5mm}
  \addtolength{\belowdisplayskip}{-1.5mm}
  \addtolength{\abovedisplayshortskip}{-1.5mm}
  \addtolength{\belowdisplayshortskip}{-1.5mm}
}

\title{COLORS: Continual Learning with Consolidated Orthogonal LoRA Subspaces}
\author{%
\makebox[\textwidth][s]{Debabrata Mandal \hfill Zhihan Peng \hfill Praneeth Chakravarthula} \\[6pt]
\makebox[\textwidth][c]{\normalfont Department of Computer Science, University of North Carolina at Chapel Hill} \\
\makebox[\textwidth][c]{\normalfont \texttt{\{debman,zp59,cpk\}@cs.unc.edu}}
}

\newif\ifshowlatest
\showlatestfalse

\newcommand{\latestrev}[2]{%
  \ifshowlatest
    \textcolor{black}{#2}%
  \else
    #2%
  \fi
}

\iclrfinalcopy % Uncomment for camera-ready version, but NOT for submission.
\begin{document}

\maketitle

\begin{abstract}

We introduce Consolidated Orthogonal LoRA Subspaces (COLORS), a continual learning framework that enables foundational models to learn an expanding set of tasks while consolidating shared skills, with minimal parameter growth and without forgetting previously learned tasks.
COLORS makes no assumptions about task ordering and provably preserves previously learned tasks exactly. 
Under a cheaply verifiable incoherence condition between tasks, we further show that each new task can be learned to near-oracle quality.
Our approach addresses a growing challenge created by the widespread use of low-rank adapters (LoRAs):
while LoRAs make it easy to adapt foundation models to individual tasks, they provide no principled mechanism for organizing or consolidating knowledge across tasks.
Existing continual learning methods either repeatedly update a shared subspace, causing \textit{task drift}, or add new parameters for each new task, which increases model size and training costs as more tasks are learned. 
% COLORS instead uses orthogonal LoRA subspaces to avoid \textit{task drift} while keeping the parameter space fixed as the task set grows.
% COLORS instead organizes LoRA updates into orthogonal subspaces that preserve previously learned task solutions while consolidating reusable structures within a compact parameter budget, $3.5\times$ smaller than separate adapters.
 % COLORS instead organizes LoRA updates into orthogonal subspaces that \rev{Wske}{separate reusable from task-specific structure} while consolidating reusable structures within a compact parameter budget, $3.5\times$ smaller than separate adapters. 
 \latestrev{5byY}{
COLORS combines orthogonal residual learning with append-only
consolidation. Orthogonality separates reusable shared directions from task-specific residuals, while consolidation promotes shared structure without changing previously learned adapters, resulting in 3.5$\times$ less storage than separate adapters.}
 Across challenging image-to-image transformation task sets, including image restoration, we demonstrate that COLORS continually adapts multiple foundational-model backbones while often outperforming state-of-the-art continual learning methods in reconstruction quality.

\end{abstract}

\vspace{-7pt}
\section{Introduction and Background} 

\vspace{-5pt}

Continual learning aims to adapt a model to new tasks without \textit{catastrophically forgetting} those learned before \citep{mccloskey1989catastrophic}.
Unlike conventional finetuning, where learning a new task can interfere with and overwrite previously learned capabilities, continual learning must acquire new capabilities while retaining old ones.
% It differs from traditional finetuning approaches such as \textit{transfer learning}, which forgoes performance on the original task, and \textit{meta-learning}, which learns meta modules that generalize the learning process to new tasks with limited data \citep{finn2017maml}. 
Here, we consider a particularly strict setting where new tasks arrive sequentially, and once a task has been learned, its training data is no longer available for retraining or supervision.
This setting arises naturally when retaining past data is limited by privacy, storage, or operational constraints, for example, in healthcare applications.
% For example, healthcare applications may restrict the retention of past patient data, while autonomous systems can generate volumes of data that are impractical to store indefinitely.

Existing continual learning methods address this problem through data replay \citep{rebuffi2017icarl,shin2017continual}, regularization \citep{kirkpatrick2017ewc,li2017lwf}, gradient projection \citep{saha2021gpm,farajtabar2020ogd}, or parameter isolation \citep{rusu2016progressive}.
% Data replay \citep{rebuffi2017icarl,shin2017continual} requires retaining information from previous tasks and therefore does not apply to our strict setting.
% Regularization \citep{kirkpatrick2017ewc,li2017lwf} and gradient projection \citep{saha2021gpm,farajtabar2020ogd} can reduce interference between new and previously learned tasks, but they typically do not guarantee exact retention.
% Parameter isolation \citep{rusu2016progressive} prevents such interference by assigning separate parameters to different tasks, but it limits knowledge sharing across tasks and causes the parameter count to grow with the number of tasks.
Replay requires retaining past information; Regularization and gradient projection provide only approximate retention of previous tasks; and parameter isolation prevents interference between tasks but limits knowledge sharing and causes parameter counts to grow with the number of tasks.
This tension between knowledge sharing, interference, and parameter growth has become particularly important with the rise of foundation models  \citep{brown2020gpt,rombach2022ldm,esser2024sd3,brooks2024video} and low-rank adapters (LoRAs) \citep{hu2022lora}.\footnote{A detailed discussion of prior work is in the supplement.}

LoRAs enable efficient task-specific adaptation using small low-rank updates but inherit the same knowledge sharing--interference tradeoff.
% Keeping a separate LoRA for each task prevents knowledge sharing across tasks and causes the parameter count to grow, while combining tasks within a shared LoRA space can interfere with previously learned tasks.
Separate LoRAs prevent interference but cannot share knowledge and grow with the number of tasks, while shared LoRA spaces risk interfering with previous tasks.
% Existing continual LoRA methods inherit this tradeoff.
% Some provide only approximate protection from interference \citep{wang2023olora,liang2024inflora,yu2025fm}, while others repeatedly update shared subspaces and can cause previous tasks to drift \citep{kaushik2026share}.
Existing continual LoRA methods either provide only approximate protection \citep{wang2023olora,liang2024inflora,yu2025fm} or repeatedly update shared subspaces, causing previous tasks to drift \citep{kaushik2026share}.
What is missing is a way to continually \textit{consolidate} knowledge across LoRAs while guaranteeing that previously learned tasks remain unchanged.

    \begin{figure}[t]
    \nopagebreak
    \begin{center}
    %\framebox[4.0in]{\path{logo.png}} % Optional bounding box placeholder
    \includegraphics[width=\linewidth]{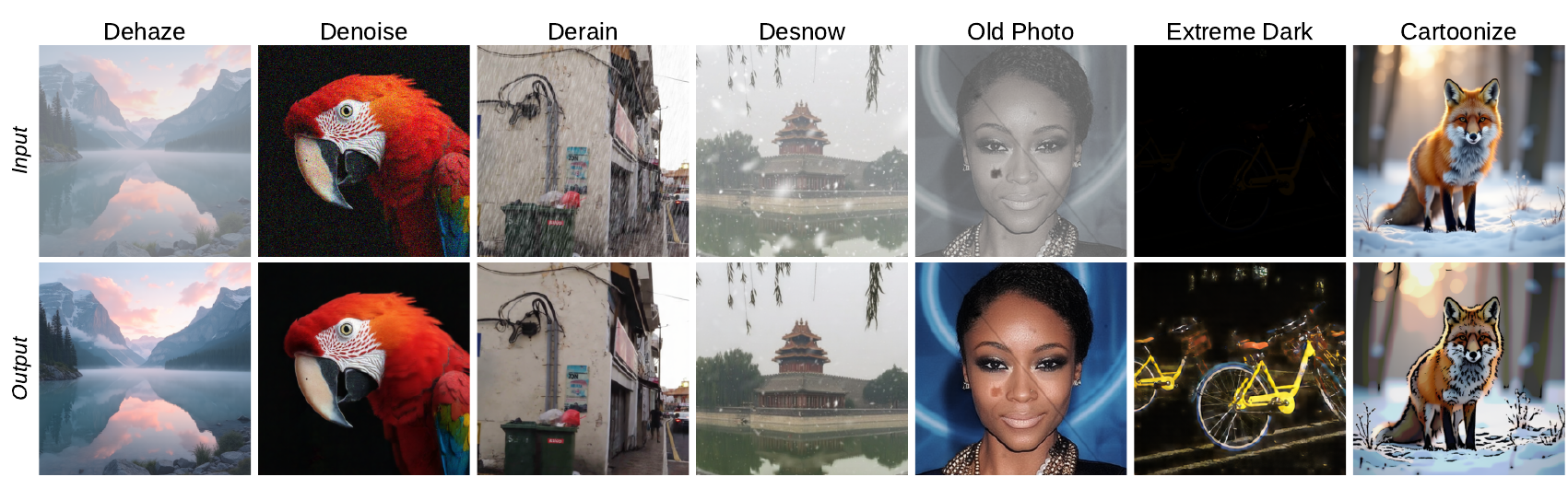}
    \end{center}
    \vspace{-5mm}
    \caption{\textit{Teaser}. We present COLORS, a continual learning framework  for low-rank adaptors used in finetuning foundational models with provably zero-forgetting and flat training cost across increasing tasks. Our method is evaluated upon a wide-range of image-to-image benchmarks such as image restoration tasks and also image stylization tasks such as \textit{cartoonization}.}
    \vspace{-4mm}
    \label{fig:teaser}
    \end{figure}

We introduce \textbf{Consolidated Orthogonal LoRA Subspaces (COLORS)}, a continual learning framework that \textit{reuses what is shared across tasks while keeping what is new orthogonal to what has already been learned}.
COLORS represents each task using a shared basis of orthonormal LoRA directions and a small task-specific residual.
As new tasks arrive, \textit{rank consolidation} promotes recurring residual structure into the shared basis while keeping the remaining residual orthogonal to previously learned directions.
Once learned, existing basis directions are never modified. 
Instead, new directions are appended to the basis, and previous tasks are re-expressed exactly in the new expanded basis representation.
% As a result, learning a new task does not change any previously learned task, making non-forgetting an exact property of COLORS, independent of the number or ordering of tasks.
This guarantees non-forgetting of previously learned tasks, independent of the task number or order.

We make consolidation efficient by using a rank-space factorization of the Gram--Schmidt operator, avoiding repeated orthogonalization in the full parameter space.
% and keeps the per-task training cost independent of the number of previously learned tasks.
% We also show that the only loss for a new task comes from its overlap with directions already committed to previous tasks.
% Under a verifiable incoherence condition, each new task can approach the quality of an independently trained oracle adapter.
We further show that new-task capacity depends on its overlap with directions committed to previous tasks: under a verifiable incoherence condition, each task can approach the quality of an independently trained oracle adapter.
% This condition can be estimated before continual training using inexpensive probe adapters, providing a practical test of how well a task set can be learned under exact non-forgetting.
We estimate this condition before training using inexpensive probe adapters.
Following prior adapter-based continual learning methods \citep{kaushik2026share,wang2023olora,liang2024inflora}, we evaluate COLORS on image tasks, where ground-truth and oracle models enable direct measurement of forgetting and new-task performance.
Our results demonstrate that across 16 image-restoration tasks, COLORS achieves within 0.15\,dB of a jointly trained oracle (24.12 vs.\ 24.27\,dB) with zero forgetting while maintaining a nearly constant
  training cost with growing tasks (3.2--3.7\,ms per layer from 2 to 32 stored tasks).
% On image restoration \citep{li2022airnet,potlapalli2023promptir,conde2024instructir}, COLORS preserves all previously learned tasks exactly while achieving XXX dB across N tasks, within XXX dB of the jointly trained oracle and outperforming prior continual learning methods by XXX dB.

% \input{sections/prior}

\vspace{-10pt}
\section{Method: COLORS} 
\label{sec:method}
% \subsection{Problem Setting} 
% \label{sec:setup}
\vspace{-5pt}
We consider tasks $t=1,2,\dots$ that arrive sequentially and share a frozen pretrained backbone network. 
Each task is learned from its own data as a low-rank adapter $D_t$, without access to data from previous tasks.
COLORS has three main components.
First, it represents each adapter using a common basis and a small task-specific residual.
Second, it trains each new residual orthogonal to previously learned directions to prevent interference \rev{Wske}{and to separate shared from task-specific structure}.
Third, it consolidates recurring residual structure into the common basis \rev{Wske}{by appending new directions,} without changing any previously learned adapter.
This allows the representation to share structure across tasks while preserving old tasks exactly.

% All tasks share a frozen pretrained backbone $f_\theta$.
% Each new task is learned using a low-rank adapter $D_t$ applied to a fixed set of target linear layers \citep{hu2022lora}.
% Once task $t$ is learned, its training data is discarded and never used again.
% The task-specific objective $\mathcal L_t$ can be arbitrary and uses only data from the current task.
% Most importantly, COLORS operates directly on the resulting adapter updates and does not depend on the form of $\mathcal{L}_t$.
% The image restoration instantiation used in all our experiments is described in Sec.~\ref{sec:implementation}. 

% Once task $t$ is learned, its training data is discarded and cannot be used again.
% At the same time, future learning must preserve the adapter represented for every previous task.
% We seek four properties for the framework:
%   \begin{enumerate}[leftmargin=1.4em,itemsep=1pt,topsep=2pt,parsep=0pt]
%     \item \textbf{Exact retention:} Learning new tasks does not change previously learned task adapters.
%     \item \textbf{Shared storage:} Structure common across tasks is stored once rather than repeated in every adapter.
%     \item \textbf{Interference-free task composition:} Any subset of stored tasks can be combined at inference time without cross-talk and retraining.
%     \item \textbf{Flat training cost:} The cost of training a new task does not grow with the task stream.
%   \end{enumerate}

\subsection{Shared-Residual Task Representation} 
\label{sec:representation}

LoRA adapters across related tasks often share directions in weight space \cite{kaushik2026share}.
Motivated by this, instead of storing each adapter separately, we store shared directions once in a common basis, while each task stores only its coefficients over this common basis and a private residual.

Consider a target layer with frozen weights $W_0\in\R^{o\times i}$, with $i$ input and $o$ output dimensions.
All target layers are handled independently in the same way.
After learning tasks $1\dots t-1$, we maintain a shared basis $\mathcal{S}=\{A_1,\dots,A_c\}$ of $c$ \emph{immutable} orthonormal rank-one directions, which we call \textit{atoms}:
\begin{equation}
% \mathcal{S}=\{A_1,\dots,A_c\},\qquad
A_j=u_j v_j^{\!\top},\quad \ip{A_j}{A_k}=\delta_{jk},
\label{eq:atoms}
\end{equation}
where $u_j\in\R^{o}$ and $v_j\in\R^{i}$ are unit vectors, $\ip{A}{B}=\operatorname{tr}(A^{\!\top}B)$ is the Frobenius inner product, and $\delta_{jk}$ is the Kronecker delta.
% Thus, different atoms are orthogonal ($\ip{A_j}{A_k}=0\; \forall \; j\neq k$) and each has unit Frobenius norm ($\ip{A_j}{A_j}=1$).
Each atom $A_j\in\R^{o\times i}$ therefore represents a rank-one direction in the layer's weight space.
\footnote{The atom count $c$ is independent of the task count $t$. 
The basis is initialized from task 1 and grows by at most one atom per task, up to $c_{\max}$ (Sec.~\ref{sec:consolidation}).}

We represent each task adapter $D_t$ by coefficients $\gamma_t\in\R^{c}$ over the shared basis and a private residual $R_t\in\R^{o\times i}$:
\begin{equation}
D_t \;=\; \underbrace{\textstyle\sum_{j=1}^{c}\gamma_{t,j}A_j}_{S\gamma_t \; (\text{shared})}\;+\;R_t,
\qquad
\ip{R_t}{A_j}=0\;\;\forall j,\qquad
\ip{R_t}{R_s}=0\;\;\forall s<t,
\label{eq:decomp}
\end{equation}
where $S\gamma_t$ denotes the shared directions.
Each task reuses shared directions through $\gamma_t$, while $R_t$ stores directions not represented by the shared basis or previous residuals.
This reconstructs $D_t$ up to the storage tolerance $\sqrt{\varepsilon}\!\approx\!3{\times}10^{-6}$. \rev{5byY,Wske}{The condition $\langle R_t,R_s\rangle_F=0$ for $s<t$ holds when $R_t$ is trained; later atom appends may introduce small mutual overlaps among stored residuals (App.~D.1).}

\begin{figure}[t]
    \nopagebreak
    \begin{center}
    %\framebox[4.0in]{\path{logo.png}} % Optional bounding box placeholder
    \includegraphics[width=\linewidth]{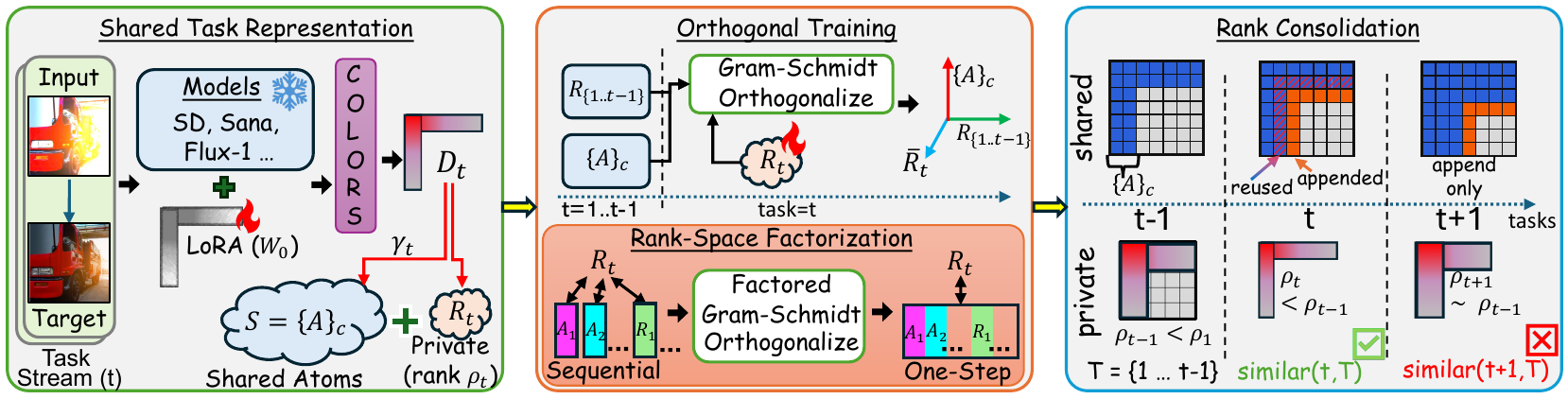}
    \end{center}
    \vspace{-5mm}
    \caption{\textit{Method Overview}. COLORS operates in three main stages. \textit{(i)} A shared task representation comprising of orthonormal components and a private task representation to store task specific learnable directions. \textit{(ii)} We employ orthogonality via the Gram-Schmidt process embedded during training time through an efficient rank-space factorization. \textit{(iii)} We perform an offline data free rank-consolidation after each task is learned to consolidate shared directions from private directions for each task.}
    \vspace{-4mm}
    \label{fig:overview}
    \end{figure}
% where $D_t$ is task $t$'s adapter for this layer, the update added to $W_0$ at deployment. 
% Eq.~\eqref{eq:decomp} holds exactly at every point up to the storage tolerance $\sqrt{\varepsilon}\!\approx\!3{\times}10^{-6}$. 

For efficiency, we store residuals in low-rank form, $R_t = B_t C_t$, with $B_t\in\mathbb{R}^{o\times\rho_t}$ and $C_t\in\mathbb{R}^{\rho_t\times i}$.
The residual rank $\rho_t$ is adapted as the shared basis grows (Sec.~\ref{sec:consolidation}).
Therefore, for an input $x\in\R^{i}$:
\begin{equation}
y = W_0 x + \alpha_t \big(\underbrace{U \big(\gamma_t \odot (Vx) \big)}_{S\gamma_t x \; (\text{shared})} + B_t(C_t\,x)\big),
\label{eq:forward}
\end{equation}
where $U=[u_1, \dots, u_c]\in\mathbb{R}^{o\times c}$, $V=[v_1, \dots, v_c]^\top \in\mathbb{R}^{c\times i}$, and $\odot$ denote the Hadamard product. 
This evaluates $y=W_0x+\alpha_tD_tx$ without forming $D_t$, and $\alpha_t$ controls adapter strength at inference; $\alpha_t = 1$ during training.

% The first term inside the brackets applies the shared component $S \gamma_t$, while the second applies the private residual $R_t$. 
% Therefore, the equation is simply the efficient factored form of $y = W_0x + \alpha_t D_t x$, where the scalar $\alpha_t$ controls the strength of task $t$ at inference time and is set to $1$ during training.
% Note that we never explicitly form the dense matrix $D_t$, but efficiently compute the shared part $S\gamma_t x$ via the low-rank matrix multiplications.
% The matrices $B_t \in \R^{o\times\rho_t}$ and $C_t \in \R^{\rho_t\times i}$ are the stored factors of $R_t$ with adaptive rank $\rho_t$ (Sec.~\ref{sec:consolidation}), and $\alpha_t$ is an inference-time mixing weight dialing restoration strength (set to 1 during training).

\vspace{-5pt}

\subsection{Orthogonal Residual Learning} 
\label{sec:factored}

When a new task $t$ arrives, the shared atoms are frozen, and
we train only its coefficients $\gamma_t \in \mathbb{R}^c$ and rank-$\rho_t$ residual factors $B_t$ and $C_t$.
To restrict the residual to new directions, we project it against the $m=c+t-1$ previously stored directions $\mathcal{E}=\{A_1..A_c, R_1..R_{t-1}\}$.
Let $e_1,\dots,e_m$ be their Gram--Schmidt orthogonalization. 
During each forward pass, we project the residual as:
  \begin{equation}
  \widetilde R_t \;=\; B_tC_t-\sum_{j=1}^{m}
  \frac{\ip{B_tC_t}{e_j}}{\norm{e_j}^2}\,e_j,
  \label{eq:gs}
  \end{equation}
% In simple terms, this removes every component of the new residual that lies along an existing direction. 
% Orthogonality is therefore strictly enforced by construction rather
% than encouraged through a soft loss penalty, like in prior works \citep{wang2023olora}. 
This enforces orthogonality by construction rather than through a soft penalty \citep{wang2023olora}.

\paragraph{Rank-space factorization.}
Directly evaluating Eq.~\eqref{eq:gs} is expensive because each $e_j\in\R^{o\times i}$.
% Computing the projection from Eq.~\eqref{eq:gs} directly in weight space is expensive.
% Each $e_j$ is an $o\times i$ matrix, even though the underlying adapters are low rank.
% Therefore, we avoid constructing dense matrices by performing the entire projection using their low-rank factors.
% A recursive formulation forms $\Theta(2^{m-1})$ such matrices for $m$ references. 
% 
% Our key observation is that every element of $\mathcal E$, as well as the training residual $R_t$, is in low-rank factored form. 
% Therefore, by expressing the reference adapter as $D_j=P_jQ_j$ with rank $r_j\!\ll\!\min(o,i)$, the Frobenius inner product between any two adapters can be computed directly from their $r_j\times r_j$  low-rank factors:
% and orthogonalized form $e_j$, all massive Frobenius inner products gracefully reduce to tiny
  % $r_j\times r_j$ Gram products:
Instead, all references are stored in low-rank form $D_j=P_jQ_j$, with rank $r_j\ll\min(o,i)$, allowing their Frobenius inner products to be computed as:
  \begin{equation}
  \ip{P_jQ_j}{P_kQ_k}
  =\operatorname{tr}\!\big(Q_j^{\phantom{\top}}\!Q_k^{\!\top}
  P_k^{\!\top}P_j^{\phantom{\top}}\big) =\mathbf{1}^{\!\top}\!\big[(P_j^{\!\top}P_k)\odot(Q_jQ_k^{\!\top})\big]\mathbf{1}.
  \label{eq:gram}
  \end{equation}
% Thus, the inner products in Eq.~\eqref{eq:gs} are computed without forming the full $o\times i$ weight updates.

Before each new task, we run Gram--Schmidt once on the cached $m\times m$ reference Gram matrix, producing a lower-triangular matrix $G\in\R^{m\times m}$ whose row $g_j$ expresses $e_j$ in the original references.
% The GS recursion runs once per stage over the cached $m\times m$
% % reference Gram matrix. 
% This produces a lower-triangular matrix $G\in\R^{m\times m}$ whose row $g_j$ expresses the orthogonalized direction $e_j$ as a linear combination of the original references. 
At each training step, we compute only the $m$
live inner products $z_j=\ip{B_tC_t}{D_j}$ using Eq.~\eqref{eq:gram}, and apply the projected residual directly in factored form:
\begin{equation}
\widetilde R_t\,x = B_tC_t\,x+\sum_{j=1}^{m}\kappa_j\,P_j(Q_j x),
\qquad \kappa^{\!\top}=-p^{\!\top}G,\;\;
p_j=\frac{g_j^{\!\top} z}{\norm{e_j}^2}.
\label{eq:factored}
\end{equation}
Here, $p$ gives the normalized overlaps with the orthogonalized directions, and $G$ maps them to coefficients $\kappa$ over the stored low-rank references.
% Here, $z\in\mathbb{R}^m$ contains the inner products between the new residual and the original references, while $p\in\mathbb{R}^m$ contains the corresponding normalized overlaps with the orthogonalized Gram--Schmidt directions. 
% The matrix $G$ maps these overlaps back to the original references, yielding $\kappa\in\mathbb{R}^m$, the projection coefficients applied to their stored low-rank factors.
% where $\kappa\in\R^{m}$ holds the projection coefficients over the stored reference factors. 
% Thus, this equation performs the same Gram--Schmidt projection as the full weight-space formulation \todo{Eq. 4?}, but without ever forming an $o\times i$ projection matrix.
Thus, Eq.~\eqref{eq:factored} implements Eq.~\eqref{eq:gs} without forming dense $o\times i$ projection matrices.

For a fixed rank $\rho_t$, the per-step cost is $O\big(\rho_t\,(o+i)\textstyle\sum_{j=1}^{m} r_j\big)$.
% which scales linearly with the total reference rank.
Consolidation (Sec.~\ref{sec:consolidation}) moves the recurring adapter structure into the shared basis and reduces later residual ranks toward a smaller floor $\rho_{\min}$, keeping this cost nearly flat in practice.
% Crucially, consolidation (Sec.~\ref{sec:consolidation}) keeps the sum $\sum_{j=1}^{m} r_j$ compact by collapsing later residual ranks to a floor $\rho_{\min}$,
% This ensures that the training cost stays flat as tasks accumulate. 
% During training task $t$,
Gradients flow only through $B_t$, $C_t$, and $\gamma_t$.

\subsection{Shared-Basis and Rank Consolidation} 
\label{sec:consolidation}
The initial basis is learned from task 1, which cannot reveal structure that recurs later in the stream.
We therefore identify recurring structure in subsequent residuals and promote it to the shared basis, allowing future tasks to reuse it through $\gamma_t$ with lower residual rank.

% Sec.~\ref{sec:representation} bootstraps the atom basis from task 1, yet a single task cannot reveal what a whole stream shares.
% Therefore, such structure initially remains in the task residuals and cannot be reused by future tasks.
% To avoid this, we identify recurring residual directions through consolidation and promote them into the shared basis.
% Future tasks can then reuse these directions through their coefficients $\gamma_t$, reducing the rank required for their residuals.

% Recurring structure first sits inside individual residuals, where
% Eq.~\eqref{eq:decomp} keeps it unreachable to other tasks. It is
% promoted into new appended atoms, and every later task then reaches it through $\gamma$ at no extra rank cost.

We initialize the basis using the top-$c_0$ singular pairs of task~1's adapter, storing the corresponding singular values as its coefficients.
% define the initial atoms $u_jv_j^{\!\top}$, with the corresponding singular values stored as task~1's coefficients. After each subsequent task $t$, we examine the residuals $R_1, \dots, R_t$ for recurring structure that should be added to $\mathcal{S}$. 
After each subsequent task $t$, we compute the mean residual $\bar R=\tfrac1t\sum_{s\le t}R_s$ and project its existing left atom directions $u_1 \dots u_c$ out of $\bar R$ via Gram--Schmidt.
The leading singular pair $(u,v)$ of the projected residual defines a 
% Since $u$ is orthogonal to every existing $u_j$ by construction, the 
candidate atom $uv^{\!\top}$ orthogonal to the existing basis. 
% 
% To decide if this candidate is worth storing in shared basis, we measure its \emph{explanatory power}, i.e., how much of the residual energy is captured by this candidate:
We measure how much residual energy it explains as:
\begin{equation}
e \;=\;\frac{\sum_{s\le t}\ip{R_s}{uv^{\!\top}}^{2}}
{\sum_{s\le t}\norm{R_s}^{2}}.
\label{eq:explained}
\end{equation}
Here, $e$ is the fraction of the residuals' total energy (squared norm) captured by projection onto the candidate direction.
If $e\ge\tau$ for a fixed threshold $\tau$ and atom
count $c<c_{\max}$, we \emph{append} the candidate to the shared basis as atom $A_{c+1}$ and move its component from each residual into the shared coefficients:
% Once a new atom is added, its component is moved from each residual into the corresponding shared coefficient:
\begin{equation}
\gamma_{s,c+1}\!\leftarrow\!\ip{R_s}{A_{c+1}},\qquad
R_s\!\leftarrow\!R_s-\gamma_{s,c+1}A_{c+1}.
\label{eq:reproject}
\end{equation}
This update makes every residual orthogonal to the newly added atom while leaving its stored adapter \emph{unchanged}. 
Already existing atoms are never modified.

% As the shared basis captures more recurring structure, less remains to be represented by later residuals. 
% We therefore adapt the residual rank using its singular-value spectrum.
% The next task's residual rank adapts to the current residual spectrum.
As consolidation captures more shared structure, we adapt the residual rank using its singular-value spectrum.
Let $r_\eta(R)$ be the smallest rank that retains
a fraction $\eta$ of $R$'s total squared singular-value energy. 
We set the rank for the next task as:
\begin{equation}
\rho_{t+1}=\operatorname{median}_{\text{layers}}\; r_\eta(R_t),
\;\;\text{clamped to } [\rho_{\min},\rho_t],
\label{eq:adaptive}
\end{equation}
where $\rho_{\min}$ is the rank floor.
Thus, the residual rank can decrease as more reusable structure is consolidated into the shared basis.
% 
% In practice, appended atoms capture much of the residual energy of subsequent tasks, while the adaptive rank quickly reaches its floor.
In our experiments, atoms promoted to the shared basis explain $25\%-99\%$ of subsequent residual energy, while the residual rank $\rho_t$ drops from 16 to 4 by the third task and remains at this floor, reducing subsequent storage and training cost.

% \begin{proposition}[Zero forgetting by construction]
% \label{prop:forget}
% Let $\widehat D_t=S\gamma_t+R_t$ be task $t$'s stored representation
% at any later point in the stream and $D_t$ its adapter as trained.
% Then $\norm{\widehat D_t-D_t}\le\sqrt{\varepsilon}\,\norm{D_t}$,
% where $\varepsilon$ is the one-time storage truncation budget
% ($10^{-11}$ in all runs), independent of the number of subsequent
% tasks, the number of consolidations, and their arrival order.
% Consolidation keeps rewriting the stored coordinates
% $(\gamma_t,R_t)$, yet the reconstructed adapter $\widehat D_t$ never
% moves. This is solely due to the invariance of
% Eq.~\eqref{eq:reproject}; the proof is elementary and moved to the
% supplement.
% \end{proposition}

\begin{proposition}[\textbf{Zero forgetting by construction}]
  \label{prop:forget}
  Let $\widehat D_t=S\gamma_t+R_t$ denote task $t$'s stored representation at any later point in the stream, and let $D_t$ be its adapter as originally learned.
  Then $\norm{\widehat D_t-D_t}\le(1+\nu_t)\sqrt{\varepsilon}\,\norm{D_t}$,
  where $\varepsilon$ is the storage truncation budget
  ($10^{-11}$ in all experiments) and $\nu_t$ is the number of atoms appended after task $t$.
  This bound is independent of the number of subsequent tasks, their arrival order, and consolidations.
  \end{proposition}

Consolidation may repeatedly change the stored coordinates
$(\gamma_t,R_t)$, but the reconstructed adapter $\widehat D_t$ remains unchanged. 
% This is solely due to the invariance of Eq.~\eqref{eq:reproject}; the elementary proof is deferred to the supplement.
The proof is provided in the supplement.

\section{When Can Orthogonal Learning Succeed? A Capacity Analysis}
  % \section{Capacity Under Orthogonal Learning}
  \label{sec:capacity}

  Zero forgetting imposes a strict constraint: new tasks cannot use residual directions already committed to prior tasks.
  Therefore, the central question is: \textit{Does enough capacity remain to learn new tasks?}
  % Does a model constrained this way retain the capacity to learn?
  We outline the core guarantee below and defer the full analysis, including the capacity bounds, lower bounds under task overlap, and formal proofs, to Appendix~\ref{supp:proofs}.

  \subsection{Learnability and the Incoherence Condition}
  \label{sec:incoherence}

  The success of orthogonal consolidation depends on a geometric property of the task sequence.
  Let $D_t^*$ be the optimal, unconstrained adapter for task $t$. Its \emph{private component} $E_t$ is the portion of these optimal weights that falls outside the shared atom span $\mathcal{S}$.\footnote{Note
  that $E_t$ is the oracle's theoretical private component, whereas $R_t$ is the private residual learned under our orthogonality constraint.}

  A task sequence is pairwise \emph{$\mu$-incoherent} if the normalized private components of any two tasks (for stored tasks, their learned residuals $R_s$) have an absolute cosine similarity of at most
  $\mu$.
    Intuitively, tasks may share substantial structure through the common basis, while their remaining private components overlap little.
    % specific optimal adjustments do not heavily overlap.
    %
    Highly coherent tasks (large $\mu$) compete for the same private directions, causing capacity loss (Theorem B, Appendix~\ref{supp:proofs}).
    Conversely, incoherent tasks (small $\mu$) have little private overlap, and this loss remains bounded.
  % , the constraint costs little. 
  % Each task learns fewer parameters, and accuracy drops by at most an amount that grows with $\mu$:

  \begin{theorem}[\textbf{Learning under incoherence}]
  \label{thm:main_upper}
  Assume a bounded, $L$-Lipschitz loss, normalized inputs and bounded adapters. Let $\hat{h}$ be the empirical risk minimizer over our constrained class using $S_t$ samples, and $h^*$ the unconstrained
  optimum.
  Let $\mathcal{Q}_t=\mathrm{span}\{R_s\}_{s<t}$ be the span blocked by earlier residuals, $K_t=\dim(\mathcal{S}\oplus\mathcal{Q}_t)$, and $G_t$ the Gram matrix of the normalized earlier residuals. If the task
  family is $\mu$-incoherent and the eigenvalue $\lambda_{\min}(G_t)>0$, then with high probability:
  \[
  \mathcal{R}(\hat{h}) - \mathcal{R}(h^*) \;\le\;
  \underbrace{\tilde{\mathcal O}\Big(\sqrt{\tfrac{c+\rho_t(o+i)}{S_t}}\Big)}_{\text{Estimation}}
  \;+\; \underbrace{L\Big(\tfrac{\mu\sqrt{K_t}}{\sqrt{\lambda_{\min}(G_t)}}\,
  \norm{E_t}+\mathrm{tail}_{\rho_t}\Big)}_{\text{Approximation}},
  \]
  where $\mathrm{tail}_{\rho_t}$ is the error of the best rank-$\rho_t$ approximation of the part of $D_t^*$ outside $\mathcal{S}\oplus\mathcal{Q}_t$.
  \end{theorem}

  This bound yields two practical insights. The \textbf{estimation term} dictates sample complexity: fitting only $c$ coefficients and a rank-$\rho_t$ residual requires far fewer samples than a full-rank
  update. The \textbf{approximation term} is the price of the orthogonality constraint: the ideal private update $E_t$ pointing into directions blocked by earlier tasks remains strictly out of reach.
  Incoherence keeps this blocked portion small, and a well-conditioned $G_t$ prevents compounding errors across tasks.
  (empirically, $\lambda_{\min}(G_t)\ge0.34$ in our measured task streams).

  % \begin{wrapfigure}{r}{0.48\linewidth}
  %   \vspace{-14pt}
  %   \centering
  %   \includegraphics[width=\linewidth]{example-image-a}
  %   \caption{The pre-flight certificate: A cheap probe measures task coherence before full training, predicting whether the orthogonality constraint will aid or bottleneck learning.}
  %   \label{fig:certflow}
  %   \vspace{-19pt}
  % \end{wrapfigure}
  This mirrors the ERM analysis of Share \citep{kaushik2026share} under similar assumption sets, but with a dual philosophy: their similarity condition requires tasks to be highly alike so one basis serves
  all, whereas our incoherence condition requires private parts to be distinct so every residual stays reachable.

  \subsection{Probing Task Sets Before Training}
  \label{sec:certificate}
  The theoretical bound relies on the true incoherence $\mu$, which is technically unknown before training. To estimate it, we introduce \emph{pre-flight probes}: before fully training task $t$, we train a
  throwaway rank-4 probe adapter for just 300 steps ($\sim$55s per GPU).

  Pairwise coherence among these probes serves as our score. This relies on \emph{probe-faithfulness}, the geometric property that early training directions reliably predict final converged geometry, which we prove for the linearized regime (Prop.~S3) and validate empirically in Sec.~\ref{supp:cert}. This score directly steers compute allocation. A low probe score indicates new private structure, justifying full-rank training. A high probe score warns that
  private directions are already taken: overlapping with \emph{locked} residuals provably forfeits capacity (Theorem B), while shared atom mass remains easily reachable. Such highly coherent tasks can
  therefore train safely at the rank floor $\rho_{\min}$ or reuse a stored adapter. Indeed, empirically two of the three real flagged tasks in Sec.~\ref{supp:cert} converged at $\rho_{\min}$ while adding a single new atom.
  Sec.~\ref{supp:cert} validates this across seeds and architectural backbones.

\section{Experiments}
\label{sec:results}
\vspace{-8pt}
\subsection{Implementation}
\label{sec:implementation} 
\vspace{-8pt}
\paragraph{Objective.} Our per-task loss must map an input image to a
paired target rather than generate from noise, since sampling from
noise would re-synthesize content and discard the input. We therefore
adopt the deterministic image-to-image bridge of \citet{liu2023i2sb}.
With paired latents $(x^{\mathrm{in}},x^{\mathrm{tgt}})$, a mixing
time $s\!\sim\!\mathcal U[0,1]$ and
$x_s=(1-s)\,x^{\mathrm{tgt}}+s\,x^{\mathrm{in}}$, the backbone
$f_\theta$ trains with the loss
\begin{equation}
\mathcal L_t=\mathbb E\,\big\lVert
f_\theta(x_s,\,s,\,\tau_t)-(x^{\mathrm{in}}-x^{\mathrm{tgt}})
\big\rVert_2^2,
\label{eq:loss}
\end{equation}
where $\tau_t$ is a per-task text prompt. Inference starts at the
input latent and integrates the learned direction toward the target
in 16 Euler steps. Every method trains this loss on identical data,
so all differences are attributable solely to adapters the continual learning method used.

\paragraph{Training.} Adaptation should leave the backbone's
interfaces intact while giving each task room to learn. Our low-rank adapters
therefore target every linear layer of the self-attention blocks,
while cross-attention stays untouched to preserve the text interface
for task selection. All methods use the AdamW optimizer \cite{loshchilov2019decoupled}
at learning rate $10^{-4}$ with gradient clipping 1.0, batch size 1
at an image resolution of $512$ trained for
15k to 40k steps per task over backbone \rev{5byY}{(matched budgets in Table~\ref{supp:tab:matched})}. Our configuration sets
$c_0=\rho_1\in\{16,32\}$ with the backbone width,
$c_{\max}\in\{24,48\}$ accordingly, and $\tau{=}0.1$,
$\eta{=}0.99$, $\rho_{\min}{=}4$ everywhere.

\paragraph{Models.} We evaluate our continual learning method not on a single model but on different families of foundational generative image backbones such as Sana-1600M, Sana-4.8B \cite{xie2025sana}, SD~1.5, SD3.5-Medium \cite{esser2024sd3} and FLUX.1-dev \cite{bfl2024flux} in
latent space and PixelGen \cite{ma2026pixelgen} in pixel space, spanning 0.9B to 12B
parameters. We also evaluate SANA-video for continual learning on videos.

\subsection{Image-to-Image Benchmarks}
\label{sec:tasks}

We evaluate our method on a diverse set of task streams. We therefore assemble 16 atomic restoration tasks following the task suite of UnSCAR \citep{mandal2026unscar}, and the tasks differ widely in nature. Furthermore, we also evaluate on diverse tasks beyond image restoration such as stylization. We also expand our evaluation suite to video restoration.

% Some tasks correct a corruption that leaves content intact while others must generate new content, and input image quality spans roughly 5 to above 30\,dB against the ground truth. This nesting is what makes retention
% directly measurable in Sec.~\ref{sec:results-scaling}. Heterogeneous
% streams then push past the restoration family with four stylization
% tasks and three unseen degradation families (Sec.~\ref{sec:diverse}). Per-task sources, dataset size, and splits are in the supplement.
\vspace{-10pt}

\begin{table}[htbp!]\centering\small
\caption{Ours (continual) against five all-in-one architectures
retrained \emph{jointly} on the same data \rev{yUhn}{(using their published codes, so architectures are compared on identical data)}, their non-continual upper
bound (per-task PSNR, dB, over all 8 tasks; additional metrics such as LPIPS/SSIM in the appendix). The
final column is the mean over the 8 tasks, jointly trained for them
and continual for ours.}
\label{tab:sota}
\begin{tabular*}{\linewidth}{@{\extracolsep{\fill}}lcccccccc|c}
\toprule
method & haze & rain & snow & drop & shadow & noise & deblur & expo.
& mean\\
\midrule
OneRestore & \best{28.0} & 30.2 & 26.4 & 18.1 & 21.5 & \best{30.2} & 28.5 & 21.2 & \best{25.5}\\
InstructIR & 26.7 & 30.3 & 26.6 & 15.9 & 17.8 & 25.8 & 29.1 & 19.9 & 24.0\\
MoCE-IR & 26.4 & 31.2 & 26.5 & 17.1 & 17.2 & 25.8 & 29.2 & 17.6 & 23.9\\
BioIR & 26.1 & 31.0 & 26.5 & 17.2 & 16.6 & 23.9 & 29.7 & 17.5 & 23.6\\
AdaIR & 26.9 & \best{31.3} & \best{27.2} & 16.8 & 17.3 & 27.0 & \best{30.1} & 18.3 & 24.4\\
\midrule
\best{ours (continual)} & 26.7 & 28.7 & 26.5 & \best{19.0} & \best{28.2}
& 26.7 & 27.0 & \best{21.4} & 25.0\\
\bottomrule
\end{tabular*}
\end{table}

\begin{figure}[t]
  \centering
  \includegraphics[width=\linewidth]{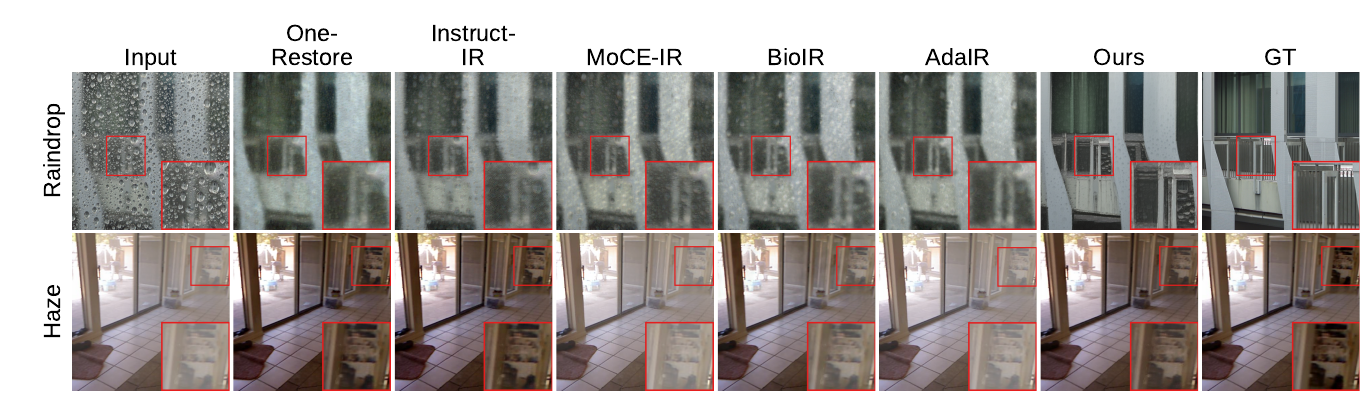}
  \vspace{-7mm}
  \caption{\textit{Qualitative Results on Restoration.} Our method \textit{(continual)} was compared with SOTA all-in-one restoration methods learned under the \textit{easier} joint learning setup for a fair comparison. }
  \vspace{-4mm}
  \label{fig:qual_allinone}
  \end{figure}

\paragraph{All-in-one Restoration} 
Table~\ref{tab:sota} compares our approach against unified architectures trained jointly on all data upfront. These baselines maintain a small edge on pure reconstruction tasks while we dominate global corrections like shadow removal and raindrop removal.

\begin{table}[htbp!]\centering\small
  \caption{Continual learning on Sana \cite{xie2025sana} as the stream grows from 4 to 16 tasks, reported as mean PSNR (dB) over the tasks seen so far. 
  % Each continual learning method is run from official implementation.
  Baseline methods use official implementation.
  Ours and the independent
  adapters use only the current task adapter. 
  % Prefix-sequential GS gives each task an orthogonal adapter without shared atoms, so task $k$ only works with adapters $1$ to $k$ switched on. 
  Prefix-sequential GS activates adapters $1:k$ for task $k$.
  O-LoRA
  \citep{wang2023olora} and InfLoRA \citep{liang2024inflora} keep all adapters active \rev{yUhn, Wske}{(without task-ID-based adapter selection)}. PCA-recompute denotes Share
  \citep{kaushik2026share}. The joint oracle trains on all tasks at
  once. The bottom rows repeat the stream on SD3.5-M.}
  \label{tab:main}
  \begin{tabular*}{\linewidth}{@{\extracolsep{\fill}}lcccc}
  \toprule
  Method & 4 tasks & 8 tasks & 12 tasks & 16 tasks\\
  \midrule
  \best{Ours} & 21.85 & \best{21.80} & \best{22.12} & 21.05\\
  Independent adapters & 21.73 & 21.63 & 21.97 & 20.66\\
  Prefix-sequential GS & 21.66 & 21.67 & 22.01 & 20.85\\
  PCA-recompute & \best{21.88} & 21.71 & 22.05 & \best{21.14}\\
  O-LoRA & 17.70 & 14.91 & 14.88 & 9.80\\
  InfLoRA & 16.87 & 14.89 & 15.13 & 9.89\\
  Naive sequential & 17.26 & 17.26 & 12.96 & 8.02\\
  Joint oracle & 21.65 & 20.97 & 21.20 & 20.06\\
  Degraded input & 17.28 & 19.85 & 21.82 & 18.67\\
  \midrule
  \multicolumn{5}{@{}l}{\emph{SD3.5-M flagship stream:}}\\
  Ours & 26.09 & 25.67 & 25.52 & 24.12\\
  Naive sequential & 18.24 & 17.37 & 11.48 & 6.98\\
  \bottomrule
  \end{tabular*}
  \vspace{-4mm}
  \end{table}

% Table~\ref{tab:main} evaluates continual mechanisms against the jointly trained oracle on the 16 task stream. Our continual average lands inside the jointly trained performance bracket while baseline unified models collapse completely under sequential learning. We outperform both isolated adapters and the joint oracle which proves that sharing increases representational capacity. Every task leverages the shared subspace alongside a private residual giving it a structural advantage neither baseline possesses. The flagship SD3.5 model pushes this boundary further to reach 24.12 dB.

Table~\ref{tab:main} tracks quality as the stream grows from 4 to 16
  tasks. Methods that deploy every stored adapter at once, and naive
  sequential fine-tuning, fall to 8 to 10\,dB by 16 tasks. \rev{yUhn, Wske}{Given the task ID, O-LoRA and InfLoRA still trail ours (Table~\ref{supp:tab:taskid}).} Ours stays
  level at 21 to 22\,dB and ends above both the independent adapters and
  the Sana joint oracle, which sees all data up front. 
  % The rows that
  % match our quality each pay for it elsewhere. Independent adapters share
  % nothing and store $3.5\times$ more parameters, the prefix-sequential
  % chain slows with every task, and PCA-recompute gets there by rewriting
  % tasks it has already stored (Fig.~\ref{fig:curves}.d). Ours is the only
  % row that keeps top quality with no forgetting, flat training cost and
  % base-model inference. 
  \latestrev{5byY}{
Independent adapters provide a strong quality reference since
each task is trained without constraints from earlier tasks.
COLORS achieves comparable quality while sharing knowledge
and using 3.5$\times$ less storage on SD3.5 (Fig.~10d).
Prefix-sequential GS slows as tasks accumulate, while
PCA-recompute rewrites previously stored adapters (Fig.~6d).
COLORS combines exact retention, nearly flat training cost,
and base-model inference speed.
}
  On SD3.5 the same recipe reaches 24.12\,dB,
  within 0.15\,dB of its joint oracle.

\begin{figure}[t]
  \centering
  \includegraphics[width=\linewidth]{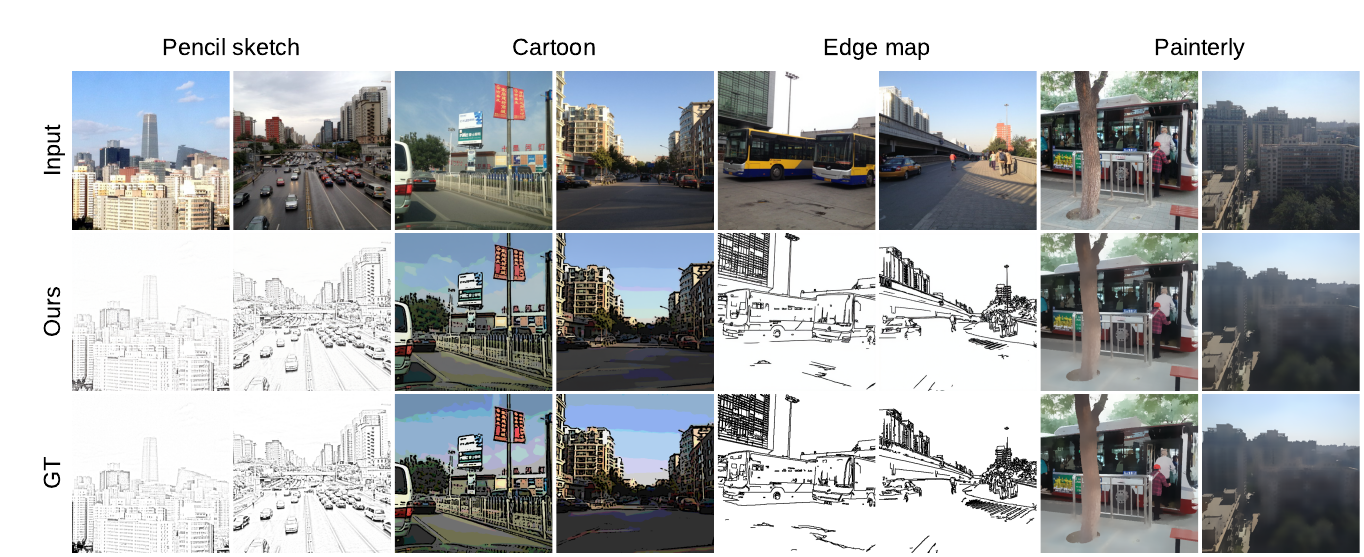}
  \vspace{-7mm}
  \caption{\textit{Generalization to diverse tasks.} Our method, continually trained on eight restoration and four style tasks, generalizes to diverse image stylization tasks. 
  Compared to SOTA continual learning methods \cite{kaushik2026share}, COLORS shows no task drift (Fig. \ref{fig:curves}) and requires substantially less training cost  (Fig. \ref{fig:memory}).
  % Our method performs on par with SOTA continual learning methods such as Share \cite{kaushik2026share} at a fraction of the training cost (Sec. \ref{fig:priors}) and zero task drift (Fig. \ref{fig:curves}).
  }
  \vspace{-4mm}
  \label{fig:qual_diverse}
  \end{figure}

\paragraph{Diverse Tasks and Domain Generalization:} Our method is not limited to restoration. We add four style tasks after the eight restoration tasks: cartoonization, pencil sketch, edge map, and painterly. Each trains to $20.7$--$32.5$\,dB (Fig. \ref{fig:qual_diverse}), and every earlier restoration adapter stays identical. We also apply COLORS to video, learning five real video benchmarks in sequence with temporally consistent outputs (see Appendix). 
\begin{wrapfigure}{r}{0.36\linewidth}
  \vspace{0pt}
  \centering
  \includegraphics[width=\linewidth]{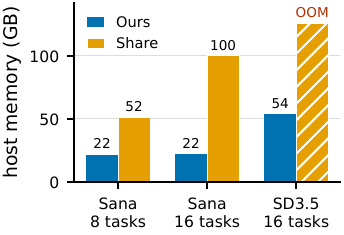}
  \vspace{-16pt}
  \caption{Peak host memory in training. Share runs out of memory (OOM)
  on SD3.5.}
  \label{fig:memory}
  \vspace{-12pt}
  \end{wrapfigure}

  \begin{figure}[htbp!]
  \centering
  \includegraphics[width=\linewidth]{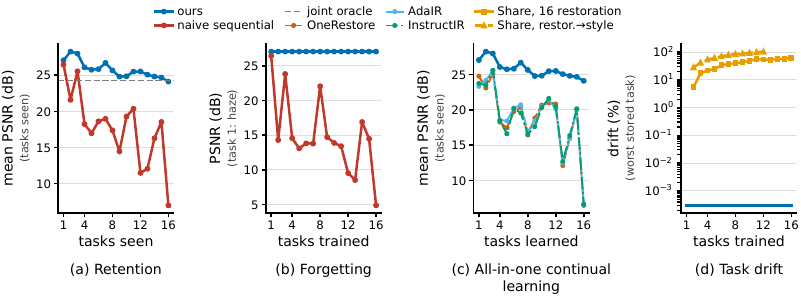}
  \vspace{-7mm}
  \caption{\textit{Retention on the 16-task stream.} (a) Mean PSNR over tasks
  seen (SD3.5). (b) First-task PSNR after each later task. (c) All-in-one
  models trained sequentially. (d) Largest change of any stored task
  since storage. Ours stays near flat in every panel.}
  \vspace{-2mm}
  \label{fig:curves}
  \end{figure}

\subsection{Task Retention and Performance Drift} Figure~\ref{fig:curves} shows the true cost of sequential learning.
  Naive sequential training overwrites what it learned before, so the
  first task falls from 26.5\,dB to 4.9\,dB by the end of the stream (b).
  All-in-one models fare no better (c). All five forget in the same
  pattern, which points to the methods being sensitive to the task order rather than the model architecture as the driver. Share keeps quality longer but silently rewrites its stored tasks, which drift by up to 104\% (d). Our method stays flat by construction. Every task keeps its arrival quality, the mean tracks the joint oracle within 0.2\,dB (a), and stored adapters never move beyond numerical precision.

\begin{table}[t]\centering\small
  \caption{Consolidating 16 public FLUX.1-dev adapters at increasing
  storage budgets. 
  % Top: mean error of the stored adapters at the end of the stream (\%). 
  Top: final mean adapter storage error (\%)
  Bottom: adapter drift after storage (\%)
  % Bottom: drift, how much each adapter changed after it was stored (\%). 
  The one-shot optimum is the best error reachable if
  all 16 adapters were known in advance and compressed together. Exact counts are in the supplement.}
  \label{tab:zoo}
  \begin{tabular*}{\linewidth}{@{\extracolsep{\fill}}lccccc}
  \toprule
  & \multicolumn{5}{c}{storage budget}\\
  \cmidrule(lr){2-6}
  method & 0.18G & 0.34G & 0.77G & 1.06G & 1.5G\\
  \midrule
  \multicolumn{6}{@{}l}{\emph{stored-adapter error (\%):}}\\
  one-shot optimum & 22.2 & 13.6 & 5.2 & 3.3 & 1.8\\
  Share & 54.8 & 34.1 & 18.1 & 13.9 & 9.5\\
  \best{ours} & \best{34.4} & \best{22.7} & \best{6.4} & \best{4.7} & \best{2.2}\\
  \midrule
  \multicolumn{6}{@{}l}{\emph{drift (\%):}}\\
  Share & 52.0 & 43.1 & 28.3 & 21.4 & 13.4\\
  \best{ours} & \best{0} & \best{0} & \best{0} & \best{0} & \best{0}\\
  \bottomrule
  \end{tabular*}
  \vspace{-4mm}
  \end{table}

\subsection{Consolidating Pretrained Adapters}
\label{sec:zoo}

\begin{figure}[htbp!]
  \centering
  \includegraphics[width=\linewidth]{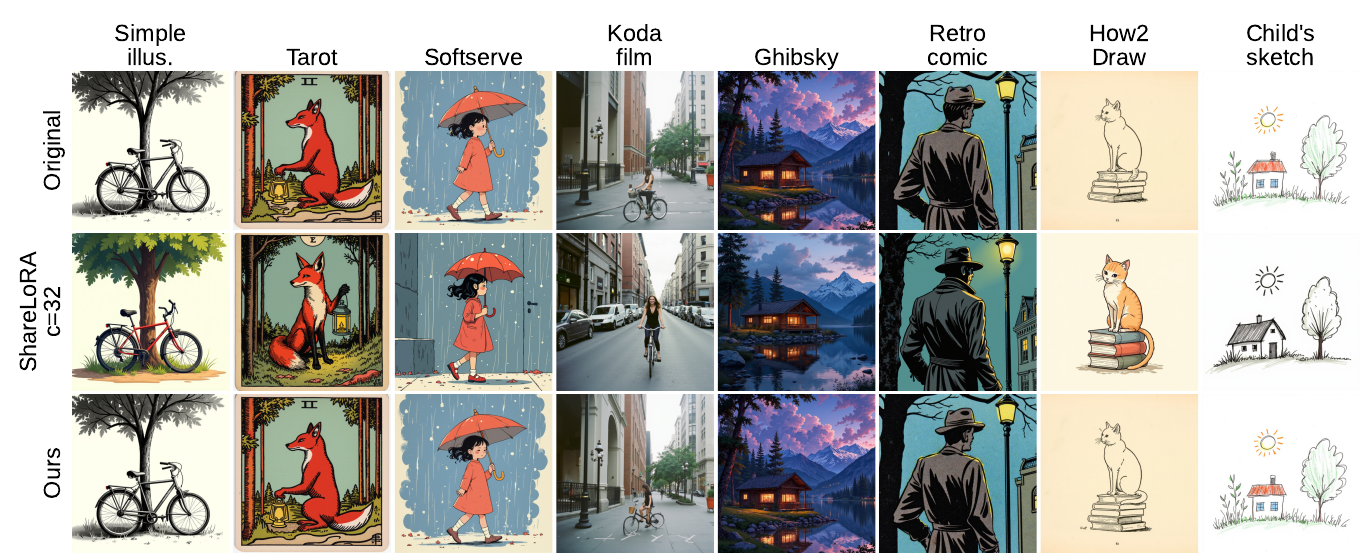}
  \vspace{-7mm}
  \caption{\textit{Consolidating public FLUX.1-dev adapters.} Each column shows one of the 16 HuggingFace adapters, rendered with the same prompt and seed
  from the original adapter (top) and from its consolidated version after
  all 16 are stored. Share \cite{kaushik2026share} at its default budget ($c{=}32$) alters
  colors, objects and style. Ours reproduces the original.}
  \vspace{-7mm}
  \label{fig:zoo_consolidation}
  \end{figure}

Consolidation also works on adapters we did not train. We consolidate
  16 public FLUX.1-dev generation adapters from HuggingFace one at a
  time, with no training. Table~\ref{tab:zoo} sweeps the storage budget.
  At full budget we come within 0.4 points of the one-shot optimum, which
  sees every adapter up front, at $2.2\%$ error and zero drift. Share instead degrades
  adapters after storing them, because each basis update rewrites
  earlier weights. At its default budget it ends at $54.8\%$ error, of
  which $52.0\%$ appeared after storage. At our budget Share reaches
  $9.5\%$, yet its first adapter still decays from $0.5\%$ to $35.3\%$.
  We reach $6.4\%$ with half that budget. Figure~\ref{fig:zoo_consolidation}
  shows the effect on generation, and the remaining adapters and exact
  parameter counts are in the supplement (Sec.~\ref{supp:zoo}).

% 1. All-in-one restoration comparison

  % 2. New task families (stylization)

  % 3. Post-hoc consolidation of public adapters

  % 4. Retention, forgetting and drift curves

  % 5. Controllability sweep
  \begin{figure}[t]
  \centering
  \includegraphics[width=\linewidth]{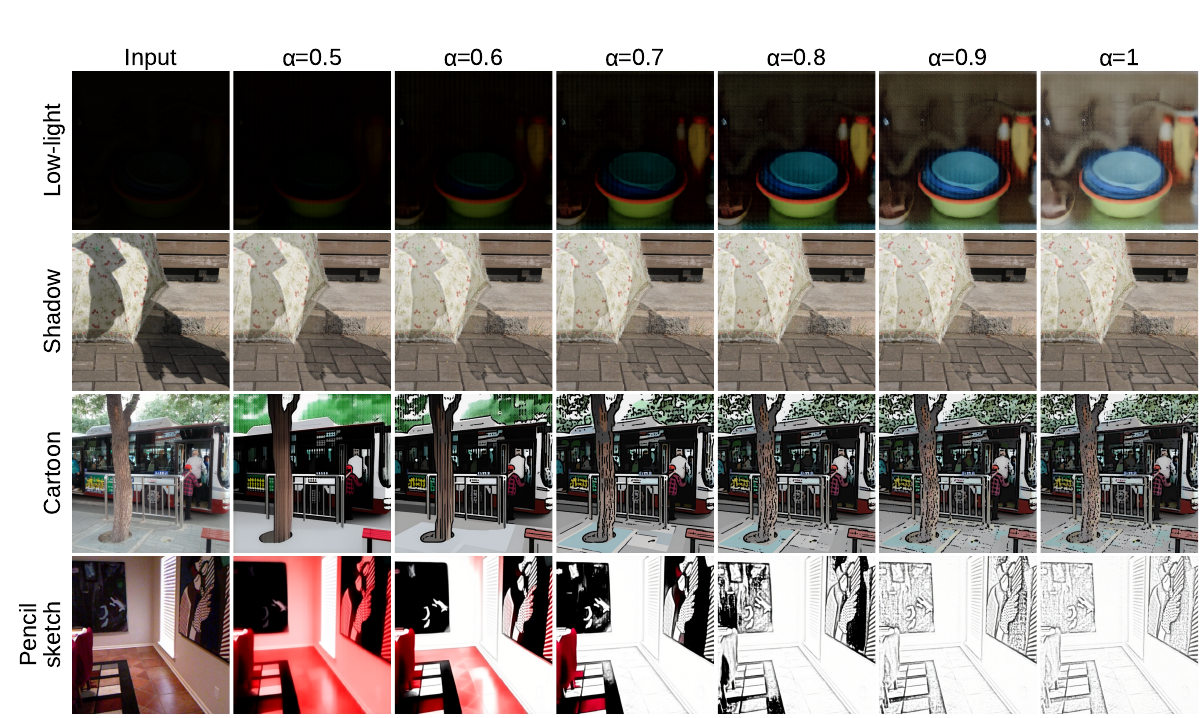}
  \vspace{-6mm}
  \caption{\textit{Per-task strength control on SD3.5.} Each row scales one
  task's stored adapter by $\alpha$, from half strength to the full
  trained adapter at $\alpha{=}1$. Restoration (low-light) and
  stylization (pencil sketch) strengthen smoothly as $\alpha$
  grows.}
  \vspace{-4mm}
  \label{fig:alpha_sweeps}
  \end{figure}

% \subsection{Task Domain Generalization} Application to video tasks as well

\section{Discussion and Limitations}
 We provide additional analyses in the supplement, including
   % To keep the main paper focused, we moved three supporting studies to the supplement: the
    full validation of the pre-flight probes
    (Sec.~\ref{supp:cert}), ablations on adaptive rank, seeds, and task
    order (Sec.~\ref{supp:ablations}), and an analysis of
    per-task restoration strength control (Sec.~\ref{supp:control}).
    Each task's restoration strength can also be dialed (zero-shot) at inference by
    scaling its adapter with $\alpha$ (Fig.~\ref{fig:alpha_sweeps} and
    Sec.~\ref{supp:control}).
    The main limitation of our approach follows directly from the exact non-forgetting.
    % Our approach has one main limitation. 
    A new task can freely reuse shared atoms but cannot access directions stored exclusively in an
    earlier task's private residual.
    As a result, a near-duplicate of an earlier
    task may lose part of its achievable gain.
    However, we find this case to be rare in practice:
    none of the 120 natural task pairs we evaluate shows duplicate-level overlap, and the pre-flight probe identifies such cases before training (Table~\ref{supp:tab:certbattery}). Another limitation is that the task must be specified at inference, through the prompt or the dial. Our model does not yet detect the degradation from the input image itself.
  % In practice this does not arise for real tasks. 
  % None of the 120 natural task pairs we measured
  % comes close to duplicate overlap, and the pre-flight probe flags
  % duplicates before training (Table~\ref{supp:tab:certbattery}).

\section*{Ethics Statement}
Our method supports image restoration and editing with large generative models, including tasks such as face restoration and image completion.
These capabilities can also be used to modify image content.
We conduct all experiments using public datasets and publicly available adapters for research purposes and introduce no new data about individuals.
Our method does not add capabilities beyond those of the underlying models. 
It provides a more efficient way to learn and retain multiple existing tasks without forgetting.
% Our method restores and edits images with large generative models. Some of our tasks restore faces
% and fill in missing image regions. The same ability could alter what a photo shows. We use only
% public datasets and public adapters and only for research. We release no new data about people.
% Our method adds no new ability to the base models. It only helps them learn many tasks without
% forgetting.

  \section*{Reproducibility Statement}
We provide backbone, training, and implementation details in the supplement, together with complete proofs of our theoretical results.
All reported numbers are obtained from measured runs, and we plan to release the full code and data needed to reproduce our results.
% We give full proofs of all theoretical
%   results in the supplemental Supporting Proofs. We report every number from measured runs. We plan to release all code and data for reproducibility purposes.
  The supplementary code already reproduces the consolidation experiment in Table~\ref{tab:zoo} end to end without training. It downloads the 16 FLUX.1-dev adapters from HuggingFace, consolidates them using COLORS and computes the one-shot optimum. 
  % and with a reimplementation of Share \cite{kaushik2026share} that matches the authors' released code,
  A single script reproduces all errors, drift, and parameter counts in Table~\ref{tab:zoo} on one GPU in about 30 minutes, enabling direct verification of our storage and compression results.

  \section*{AI Use Statement}
  We used large language models for programming assistance, exploratory analyses, proofreading, and as an aid in mathematical proving. While we established the theoretical direction and overarching proof strategies, LLMs were used to help identify specific algebraic expressions and bounds. We made all research decisions, including the method and experimental design, and carefully reviewed and verified all generated code, mathematical steps, and analyses. All research results and claims are verified, and we take full responsibility for the paper's content.

\bibliography{iclr2027_conference}

@incollection{mccloskey1989catastrophic,
    title={Catastrophic interference in connectionist networks: The sequential learning problem},
    author={McCloskey, Michael and Cohen, Neal J},
    booktitle={Psychology of Learning and Motivation},
    volume={24}, pages={109--165}, year={1989}, publisher={Elsevier}
  }

@article{kirkpatrick2017ewc,
    title={Overcoming catastrophic forgetting in neural networks},
    author={Kirkpatrick, James and Pascanu, Razvan and Rabinowitz, Neil and Veness, Joel and Desjardins, Guillaume and Rusu, Andrei A
  and Milan, Kieran and Quan, John and Ramalho, Tiago and Grabska-Barwinska, Agnieszka and others},
    journal={Proceedings of the National Academy of Sciences},
    volume={114}, number={13}, pages={3521--3526}, year={2017}
  }

@article{li2017lwf,
    title={Learning without forgetting},
    author={Li, Zhizhong and Hoiem, Derek},
    journal={IEEE Transactions on Pattern Analysis and Machine Intelligence},
    volume={40}, number={12}, pages={2935--2947}, year={2017}
  }

@inproceedings{rebuffi2017icarl,
    title={i{C}a{RL}: Incremental classifier and representation learning},
    author={Rebuffi, Sylvestre-Alvise and Kolesnikov, Alexander and Sperl, Georg and Lampert, Christoph H},
    booktitle={IEEE Conference on Computer Vision and Pattern Recognition},
    year={2017}
  }

@inproceedings{shin2017continual,
    title={Continual learning with deep generative replay},
    author={Shin, Hanul and Lee, Jung Kwon and Kim, Jaehong and Kim, Jiwon},
    booktitle={Advances in Neural Information Processing Systems},
    year={2017}
  }

@article{rusu2016progressive,
    title={Progressive neural networks},
    author={Rusu, Andrei A and Rabinowitz, Neil C and Desjardins, Guillaume and Soyer, Hubert and Kirkpatrick, James and Kavukcuoglu,
  Koray and Pascanu, Razvan and Hadsell, Raia},
    journal={arXiv preprint arXiv:1606.04671},
    year={2016}
  }

@inproceedings{saha2021gpm,
    title={Gradient projection memory for continual learning},
    author={Saha, Gobinda and Garg, Isha and Roy, Kaushik},
    booktitle={International Conference on Learning Representations},
    year={2021}
  }

@inproceedings{farajtabar2020ogd,
    title={Orthogonal gradient descent for continual learning},
    author={Farajtabar, Mehrdad and Azizan, Navid and Mott, Alex and Li, Ang},
    booktitle={International Conference on Artificial Intelligence and Statistics},
    year={2020}
  }

@inproceedings{brown2020gpt,
    title={Language models are few-shot learners},
    author={Brown, Tom and Mann, Benjamin and Ryder, Nick and Subbiah, Melanie and Kaplan, Jared D and Dhariwal, Prafulla and
  Neelakantan, Arvind and Shyam, Pranav and Sastry, Girish and Askell, Amanda and others},
    booktitle={Advances in Neural Information Processing Systems},
    year={2020}
  }

@inproceedings{rombach2022ldm,
    title={High-resolution image synthesis with latent diffusion models},
    author={Rombach, Robin and Blattmann, Andreas and Lorenz, Dominik and Esser, Patrick and Ommer, Bj{\"o}rn},
    booktitle={IEEE/CVF Conference on Computer Vision and Pattern Recognition},
    year={2022}
  }

@article{esser2024sd3,
    title={Scaling rectified flow transformers for high-resolution image synthesis},
    author={Esser, Patrick and Kulal, Sumith and Blattmann, Andreas and Entezari, Rahim and M{\"u}ller, Jonas and Saini, Harry and
  Levi, Yam and Lorenz, Dominik and Sauer, Axel and Boesel, Frederic and others},
    journal={arXiv preprint arXiv:2403.03206},
    year={2024}
  }

@article{brooks2024video,
    title={Video generation models as world simulators},
    author={Brooks, Tim and Peebles, Bill and Holmes, Connor and DePue, Will and Guo, Yufei and Jing, Leo and Schnurr, David and
  Taylor, Joe and Luhman, Troy and Luhman, Eric and others},
    journal={OpenAI Blog},
    volume={1}, number={8}, pages={1}, year={2024}
  }

@inproceedings{hu2022lora,
    title={Lo{RA}: Low-rank adaptation of large language models},
    author={Hu, Edward J and Shen, Yelong and Wallis, Phillip and Allen-Zhu, Zeyuan and Li, Yuanzhi and Wang, Shean and Wang, Lu and
  Chen, Weizhu},
    booktitle={International Conference on Learning Representations},
    year={2022}
  }

@inproceedings{wang2023olora,
    title={Orthogonal subspace learning for language model continual learning},
    author={Wang, Xiao and Chen, Tianze and Ge, Qiming and Xia, Han and Bao, Rong and Zheng, Rui and Zhang, Qi and Gui, Tao and Huang,
  Xuanjing},
    booktitle={Findings of the Association for Computational Linguistics: EMNLP},
    year={2023}
  }

@inproceedings{liang2024inflora,
    title={Inf{LoRA}: Interference-free low-rank adaptation for continual learning},
    author={Liang, Yan-Shuo and Li, Wu-Jun},
    booktitle={IEEE/CVF Conference on Computer Vision and Pattern Recognition},
    year={2024}
  }

@inproceedings{yu2025fm,
    title={{FM-LoRA}: Factorized low-rank meta-prompting for continual learning},
    author={Yu, Xiaobing and Yang, Jin and Wu, Xiao and Qiu, Peijie and Liu, Xiaofeng},
    booktitle={IEEE/CVF Conference on Computer Vision and Pattern Recognition Workshops},
    pages={6399--6408}, year={2025}, organization={IEEE}
  }

@article{smith2023continual,
    title={Continual diffusion: Continual customization of text-to-image diffusion with {C-LoRA}},
    author={Smith, James Seale and Hsu, Yen-Chang and Zhang, Lingyu and Hua, Ting and Kira, Zsolt and Shen, Yilin and Jin, Hongxia},
    journal={arXiv preprint arXiv:2304.06027},
    year={2023}
  }

@article{kaushik2026share,
    title={Shared {LoRA} subspaces for almost strict continual learning},
    author={Kaushik, Prakhar and Vaidya, Ankit and Chaudhari, Shravan and Chellappa, Rama and Yuille, Alan},
    journal={arXiv preprint arXiv:2602.06043},
    year={2026}
  }

@inproceedings{li2022airnet,
    title={All-in-one image restoration for unknown corruption},
    author={Li, Boyun and Liu, Xiao and Hu, Peng and Wu, Zhongqin and Lv, Jiancheng and Peng, Xi},
    booktitle={IEEE/CVF Conference on Computer Vision and Pattern Recognition},
    year={2022}
  }

@inproceedings{potlapalli2023promptir,
    title={Prompt{IR}: Prompting for all-in-one blind image restoration},
    author={Potlapalli, Vaishnav and Zamir, Syed Waqas and Khan, Salman and Khan, Fahad Shahbaz},
    booktitle={Advances in Neural Information Processing Systems},
    year={2023}
  }

@inproceedings{luo2024controlling,
    title={Controlling vision-language models for multi-task image restoration},
    author={Luo, Ziwei and Gustafsson, Fredrik K and Zhao, Zheng and Sj{\"o}lund, Jens and Sch{\"o}n, Thomas},
    booktitle={International Conference on Learning Representations},
    pages={16226--16246}, year={2024}
  }

@inproceedings{conde2024instructir,
    title={Instruct{IR}: High-quality image restoration following human instructions},
    author={Conde, Marcos V and Geigle, Gregor and Timofte, Radu},
    booktitle={European Conference on Computer Vision},
    year={2024}
  }

@inproceedings{liu2023i2sb,
    title={{I$^2$SB}: Image-to-image {S}chr{\"o}dinger bridge},
    author={Liu, Guan-Horng and Vahdat, Arash and Huang, De-An and Theodorou, Evangelos A and Nie, Weili and Anandkumar, Anima},
    booktitle={International Conference on Machine Learning},
    year={2023}
  }

@inproceedings{hyder2022incremental,
    title={Incremental task learning with incremental rank updates},
    author={Hyder, Rakib and Shao, Ken and Hou, Boyu and Markopoulos, Panos and Prater-Bennette, Ashley and Asif, M Salman},
    booktitle={European Conference on Computer Vision},
    year={2022}
  }

@inproceedings{wortsman2022soups,
    title={Model soups: Averaging weights of multiple fine-tuned models improves accuracy without increasing inference time},
    author={Wortsman, Mitchell and Ilharco, Gabriel and Gadre, Samir Ya and Roelofs, Rebecca and Gontijo-Lopes, Raphael and Morcos,
  Ari S and Namkoong, Hongseok and Farhadi, Ali and Carmon, Yair and Kornblith, Simon and Schmidt, Ludwig},
    booktitle={International Conference on Machine Learning},
    year={2022}
  }

@inproceedings{matena2022fisher,
    title={Merging models with {F}isher-weighted averaging},
    author={Matena, Michael S and Raffel, Colin A},
    booktitle={Advances in Neural Information Processing Systems},
    year={2022}
  }

@article{ilharco2022editing,
    title={Editing models with task arithmetic},
    author={Ilharco, Gabriel and Ribeiro, Marco Tulio and Wortsman, Mitchell and Gururangan, Suchin and Schmidt, Ludwig and
  Hajishirzi, Hannaneh and Farhadi, Ali},
    journal={arXiv preprint arXiv:2212.04089},
    year={2022}
  }

@inproceedings{yadav2023ties,
    title={{TIES}-Merging: Resolving interference when merging models},
    author={Yadav, Prateek and Tam, Derek and Choshen, Leshem and Raffel, Colin and Bansal, Mohit},
    booktitle={Advances in Neural Information Processing Systems},
    year={2023}
  }

@inproceedings{yu2024dare,
    title={Language models are super mario: Absorbing abilities from homologous models as a free lunch},
    author={Yu, Le and Yu, Bowen and Yu, Haiyang and Huang, Fei and Li, Yongbin},
    booktitle={International Conference on Machine Learning},
    year={2024}
  }

@inproceedings{stoica2024zipit,
    title={Zip{I}t! Merging models from different tasks without training},
    author={Stoica, George and Bolya, Daniel and Bjorner, Jakob and Ramesh, Pratik and Hearn, Taylor and Hoffman, Judy},
    booktitle={International Conference on Learning Representations},
    year={2024}
  }

@inproceedings{yang2024adamerging,
    title={Ada{M}erging: Adaptive model merging for multi-task learning},
    author={Yang, Enneng and Wang, Zhenyi and Shen, Li and Liu, Shiwei and Guo, Guibing and Wang, Xingwei and Tao, Dacheng},
    booktitle={International Conference on Learning Representations},
    year={2024}
  }

@inproceedings{li2020allinone,
    title={All in one bad weather removal using architectural search},
    author={Li, Ruoteng and Tan, Robby T and Cheong, Loong-Fah},
    booktitle={IEEE/CVF Conference on Computer Vision and Pattern Recognition},
    year={2020}
  }

@inproceedings{valanarasu2022transweather,
    title={Trans{W}eather: Transformer-based restoration of images degraded by adverse weather conditions},
    author={Valanarasu, Jeya Maria Jose and Yasarla, Rajeev and Patel, Vishal M},
    booktitle={IEEE/CVF Conference on Computer Vision and Pattern Recognition},
    year={2022}
  }

@inproceedings{guo2024onerestore,
    title={One{R}estore: A universal restoration framework for composite degradation},
    author={Guo, Yu and Gao, Yuan and Lu, Yuxu and Zhu, Huilin and Liu, Ryan Wen and He, Shengfeng},
    booktitle={European Conference on Computer Vision},
    year={2024}
  }

@inproceedings{zamfir2025moce,
    title={Complexity experts are task-discriminative learners for any image restoration},
    author={Zamfir, Eduard and Wu, Zongwei and Mehta, Nancy and Tan, Yuedong and Paudel, Danda Pani and Zhang, Yulun and Timofte,
  Radu},
    booktitle={IEEE/CVF Conference on Computer Vision and Pattern Recognition},
    year={2025}
  }

@article{ozdenizci2023weatherdiff,
    title={Restoring vision in adverse weather conditions with patch-based denoising diffusion models},
    author={{\"O}zdenizci, Ozan and Legenstein, Robert},
    journal={IEEE Transactions on Pattern Analysis and Machine Intelligence},
    volume={45}, number={8}, pages={10346--10357}, year={2023}
  }

@inproceedings{liu2020lira,
    title={{LIRA}: Lifelong image restoration from unknown blended distortions},
    author={Liu, Jianzhao and Lin, Jianxin and Li, Xin and Zhou, Wei and Liu, Sen and Chen, Zhibo},
    booktitle={European Conference on Computer Vision},
    year={2020}
  }

@article{cheng2024continual,
    title={Continual all-in-one adverse weather removal with knowledge replay on a unified network structure},
    author={Cheng, De and Ji, Yanling and Gong, Dong and Li, Yan and Wang, Nannan and Han, Junwei and Zhang, Dingwen},
    journal={IEEE Transactions on Multimedia},
    volume={26}, pages={8184--8196}, year={2024}
  }

@article{kartheek2025unified,
    title={Continual learning-based unified model for unpaired image restoration tasks},
    author={Kartheek, Kotha and Chowdary, Lingamaneni Gnanesh and Mukherjee, Snehasis},
    journal={arXiv preprint arXiv:2507.19184},
    year={2025}
  }

@article{wu2025reexamine,
    title={Re-examine all-in-one image restoration: A catastrophic forgetting perspective},
    author={Wu, Chen and Wang, Pu and Zheng, Zhuoran},
    journal={Pattern Recognition Letters},
    volume={197}, pages={161--167}, year={2025}
  }

@article{mandal2025unicorn,
    title={Uni{C}o{RN}: Latent diffusion-based unified controllable image restoration network across multiple degradations},
    author={Mandal, Debabrata and Chattopadhyay, Soumitri and Tong, Guansen and Chakravarthula, Praneeth},
    journal={arXiv preprint arXiv:2503.15868},
    year={2025}
  }

@article{ashrafee2026rwf,
    title={Restoring without forgetting: Continual learning across image degradations},
    author={Ashrafee, Alif and Krawczyk, Bartosz},
    journal={arXiv preprint arXiv:2608.23799},
    year={2026}
  }

@article{mandal2026unscar,
    title={Un{SCAR}: Universal, scalable, controllable, and adaptable image restoration},
    author={Mandal, Debabrata and Chattopadhyay, Soumitri and Wang, Yujie and Niethammer, Marc and Chakravarthula, Praneeth},
    journal={arXiv preprint arXiv:2603.07406},
    year={2026}
  }

@article{eckart1936,
  title={The approximation of one matrix by another of lower rank},
  author={Eckart, Carl and Young, Gale},
  journal={Psychometrika},
  volume={1},
  number={3},
  pages={211--218},
  year={1936}
}

@article{mirsky1960,
  title={Symmetric gauge functions and unitarily invariant norms},
  author={Mirsky, Leon},
  journal={The Quarterly Journal of Mathematics},
  volume={11},
  number={1},
  pages={50--59},
  year={1960}
}

@book{horn2012,
  title={Matrix Analysis},
  author={Horn, Roger A and Johnson, Charles R},
  year={2012},
  publisher={Cambridge University Press}
}

@book{vershynin2018,
  title={High-Dimensional Probability},
  author={Vershynin, Roman},
  year={2018},
  publisher={Cambridge University Press}
}

@book{nesterov2018,
  title={Lectures on Convex Optimization},
  author={Nesterov, Yurii},
  year={2018},
  publisher={Springer}
}

@inproceedings{xie2025sana,
  title     = {{SANA}: Efficient High-Resolution Image Synthesis with Linear Diffusion Transformers},
  author    = {Xie, Enze and Chen, Junsong and Chen, Junyu and Cai, Han and Tang, Haotian and Lin, Yujun and Zhang, Zhekai and Li, Muyang and Zhu, Ligeng and Lu, Yao and Han, Song},
  booktitle = {ICLR},
  year      = {2025}
}

@inproceedings{xie2025sana15,
  title     = {{SANA} 1.5: Efficient Scaling of Training-Time and Inference-Time Compute in Linear Diffusion Transformer},
  author    = {Xie, Enze and Chen, Junsong and Zhao, Yuyang and Yu, Jincheng and Zhu, Ligeng and others},
  booktitle = {ICML},
  year      = {2025}
}

@inproceedings{chen2025dcae,
  title     = {Deep Compression Autoencoder for Efficient High-Resolution Diffusion Models},
  author    = {Chen, Junyu and Cai, Han and Chen, Junsong and Xie, Enze and Yang, Shang and Tang, Haotian and Li, Muyang and Lu, Yao and Han, Song},
  booktitle = {ICLR},
  year      = {2025}
}

@inproceedings{loshchilov2019decoupled,
  title={Decoupled Weight Decay Regularization},
  author={Loshchilov, Ilya and Hutter, Frank},
  booktitle={International Conference on Learning Representations (ICLR)},
  year={2019}
}

@misc{bfl2024flux,
  title        = {{FLUX}},
  author       = {{Black Forest Labs}},
  howpublished = {\url{https://github.com/black-forest-labs/flux}},
  year         = {2024}
}

@article{ma2026pixelgen,
  title   = {{PixelGen}: Improving Pixel Diffusion with Perceptual Loss},
  author  = {Ma, Zehong and Xu, Ruihan and Zhang, Shiliang},
  journal = {arXiv preprint arXiv:2602.02493},
  year    = {2026}
}

@ARTICLE{reside,
  author={Li, Boyi and Ren, Wenqi and Fu, Dengpan and Tao, Dacheng and Feng, Dan and Zeng, Wenjun and Wang, Zhangyang},
  journal={IEEE TIP}, 
  title={Benchmarking Single-Image Dehazing and Beyond}, 
  year={2019},
}

@article{chen2026towards,
  title={Towards ultra-high-definition image deraining: A benchmark and an efficient method},
  author={Chen, Hongming and Chen, Xiang and Wu, Chen and Zheng, Zhuoran and Pan, Jinshan and Fu, Xianping},
  journal={IEEE Transactions on Multimedia},
  year={2026},
  publisher={IEEE}
}

@inproceedings{chen2023snow,
  title={Snow removal in video: A new dataset and a novel method},
  author={Chen, Haoyu and Ren, Jingjing and Gu, Jinjin and Wu, Hongtao and Lu, Xuequan and Cai, Haoming and Zhu, Lei},
  booktitle={2023 IEEE/CVF International Conference on Computer Vision (ICCV)},
  pages={13165--13176},
  year={2023},
  organization={ieee}
}

@inproceedings{jin2024raindrop,
  title={Raindrop clarity: A dual-focused dataset for day and night raindrop removal},
  author={Jin, Yeying and Li, Xin and Wang, Jiadong and Zhang, Yan and Zhang, Malu},
  booktitle={European Conference on Computer Vision},
  pages={1--17},
  year={2024},
  organization={Springer}
}

@article{guo2024single,
  title={Single-Image Shadow Removal Using Deep Learning: A Comprehensive Survey},
  author={Guo, Laniqng and Wang, Chong and Wang, Yufei and Huang, Siyu and Yang, Wenhan and Kot, Alex C and Wen, Bihan},
  journal={arXiv preprint arXiv:2407.08865},
  year={2024}
}

@inproceedings{div2k,
  title={Ntire 2017 challenge on single image super-resolution: Dataset and study},
  author={Agustsson, Eirikur and Timofte, Radu},
  booktitle={CVPR Workshops},
  year={2017}
}

@inproceedings{zhang2023benchmarking,
  title={MC-Blur: A Comprehensive Benchmark for Image Deblurring},
  author={Zhang, Kaihao and Wang, Tao and Luo, Wenhan and Chen, Boheng and Ren, Wenqi and Stenger, Bjorn and Liu, Wei and Li, Hongdong and Yang Ming-Hsuan},
  booktitle={IEEE Transactions on Circuits and Systems for Video Technology},
  year={2023}
}

@inproceedings{afifi2021learning,
  title={Learning Multi-Scale Photo Exposure Correction},
  author={Afifi, Mahmoud and Derpanis, Konstantinos G and Ommer, Bj{\"o}rn and Brown, Michael S},
  booktitle={Proceedings of the IEEE Conference on Computer Vision and Pattern Recognition},
  year={2021}
}

@InProceedings{Agustsson_2017_CVPR_Workshops,
  author = {Agustsson, Eirikur and Timofte, Radu},
  title = {NTIRE 2017 Challenge on Single Image Super-Resolution: Dataset and Study},
  booktitle = {The IEEE Conference on Computer Vision and Pattern Recognition (CVPR) Workshops},
  month = {July},
  year = {2017}
}

@inproceedings{cai2019toward,
  title={Toward real-world single image super-resolution: A new benchmark and a new model},
  author={Cai, Jianrui and Zeng, Hui and Yong, Hongwei and Cao, Zisheng and Zhang, Lei},
  booktitle={Proceedings of the IEEE/CVF international conference on computer vision},
  pages={3086--3095},
  year={2019}
}

@inproceedings{liu2015faceattributes,
  title = {Deep Learning Face Attributes in the Wild},
  author = {Liu, Ziwei and Luo, Ping and Wang, Xiaogang and Tang, Xiaoou},
  booktitle = {Proceedings of International Conference on Computer Vision (ICCV)},
  month = {December},
  year = {2015} 
}

@article{wei2018deep,
  title={Deep retinex decomposition for low-light enhancement},
  author={Wei, Chen and Wang, Wenjing and Yang, Wenhan and Liu, Jiaying},
  journal={arXiv preprint arXiv:1808.04560},
  year={2018}
}

@misc{MLRN,
  author = {Hao, Qingbo},
  title = {{MLRN}},
  publisher = {Mendeley Data},
  year = {2023},
  version = {V1},
  doi = {10.17632/r4zm9sj6cf.1},
  url = {https://doi.org}
}

@inproceedings{chen2018learning,
  title={Learning to see in the dark},
  author={Chen, Chen and Chen, Qifeng and Xu, Jia and Koltun, Vladlen},
  booktitle={CVPR},
  year={2018}
}

@inproceedings{zhou2024denoising,
  title={Denoising Diffusion Bridge Models},
  author={Zhou, Linqi and Lou, Aaron and Khanna, Samar and Ermon, Stefano},
  booktitle={The Twelfth International Conference on Learning Representations},
  year={2024}
}

@article{albergo2025stochastic,
  title={Stochastic Interpolants: A Unifying Framework for Flows and Diffusions},
  author={Albergo, Michael S and Boffi, Nicholas M and Vanden-Eijnden, Eric},
  journal={Journal of Machine Learning Research},
  volume={26},
  number={209},
  pages={1--80},
  year={2025}
}

@inproceedings{wang2022l2p,
    title     = {Learning to Prompt for Continual Learning},
    author    = {Wang, Zifeng and Zhang, Zizhao and Lee, Chen-Yu and Zhang, Han and Sun, Ruoxi and Ren, Xiaoqi and Su, Guolong and Perot, Vincent and Dy, Jennifer and Pfister, Tomas},
    booktitle = {Proceedings of the IEEE/CVF Conference on Computer Vision and Pattern Recognition},
    pages     = {139--149},
    year      = {2022}
  }

@article{candes2011tight,
    title   = {Tight Oracle Inequalities for Low-Rank Matrix Recovery From a Minimal Number of Noisy Random Measurements},
    author  = {Cand{\`e}s, Emmanuel J. and Plan, Yaniv},
    journal = {IEEE Transactions on Information Theory},
    volume  = {57},
    number  = {4},
    pages   = {2342--2359},
    year    = {2011}
  }

@inproceedings{splitlora,
  title={Splitlora: Balancing stability and plasticity in continual learning through gradient space splitting},
  author={Qiu, Haomiao and Zhang, Miao and Qiao, Ziyue and Guan, Weili and Zhang, Min and Nie, Liqiang},
  booktitle={International Conference on Learning Representations},
  volume={2026},
  pages={48458--48480},
  year={2026}
}

@inproceedings{cllora,
  title={CL-LoRA: Continual low-rank adaptation for rehearsal-free class-incremental learning},
  author={He, Jiangpeng and Duan, Zhihao and Zhu, Fengqing},
  booktitle={2025 IEEE/CVF Conference on Computer Vision and Pattern Recognition (CVPR)},
  pages={30534--30544},
  year={2025},
  organization={IEEE}
}

@article{loda,
  title={Task-driven subspace decomposition for knowledge sharing and isolation in lora-based continual learning},
  author={He, Lingfeng and Cheng, De and Wang, Huaijie and Yang, Xi and Wang, Nannan and Gao, Xinbo},
  journal={arXiv preprint arXiv:2603.00191},
  year={2026}
}
\bibliographystyle{iclr2027_conference}

\appendix
\section{Appendix Organization}
We organize the appendix into 5 sections:
 \begin{enumerate}[leftmargin=1.4em,itemsep=1pt,topsep=2pt,parsep=0pt]
    \item \textbf{Related work}. We review prior
  work on all-in-one image restoration, continual learning with low-rank adapters, model merging and shared adapter
  subspaces, and explain how our approach differs from each.
      \item \textbf{Implementation Details:} We list the backbones and the training settings for every run. We also describe the data splits and the evaluation protocol.
      \item \textbf{Supporting Proofs:} We prove every proposition and theorem from the main paper. We also list the standard results that these proofs use.
      \item \textbf{Additional Experiments:} We show more results for all sixteen restoration tasks and for the video restoration task stream. We show empirical validation for the pre-flight task probes. We also show various design ablations and measure it's effect on the performance and compute/storage costs.
      % \item \textbf{Ablations:} We remove one design choice at a time and measure its effect. We also report the compute and storage cost of each choice.
      \item \textbf{Interpreting the Adapters:} We show by visualizing attention maps how much of each task lives in the shared atoms and how much lives in its own residual. We then map where each part acts in the image.
      % \item \textbf{Limitations and Failure Cases:} We show where our method falls short and explain why. Each case links to a limitation from the main paper.
    \end{enumerate}

\section{Related Work}
\label{supp:related}

\paragraph{Continual learning with low-rank adaptation.} 
The central challenge in continual learning is to learn new tasks without changing the previously learned ones.
Existing methods reduce interference through regularization \citep{kirkpatrick2017ewc,li2017lwf}, replay \citep{rebuffi2017icarl}, or task-specific prompts \citep{wang2022l2p}.
However, these methods either retain information from previous tasks or provide only approximate protection against forgetting.
Adapters like LoRA enables parameter-efficient continual adaptation through low-rank updates \citep{hu2022lora}, but suffers a similar tradeoff between sharing knowledge across tasks and isolating tasks to prevent interference. 
Methods such as O-LoRA and InfLoRA constrain new updates relative to previous ones \citep{wang2023olora,liang2024inflora}, while C-LoRA and FM-LoRA use regularization to reduce interference during diffusion customization \citep{smith2023continual,yu2025fm}. 
These constraints remain approximate and can allow previous tasks to drift. \rev{5byY}{CL-LoRA \citep{cllora} continually updates a task-shared adapter through distillation and gradient reassignment , while SplitLoRA \citep{splitlora} constrains new-task gradients to reduce interference without guaranteeing exact adapter preservation. Most closely related, LoDA \citep{loda} also separates shared and task-specific LoRA subspaces but recalibrates its general update before merging it into the backbone. Unlike these methods, COLORS never modifies existing shared directions. Instead, it appends new atoms and re-expresses previously learned adapters without changing their reconstructed updates.}
Strict rank-increment methods avoid this by isolating task updates but sacrifice sharing \citep{hyder2022incremental}. 
The Share framework instead constructs a common subspace through repeated PCA computation and truncated projections \citep{kaushik2026share}, but recomputing the subspace can create compounding lossy errors and change the representation of previous tasks.
Overall, existing methods do not simultaneously provide \textit{knowledge sharing and exact non-forgetting}.
COLORS addresses this gap using an append-only shared basis that consolidates new knowledge along orthogonal LoRA subspaces without modifying previously learned tasks.

\paragraph{Knowledge consolidation across tasks.}
A related problem is how to combine knowledge learned independently across multiple tasks.
Model merging aims to address this by combining independently fine-tuned models into a single checkpoint without accessing their original training data. 
Weight averaging \citep{wortsman2022soups} and Fisher-weighted averaging \citep{matena2022fisher} directly combine model parameters, while task arithmetic treats fine-tuning updates as vectors that can be added to a common base model \citep{ilharco2022editing}.
Because directly adding the weights causes interference, later methods remove or resolve conflicting components \citep{yadav2023ties}, sparsify task updates \citep{yu2024dare}, align internal representations \citep{stoica2024zipit}, or optimize merging coefficients \citep{yang2024adamerging}.
However, these methods resolve interference \textit{after} independently training the tasks.
For continual learning, we instead need a representation that prevents such interference as each task arrives while still extracting structure that can be shared.
COLORS performs this consolidation during adaptation by separating shared directions from orthogonal task-specific components, without changing previously learned task functions.

\paragraph{Continual learning for image restoration.}
Image restoration exposes the tradeoff between knowledge sharing and task isolation directly because a single model must handle many different degradations.
All-in-one methods share a restoration backbone and distinguish tasks using encoders \citep{li2020allinone}, queries \citep{valanarasu2022transweather}, contrastive embeddings \citep{li2022airnet,luo2024controlling}, prompts \citep{potlapalli2023promptir}, language instructions \citep{conde2024instructir}, or expert routing \citep{zamfir2025moce}.
Diffusion-based restoration methods use similar shared formulations \citep{ozdenizci2023weatherdiff}.
However, these methods generally assume that all tasks are available during training and, therefore, sequentially adding new tasks changes shared parameters and causes catastrophic forgetting \citep{wu2025reexamine}.
% Our benchmarks show sequential fine-tuning on these architectures drops quality below $6.7$\,dB (Sec.~\ref{sec:results-sota}).
Continual restoration methods address this using expert routing \citep{liu2020lira}, replay \citep{cheng2024continual}, regularization \citep{kartheek2025unified}, multi-head adapters \citep{mandal2025unicorn}, or isolated adaptation paths \citep{ashrafee2026rwf}.
However, they suffer from the same tradeoff in which sharing parameters risks interference, while isolating tasks causes parameters to grow linearly with tasks.
COLORS breaks this tradeoff for the first time by sharing consolidated directions across tasks while keeping new task-specific information orthogonal to previously learned functions.
Our exact shared subspace with orthogonal private components reduces per-task parameter growth and enables composable multi-task control with guaranteed zero forgetting.

\begin{algorithm}[t]
\caption{Continual learning with append-only consolidation
(one layer; all layers independent)}
\label{alg:main}
\begin{algorithmic}[1]
\REQUIRE frozen $W_0$; tasks $\mathcal T_1,\mathcal T_2,\dots$ arriving
sequentially; $c_0,c_{\max},\tau,\eta,\rho_{\min}$
\STATE $\mathcal S\leftarrow\varnothing$;\quad $\rho_1\leftarrow c_0$
\FOR{$t=1,2,\dots$}
  \IF{$t=1$}
    \STATE train plain LoRA $D_1$ (rank $\rho_1$) on task 1;
    $\mathcal S\leftarrow$ top-$c_0$ SVD atoms of $D_1$; store $(\gamma_1, R_1)$
  \ELSE
    \STATE train $\gamma_t$ on frozen $\mathcal S$ $+$ rank-$\rho_t$
    residual, GS-orthogonal to $\mathcal S\cup\{R_{<t}\}$ in rank space
    \hfill$\triangleright$ Eqs.~\eqref{eq:gs}--\eqref{eq:factored}
    \STATE store $(\gamma_t,R_t)$ exactly (SVD factors, tail energy
    $\le\varepsilon$)
  \ENDIF
  \STATE $\bar R_{\perp} \leftarrow \mathrm{GS}(\bar R \perp \mathcal S)$; extract leading singular pair $(u,v)$
  \IF{$(u,v)$ explains $e\ge\tau$ \textbf{and} $|\mathcal S|<c_{\max}$}
    \STATE append $uv^{\!\top}$ to $\mathcal S$;
    re-project all $R_s$ \hfill$\triangleright$ exact, Eq.~\eqref{eq:reproject}
  \ENDIF
  \STATE $\rho_{t+1}\leftarrow$ adaptive rank
  \hfill$\triangleright$ Eq.~\eqref{eq:adaptive}
\ENDFOR
% \begin{algorithmic}[1]
% \REQUIRE frozen $W_0$; tasks $\mathcal T_1,\mathcal T_2,\dots$ arriving
% sequentially; $c_0,c_{\max},\tau,\eta,\rho_{\min}$
% \STATE $\mathcal S\leftarrow\varnothing$;\quad $\rho_1\leftarrow c_0$
% \FOR{$t=1,2,\dots$}
%   \IF{$t=1$}
%     \STATE train plain LoRA $D_1$ (rank $\rho_1$) on task 1's objective;
%     $\mathcal S\leftarrow$ top-$c_0$ SVD atoms of $D_1$
%   \ELSE
%     \STATE train $\gamma_t$ on frozen $\mathcal S$ $+$ rank-$\rho_t$
%     residual, GS-orthogonal to $\mathcal S\cup\{R_{<t}\}$ in rank space
%     \hfill$\triangleright$ Eqs.~\eqref{eq:gs}--\eqref{eq:factored}
%     \STATE store $(\gamma_t,R_t)$ exactly (SVD factors, tail energy
%     $\le\varepsilon$)
%   \ENDIF
%   \IF{top pair of $\bar R$ explains $e\ge\tau$
%   \textbf{and} $|\mathcal S|<c_{\max}$}
%     \STATE append $\mathrm{GS}(uv^{\!\top}\!\perp\mathcal S)$;
%     re-project all $R_s$ \hfill$\triangleright$ exact, Eq.~\eqref{eq:reproject}
%   \ENDIF
%   \STATE $\rho_{t+1}\leftarrow$ adaptive rank
%   \hfill$\triangleright$ Eq.~\eqref{eq:adaptive}
% \ENDFOR
% \ENSURE $\mathcal S$, $\{(\gamma_t,R_t)\}$: each task self-contained,
% $D_t=S\gamma_t+R_t$ \hfill$\triangleright$ Prop.~\ref{prop:forget}
\end{algorithmic}
\end{algorithm}

\section{Implementation Details}
\label{supp:impl}
Our full method described in Sec. 2 is presented in Algorithm \ref{alg:main}.

% ------------------------------------------------------------------------
\subsection{Backbones and adapted layers}
\label{supp:impl:backbones}

Every backbone, autoencoder and text encoder is frozen, and adapters
  are placed only on attention projections. In SD~1.5 and Sana,
  self-attention and text cross-attention are separate, so only
  self-attention (\texttt{attn1}: query, key, value and output
  projections) is adapted and cross-attention is left untouched. This
  covers the 16 transformer blocks of the SD~1.5 UNet (6 down, 1 middle,
  9 up), all 20 blocks of Sana-1600M and all 60 of Sana-4.8B. In SD3.5-M
  and FLUX.1-dev, image and text tokens are processed in two streams that
  attend to each other jointly, and no separate cross-attention exists.
  The query, key, value and output projections of both streams are
  adapted in every joint block (24 in SD3.5-M, 19 double blocks in
  FLUX.1-dev), except the text output projection of the last SD3.5-M
  block, which does not exist. The image-only self-attention
  (\texttt{attn2}) in the first 13 SD3.5-M blocks is adapted the same
  way. In the 38 single blocks of FLUX.1-dev, attention is computed over
  the concatenated image and text tokens, and the query, key and value
  projections are adapted. In PixelGen, image tokens attend to keys and
  values from both the image and the text. Its fused image query, key and
  value projection, its text key and value projection and its output
  projection are adapted in all 16 blocks. Table~\ref{supp:tab:backbones} gives the resulting adapter budgets and
  training cost for each backbone. The video backbone is described in its
  own section.

\begin{table}[h]\centering\footnotesize
  \setlength{\tabcolsep}{2.4pt}
  \caption{Backbones, adapter budget and training cost of the 16-task
  streams: SD~1.5 \citep{rombach2022ldm}, Sana-1600M \citep{xie2025sana}
  with the DC-AE autoencoder \citep{chen2025dcae}, SD3.5-M
  \citep{esser2024sd3}, Sana-4.8B \citep{xie2025sana15}, FLUX.1-dev
  \citep{bfl2024flux} and PixelGen \citep{ma2026pixelgen}. ``Per rank''
  counts the parameters that one unit of adapter rank adds over all
  adapted layers. $r_0$ is the first-task rank, $c_0$ the initial shared
  basis and $c_{\max}$ its cap. Hours are wall clock for the whole stream
  on one A100 80GB and GB is peak memory, including sample grids,
  consolidation and checkpointing.}
  \label{supp:tab:backbones}
  \begin{tabular}{@{}lllrrcrrr@{}}
  \toprule
  backbone & params & space & layers & per rank & $r_0/c_0/c_{\max}$ & steps & hours & GB \\
  \midrule
  SD~1.5     & 0.9B & 4-ch VAE         & 64  & 0.10M & 16/16/24 & 25k & 36  & 57.1 \\
  Sana-1600M & 1.6B & DC-AE $32\times$ & 80  & 0.36M & 16/16/24 & 25k & 45  & 49.0 \\
  SD3.5-M    & 2.5B & 16-ch VAE        & 243 & 0.75M & 32/32/48 & 40k & 166 & 54.6 \\
  Sana-4.8B  & 4.8B & DC-AE $32\times$ & 240 & 1.08M & 32/32/48 & 30k & 192 & 32.2 \\
  FLUX.1-dev & 12B  & 16-ch VAE        & 266 & 1.63M & 16/16/24 & 20k & 150 & 44.0 \\
  PixelGen   & 1.1B & pixel            & 48  & 0.22M & 16/16/24 & 15k & 11$^\ast$ & 11.5 \\
  \bottomrule
  \end{tabular}\\[2pt]
  {\footnotesize $^\ast$ Stages 9 to 16 ran on an RTX 6000. The 4-, 8-,
  12- and 16-task Sana streams of main-paper Table 2 (main) train 20k
  steps per task.}
  \end{table}

The first task trains at rank $r_0$ and consolidation absorbs it whole,
so $c_0=r_0$. Later tasks shrink to the rank their residual spectrum
needs, down to $\rho_{\min}=4$. A late rank-4 task on SD3.5 thus trains
3.0M parameters, against 23.9M for a rank-32 LoRA on the same layers.

% ------------------------------------------------------------------------
\subsection{Data}
\label{supp:impl:data}

Table~\ref{supp:tab:data} lists the 16 tasks used in the evaluation. Each
source gets a deterministic hash split of 95\% train and 5\%
validation. Synthetic pairs degrade a clean image at load time with
fresh randomness every epoch. The loader takes the largest square crop
of each pair, random in training and centered in validation, and
resizes it to $512^2$. Degraded and clean images share the crop. Every
backbone and every baseline sees the same pairs.

\begin{table}[h]\centering\footnotesize
\setlength{\tabcolsep}{3pt}
\caption{The 16 tasks in stream order. ``Val'' counts full-validation
images. Synthetic degradations: Gaussian ($\sigma=0.2\cdot255$) or
Poisson ($\lambda\sim\mathcal U[0,15]$) noise, JPEG quality in
$[30,99]$, grayscale, and old photos (sepia or desaturation blended with MLRN
scratch and stain textures).}
\label{supp:tab:data}
\begin{tabular}{@{}rllllrr@{}}
\toprule
\# & task & sources & kind & content & train & val \\
\midrule
1 & haze & \begin{tabular}[t]{@{}l@{}}RESIDE \cite{reside} (SOTS, OTS) \\ CDD-11 \cite{guo2024onerestore}\end{tabular} & real & indoor, outdoor & 70.6k & 100 \\
2 & rain streaks & \begin{tabular}[t]{@{}l@{}}4K-Rain13k \cite{chen2026towards} \\ CDD-11 \cite{guo2024onerestore}\end{tabular} & real & outdoor & 13.5k & 100 \\
3 & snow & \begin{tabular}[t]{@{}l@{}}SRRS-2021 \cite{chen2023snow} \\ CDD-11 \cite{guo2024onerestore}\end{tabular} & real & outdoor & 22.8k & 100 \\
4 & raindrops & Raindrop Clarity \cite{jin2024raindrop} day and night & real & outdoor & 12.7k & 100 \\
5 & shadow & SRD \cite{guo2024single} & real & natural scenes & 2.9k & 100 \\
6 & denoise & DIV2K \cite{div2k} & synth. & natural scenes & 0.76k & 37 \\
7 & motion blur & RHM \cite{zhang2023benchmarking} & real & dynamic scenes & 83.1k & 100 \\
8 & over-exposure & \begin{tabular}[t]{@{}l@{}}exposure corr. \cite{afifi2021learning} \\ LDR--HDR\end{tabular} & real & natural scenes & 7.2k & 100 \\
9 & defocus & LSD \cite{zhang2023benchmarking} & real & natural scenes & 5.3k & 100 \\
10 & JPEG & Flickr2K \cite{Agustsson_2017_CVPR_Workshops} & synth. & natural scenes & 0.95k & 54 \\
11 & real SR & RealSR V3 ($2\times,3\times,4\times$) \cite{cai2019toward} & real & natural scenes & 1.5k & 71 \\
12 & colorization & \begin{tabular}[t]{@{}l@{}}CelebA \cite{liu2015faceattributes} \\ DIV2K \cite{div2k} \\ Flickr2K \cite{Agustsson_2017_CVPR_Workshops}\end{tabular} & synth. & faces, scenes & 2.4k & 100 \\
13 & low-light & \begin{tabular}[t]{@{}l@{}}LOL \cite{wei2018deep} \\ CDD-11 \cite{guo2024onerestore}\end{tabular} & real & indoor, outdoor & 1.6k & 86 \\
14 & old photo & \begin{tabular}[t]{@{}l@{}}CelebA \cite{liu2015faceattributes} \\ DIV2K \cite{div2k} \\ MLRN textures \cite{MLRN}\end{tabular} & synth. & faces, scenes & 3.9k & 100 \\
15 & face inpainting & CelebA \cite{liu2015faceattributes} & real & faces & 28.4k & 100 \\
16 & extreme dark & SID Sony \cite{chen2018learning} & real & raw captures & 2.3k & 100 \\
\bottomrule
\end{tabular}
\end{table}

All streams use a fixed order, set before the first run. The
shorter streams of main-paper Table~\ref{tab:main} are its subset of length 4, 8 and 12. Each task has a set of real prompts, embedded once per backbone so that no text encoder runs in training. Training samples a prompt uniformly and evaluation uses one fixed prompt per task.

% ------------------------------------------------------------------------
\subsection{The bridge objective}
\label{supp:impl:bridge}

Let $x^{\mathrm{cl}}$ and $x^{\mathrm{de}}$ be the latents of a clean
and a degraded image. We draw $s\sim\mathcal U[0,1]$ and train
\begin{equation}
x_s=(1-s)\,x^{\mathrm{cl}}+s\,x^{\mathrm{de}},\qquad
\mathcal{L}=\mathbb{E}\,
\big\lVert f_\theta\!\left(x_s,\,s,\,\tau_t\right)-
\left(x^{\mathrm{de}}-x^{\mathrm{cl}}\right)\big\rVert_2^2 ,
\label{eq:bridge}
\end{equation}
where $\tau_t$ is the prompt of task $t$ and the backbone receives
$1000s$ as its timestep. Inference starts at the degraded latent and
takes 16 Euler steps to $s=0$ without noise. This is paired bridge
matching in its deterministic limit, the $\sigma\to0$ case of a
Brownian bridge between fixed endpoints \cite{liu2023i2sb, zhou2024denoising, albergo2025stochastic}. 

\begin{figure}[h]\centering
\includegraphics[width=\linewidth,trim=32 0 0 12,clip]{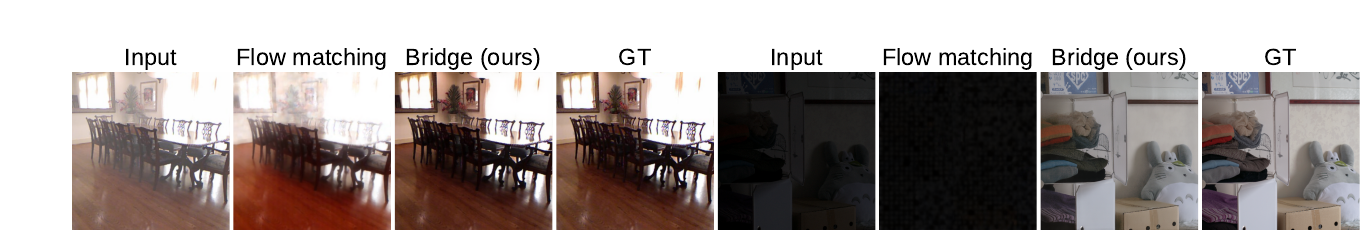}
\caption{Flow matching from noise against our bridge, same FLUX.1-dev
backbone and validation images. Left: haze. Right: low-light. The figure shows the failure mode of flow matching.}
\label{supp:fig:bridge}
\end{figure}

\paragraph{Why not standard flow matching.} Our first adapters generated
the clean latent from Gaussian noise, conditioned on the degraded
latent. They must rebuild every pixel, so outputs wash out, invent texture or stay
dark, and PSNR stays near or below the input
(Fig.~\ref{supp:fig:bridge}). The bridge starts from the degraded image
and learns only the short path to the clean one. The scene always stays in
place and overall PSNR increases by 14 and 18\,dB on these images.

% \paragraph{Objective and method are separate.} The continual-learning
% machinery acts on adapter weight deltas and never reads the loss. The
% adapter zoo of main-paper Table~\ref{M-tab:zoo} applies it to public adapters trained with a
% standard denoising loss. The bridge matters in one place only. It makes
% the strong-convexity constant measurable, where a general objective
% must assume it.

% ------------------------------------------------------------------------
\subsection{Settings and evaluation}
\label{supp:impl:training}\label{supp:impl:eval}
 Table \ref{supp:tab:settings} provides hyper-parameter details used for training all backbones and baseline methods.

\begin{table}[htbp!]\centering\footnotesize
\caption{Settings shared by all methods and backbones unless noted.}
\label{supp:tab:settings}
\setlength{\tabcolsep}{3pt}
\begin{tabular}{@{}ll@{\hspace{10pt}}ll@{}}
\toprule
optimizer & AdamW, lr $10^{-4}$, clip 1.0 & $r_0=c_0$ & 16 (32 on SD3.5-M, Sana-4.8B) \\
batch & 1 pair at $512^2$ & $c_{\max}$ & 24 (48 on the same two) \\
precision & bf16, fp32 master weights & $\tau$ & 0.1, $\le1$ new atom per task \\
consolidation & fp64 & $\eta$ & 0.99 \\
seed & 0 (1, 2 for the seed study) & $\rho_{\min}$ & 4 \\
inference & 16 Euler steps, $\alpha_t=1$ & steps & Table~\ref{supp:tab:backbones} \\
\bottomrule
\end{tabular}
\end{table}

% Small tasks cycle through their pairs within a stage. Ours deploys each
% task as $S\gamma_t+R_t$ merged into $W_0$. The full-validation protocol
% runs up to 100 images per task with the full metric suite. The grid
% protocol runs 4 fixed images per task for retention curves and
% per-stage columns. The two agree within 0.2\,dB on every shared row.
% O-LoRA, InfLoRA and the prefix-sequential GS deploy with all stored
% adapters active, as their designs require.

% ------------------------------------------------------------------------
\subsection{Baselines}
\label{supp:impl:baselines}

% \begin{table}[h]\centering\footnotesize
% \setlength{\tabcolsep}{3pt}
% \caption{Continual-learning baselines. All train Eq.~\ref{eq:bridge}
% on the same data and order, 15k steps per task on Sana and 40k on
% SD3.5-M.}
% \label{supp:tab:baselines}
% \begin{tabular}{@{}p{0.2\linewidth}p{0.76\linewidth}@{}}
% \toprule
% naive sequential & one adapter (rank 16 on Sana, 32 on SD3.5) fine-tuned task after task \\
% independent & one rank-16 adapter per task, each trained from the base model \\
% prefix-sequential GS & task $k$ trains orthogonal to adapters $1$ to $k{-}1$, which stay active \\
% O-LoRA & sequential rank-16 adapters, old ones frozen and active, penalty $\lambda\sum_{j<k}\lVert A_kA_j^\top\rVert_1$ with $\lambda=0.5$ \\
% InfLoRA & down-projection fixed in the orthogonal complement of earlier down-projections (in place of DualGPM subspaces), up-projection trains \\
% PCA-recompute & basis rebuilt after every task by greedy rank-1 PCA of the mean residual, $c=\min(c_0+t-1,\,c_{\max})$, old tasks kept as projection plus rank-4 remainder \todo{arXiv:2602.06043} \\
% joint oracle & one adapter on all tasks mixed, with the total budget of the stream \\
% \bottomrule
% \end{tabular}
% \end{table}

\begin{table}[htbp!]\centering\footnotesize
  \setlength{\tabcolsep}{3pt}
  \caption{The methods compared in main-paper Table~\ref{tab:main}.
  All of them train the bridge objective (Eq.~\ref{eq:bridge}) on the
  same data in the same task order. Baselines train 15k steps per task on
  Sana and 40k on SD3.5-M. Our step counts are listed in
  Table~\ref{supp:tab:backbones}. Each method is run the way it was
  designed, as described below. Prefix-sequential GS and naive
  sequential results at $k$ tasks are read from the 16-task run after
  task $k$. The joint oracle and PCA-recompute are retrained for each
  stream length.}
  \label{supp:tab:baselines}
  \begin{tabular}{@{}p{0.22\linewidth}p{0.74\linewidth}@{}}
  \toprule
  Method & How it works and how it is run \\
  \midrule
  Ours & Each task is stored as coefficients on the shared atoms plus its
  own residual. At inference only that task's adapter is merged into the
  frozen weights. \\
  Independent adapters & A separate rank-16 LoRA is trained from the base
  model for every task. Nothing is shared, and each task runs with its
  own adapter. \\
  Prefix-sequential GS & Each task gets its own adapter, made orthogonal
  to all earlier adapters by Gram--Schmidt, with no shared atoms. Because
  it was trained on top of them, task $k$ only works with adapters $1$ to
  $k$ switched on. Run as a single model with every adapter on, it falls
  to 16.87, 15.41, 13.31 and 8.19\,dB at 4, 8, 12 and 16 tasks. \\
  PCA-recompute & Our reimplementation of Share \cite{kaushik2026share}.
  The shared basis is rebuilt by PCA after every task, so earlier tasks
  are re-expressed in the new basis and drift. \\
  O-LoRA \cite{wang2023olora} & Sequential rank-16 adapters. Earlier
  adapters are frozen and stay on, and a penalty ($\lambda=0.5$) pushes
  each new adapter towards orthogonality. \\
  InfLoRA \cite{liang2024inflora} & Each new down-projection is fixed
  orthogonal to the earlier ones and only the up-projection is trained.
  All adapters stay on. \\
  Naive sequential & A single adapter is fine-tuned on one task after
  another. \\
  Joint oracle & A single adapter is trained on all tasks at once with the
  same total budget. It is not continual and serves as a reference. \\
  Degraded input & The degraded image itself, scored against the ground
  truth. \\
  \bottomrule
  \end{tabular}
  \end{table}

\paragraph{Retrained all-in-one models.} OneRestore, InstructIR,
MoCE-IR, BioIR and AdaIR are trained from scratch on our data with their own
architecture, loss and crop size, using AdamW at $0.9\times10^{-4}$,
weight decay $10^{-4}$, gradient accumulation 4 and clipping 0.9. The
sequential version is trained with 15k steps per task and the joint version the
same total on all tasks mixed. Conditioned models receive oracle
per-task CLIP text embeddings from our prompt set, which favors them.
After every stage we evaluate all seen tasks on 50 unseen images.

\paragraph{Verification gates.} Zero forgetting requires that every
  task is stored exactly and that no later task can change it. Stored
  residuals are truncated SVDs kept in floating point, so three
  properties are checked in full 64-bit precision after every consolidation stage: exact
  re-expression of the new task, orthonormality of the atoms, and
  orthogonality of every residual to the atoms. Exact re-expression
  requires the new task, rebuilt from its coefficients and residual, to
  match the trained adapter to a relative error below $10^{-5}$, and the
  run is stopped otherwise. Orthonormality requires the inner products of
  the atoms to deviate from the identity by less than $10^{-6}$.
  Orthogonality requires the projection of each residual onto the atoms,
  relative to the task's update, to stay below $10^{-5}$. The measured
  worst values over all 14 runs are $3.1\times10^{-6}$,
  $2.5\times10^{-8}$ and $3.5\times10^{-6}$, and every run passes all
  three checks at every stage.

\subsection{Compute and storage}
  \label{supp:impl:compute}\label{supp:compute}\label{supp:storage}

\begin{figure}[htbp!]\centering
  \includegraphics[width=\linewidth]{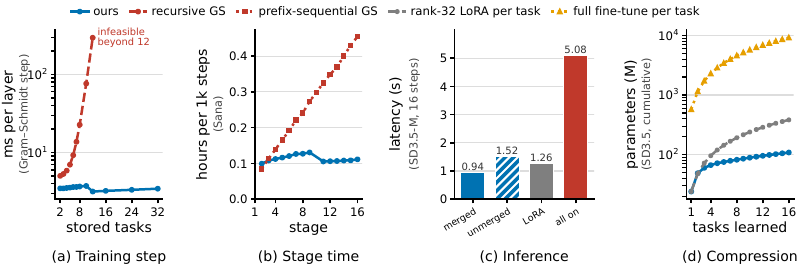}
  \caption{Cost of our design. (a) Time of the orthogonalization step
  per layer as more tasks are stored. (b) Training time per 1k steps at
  each stage on Sana. (c) Time to restore one image on SD3.5 in the four
  settings described in the text. (d) Parameters stored as the SD3.5
  stream grows.}
  \label{supp:fig:cost}
  \end{figure}

  Figure~\ref{supp:fig:cost} looks at what our design costs during
  training, at inference and in storage.

  \paragraph{Training.} Keeping a new task orthogonal to everything already stored costs the same whether we have stored two tasks or thirty-two. We
  compute it in the small space spanned by the adapters' ranks instead of
  the full weight space, so it takes 3.2 to 3.7\,ms per layer from 2 up
  to 32 stored tasks, while the naive recursive version already needs
  295\,ms at 12 (panel a). Concretely, with $m$ stored references of rank $r$ on an $o\times i$ layer and $T$ tokens, we cache an $m\times m$ Gram matrix once per
  stage, and each training step then costs $O(mr^2(o+i))+O(T(o+i)mr)$
  operations, without ever forming an $o\times i$ matrix. Over a whole stream our
  time per stage stays flat, while prefix-sequential GS slows down
  fivefold because it has to run every earlier adapter in the forward pass
  (panel b). Shrinking the rank helps as well: on FLUX.1-dev a training
  step stays near 1.0\,s for the whole stream, against 2.1\,s by task 16
  if every task keeps its full rank (Note: Inference time reported also include pass through a massive diffusion backbone each time.).

  \paragraph{Inference.} Panel c compares four ways of running one
  restoration task on SD3.5.
  \begin{itemize}
  \item \emph{Merged} is how we deploy. The task's update is added into
  the frozen weights once, so sampling costs exactly as much as the
  original model, 0.94\,s for 16 steps.
  \item \emph{Unmerged} runs our shared and private parts as two extra
  low-rank branches instead. It gives the same output and takes 1.52\,s.
  \item \emph{LoRA} is a single ordinary rank-32 adapter kept as a branch,
  at 1.26\,s.
  \item \emph{All on} keeps all 16 stored adapters active at once, which
  is how O-LoRA, InfLoRA and prefix-sequential GS have to run. It takes
  5.08\,s, over five times slower than ours.
  \end{itemize}

  \rev{5byY}{Table~\ref{supp:tab:cost} compares per-step cost against O-LoRA and InfLoRA on Sana under matched settings. Ours trains $1.7\times$ faster per step with 22--28\% less peak GPU memory and samples $6.8\times$ faster, at about 20\% more FLOPs per step.}

  \begin{table}[htbp!]\centering\footnotesize{\revcolor
  \caption{\rev{5byY}{Per-step cost after 15 stored tasks on the same A100, backbone, batch and resolution, each method in its own configuration.}}
  \label{supp:tab:cost}
  \begin{tabular}{lcccc}
  \toprule
  Method & Train s/step & Peak memory & TFLOPs/step & Sampling s/step\\
  \midrule
  Independent adapters & 0.11 & 4.0\,GB & 2.40 & 0.015\\
  Ours & 0.26 & 10.8\,GB & 3.02 & 0.015\\
  O-LoRA & 0.44 & 13.8\,GB & 2.54 & 0.103\\
  InfLoRA & 0.44 & 14.9\,GB & 2.53 & 0.103\\
  \bottomrule
  \end{tabular}}
  \end{table}

  \paragraph{Storage.} Consolidation also keeps the model small (panel
  d). The first task is absorbed into 32 shared atoms per layer, and every
  later task stores only its coefficients on those atoms plus a residual
  whose rank shrinks from 32 to 4. After 16 SD3.5 tasks this comes to
  108M parameters, 30M for the shared atoms and 78M for the residuals.
  Sixteen separate rank-32 LoRAs would need 382M and sixteen full
  fine-tunes 9.2B, so we store the stream $3.5\times$ more compactly than
  independent adapters and $85\times$ more compactly than full
  fine-tuning, and the gap grows with every task. Share, in contrast, grows
  in memory as it rebuilds its basis and runs out of host memory on the
  16-task SD3.5 stream (Figure~\ref{fig:memory}). One practical detail:
  finished stages must move their cached Gram matrices off the GPU,
  otherwise a 16-task run fills 73\,GB of caches by stage 10.

% \subsection{Task Controllability}
% \label{sec:control}

% Each task deploys alone through Eq.~\eqref{eq:forward} and any
% subset of tasks composes additively
% \begin{equation}
% y=W_0x+\sum_{t\in\text{active}}\alpha_t\big(S\gamma_t+R_t\big)x,
% \qquad
% \Big\lVert\sum_t\alpha_tR_t\Big\rVert_F^{2}=\sum_t\alpha_t^2\norm{R_t}^2.
% \label{eq:compose}
% \end{equation}
% The cross terms vanish exactly because residuals are mutually
% orthogonal. This is the Pythagorean theorem in the Frobenius inner
% product. Scaling $\alpha_t$ therefore moves the output along task $t$'s
% direction without rotating any other task's. Two inference-time controls follow with no retraining. Any stored
% subset of tasks deploys together on demand (\emph{composition}). Each
% $\alpha_t$ acts as an independent strength dial for its task
% (\emph{strength control}).

\section{Formal Proofs and Theoretical Setup}
\label{supp:proofs}

This section gives the setup and proofs for Sections 2 and 3 of the main paper, stating each standard result briefly where it is used.

\subsection{Setup and Assumptions}
\label{supp:setup}

We formalize continual learning as the adaptation of a pre-trained generative backbone through sequential low-rank updates. We analyze a single target layer with a frozen base weight matrix $W_0\in\R^{o\times i}$, holding all other layers fixed; the same argument applies to each adapted layer in turn. Adapters are $o\times i$ matrices, compared with the Frobenius inner product $\ip{X}{Y}=\operatorname{tr}(X^\top Y)$ and its norm $\norm{X}$. We write $\|\cdot\|_2$ for the Euclidean norm of vectors, $P_{\mathcal V}$ for the orthogonal projection onto a linear subspace $\mathcal V\subseteq\R^{o\times i}$, $T_\rho(M)$ for the best rank-$\rho$ approximation of a matrix $M$ with singular values $\sigma_1(M)\ge\sigma_2(M)\ge\dots$, and $\mathrm{tail}_\rho(M)=\big(\sum_{j>\rho}\sigma_j(M)^2\big)^{1/2}$ for what that approximation leaves out.

Suppose the network has processed $t-1$ tasks. Its memory consists of $c$ orthonormal atoms spanning the shared subspace $\Sspan=\mathrm{span}\{A_1,\dots,A_c\}$ and the stored residuals spanning $\Qspan=\mathrm{span}\{R_s\}_{s<t}$. Writing $S\gamma=\sum_{j}\gamma_jA_j$, task $s$ is stored as $S\gamma_s+R_s$. Each residual is made orthogonal to the atoms and to the earlier residuals when it is formed. Later atom appends subtract $\ip{R}{A}A$ from every stored residual, which keeps each residual orthogonal to the atoms but lets residuals of different tasks overlap slightly, so they need not stay mutually orthogonal. The storage truncation below perturbs orthogonality to the atoms only at the storage floor (measured leakage at most $3.5\times10^{-6}$), and the capacity analysis treats it as exact. A new adapter may use the atoms but must avoid the stored residuals, so its private part lives in the \emph{free complement} $\Wspan=(\Sspan\oplus\Qspan)^{\perp}$. Since $\Qspan$ is spanned by $t-1$ matrices, $K_t=\dim\Qspan\le t-1$.

Task $t$ provides $S_t$ i.i.d.\ samples from its data distribution $\mathcal D_t$. We evaluate an adapter $D$ by its \emph{population risk} $\risk(D)=\E_{\mathcal D_t}\,\ell\big((W_0{+}D)x, y\big)$, the expected loss over the true data distribution, and train on its finite-sample counterpart, the empirical risk $\erisk(D)$. We write $h_D$ for the predictor $x\mapsto(W_0+D)x$ and $\risk(h_D)=\risk(D)$. The trainable parameters are the coefficients $\gamma\in\R^c$ on the atoms and a rank-$\rho_t$ factor $d$, the product of the two LoRA matrices, which the Gram--Schmidt step projects onto the free complement before it enters the forward pass. Given a norm bound $b>0$, continual learning is empirical risk minimization over the constrained hypothesis class
\begin{equation}
\Hyp_t=\Big\{\,h_D,\;\; D=S\gamma+P_{\Wspan}(d) \;:\;\; \operatorname{rank}(d)\le\rho_t,\;\; \|\gamma\|_2^2+\norm{d}^2\le b^2 \,\Big\}.
\label{eq:class}
\end{equation}
The rank limit applies to the trained factor $d$; the stored residual $P_{\Wspan}(d)$ can have higher rank. Because $S\gamma\perp P_{\Wspan}(d)$, the atoms are orthonormal and projections do not increase norms, every adapter in $\Hyp_t$ has $\norm{D}\le b$.

\begin{assumption}[Regularity]
\label{as:reg}
The loss $\ell(\cdot,y)$ is $L$-Lipschitz in the network prediction and takes values in $[0,\ell_{\max}]$, and inputs satisfy $\|x\|_2\le 1$.
\end{assumption}

This makes the risk Lipschitz in the adapter. For any adapters $D,D'$,
\begin{equation}
\big|\ell\big((W_0{+}D)x,y\big)-\ell\big((W_0{+}D')x,y\big)\big|
\le L\,\|(D-D')x\|_2\le L\,\norm{D-D'},
\label{eq:lip}
\end{equation}
because the spectral norm is at most the Frobenius norm. Taking expectations, $|\risk(D)-\risk(D')|\le L\norm{D-D'}$, and the same holds for $\erisk$.

\begin{assumption}[Oracle adapter]
\label{as:oracle}
Task $t$ has an oracle adapter $D_t^*$ with $\norm{D_t^*}\le b$ and $\nabla\risk(D_t^*)=0$, inducing the predictor $h^*$. Its private component is $E_t=D_t^*-P_{\Sspan}(D_t^*)$, everything outside the atom span, including any part that falls into $\Qspan$. Its overlap with the stored residuals is $\beta_t=\norm{P_{\Qspan}D_t^*}/\norm{D_t^*}$.
\end{assumption}

\begin{assumption}[Restricted strong convexity]
\label{as:sc}
The population risk is $\lambda$-strongly convex on the subspace $\Sspan\oplus\Wspan\oplus\mathrm{span}\{D_t^*\}$, which contains every feasible adapter and the oracle: for $D$ in it, $\risk(D)-\risk(D_t^*)\ge\tfrac{\lambda}{2}\norm{D-D_t^*}^2$. For our quadratic bridge objective, $\lambda$ is a measurable property of each layer's data rather than a modeling assumption (median $4.5\times10^{-3}$ across layers), and the bounds below hold per layer with that layer's $\lambda$.
\end{assumption}

This is the quadratic lower bound of a strongly convex function \citep[Thm.~2.1.8]{nesterov2018}, whose linear term vanishes because $\nabla\risk(D_t^*)=0$.

% ------------------------------------------------------------------------
\subsection{Error Analysis: Exactness and Zero Forgetting}

The Eckart--Young--Mirsky theorem \citep{eckart1936,mirsky1960} states that $T_\rho(M)$ is the closest matrix of rank at most $\rho$ to $M$ in Frobenius norm, at distance exactly $\mathrm{tail}_\rho(M)$.

\paragraph{Proposition 1 (Zero forgetting).} \emph{Let $D_t$ be task $t$'s adapter as trained and $\widehat D_t^{(n)}$ its stored representation after task $n\ge t$. If the storage truncation discards at most a fraction $\varepsilon$ of the residual's energy and $\nu_t$ atoms are appended after task $t$, then $\norm{\widehat D_t^{(n)}-D_t}\le(1+\nu_t)\sqrt{\varepsilon}\,\norm{D_t}$ for every $n\ge t$.}

\begin{proof}[Proof of Proposition 1]
At storage time, task $t$'s residual $R_t$ is factorized by a truncated SVD that discards a tail with at most a fraction $\varepsilon$ of $\norm{R_t}^2$. By Eckart--Young--Mirsky this changes the residual by at most $\sqrt{\varepsilon}\,\norm{R_t}$, and $\norm{R_t}\le\norm{D_t}$ because $R_t$ is orthogonal to $S\gamma_t$. So the first stored adapter is within $\sqrt{\varepsilon}\,\norm{D_t}$ of $D_t$.

Afterwards, task $t$'s state changes only when consolidation appends a new unit atom $A$. The update is $R \mapsto R - \ip{R}{A}A$ and $\gamma \mapsto (\gamma, \ip{R}{A})$, so the atom takes over exactly the component of $R$ along $A$ and the reconstructed adapter does not move:
\begin{align*}
S'\gamma' + R'
&= S\gamma + \ip{R}{A}A + (R - \ip{R}{A}A)
= S\gamma + R.
\end{align*}
The new residual is then stored again with the same truncation budget, which moves the adapter by at most $\sqrt{\varepsilon}$ times the residual's norm. Both the projection and the truncation shrink the residual, so its norm stays at most $\norm{R_t}\le\norm{D_t}$, and each append adds at most $\sqrt{\varepsilon}\,\norm{D_t}$ to the error. After $\nu_t$ appends the error is at most $(1+\nu_t)\sqrt{\varepsilon}\,\norm{D_t}$. Since at most $c_{\max}-c_0$ atoms are ever appended, the bound holds for every later task, independent of stream length and arrival order. With $\varepsilon=10^{-11}$ and $c_{\max}-c_0\le16$ in all our runs it stays below $6\times10^{-5}$, and the measured error is at most $3.1\times10^{-6}$.
\end{proof}

% ------------------------------------------------------------------------
\subsection{Capacity and Learnability Proofs}

\paragraph{Proposition S1 (Capacity bounds).} \emph{Every adapter in $\Hyp_t$ is at distance at least $\norm{P_{\Qspan}D_t^*}$ from the oracle, and some adapter in $\Hyp_t$ is at distance at most $\big(\norm{P_{\Qspan}D_t^*}^2+\mathrm{tail}_{\rho_t}(P_{\Wspan}D_t^*)^2\big)^{1/2}$.}

\begin{proof}[Proof of Proposition S1]
The subspaces $\Sspan$, $\Qspan$ and $\Wspan$ are mutually orthogonal and together span $\R^{o\times i}$, so the oracle splits as $D_t^* = D_S + D_Q + D_W$ with $D_S=P_{\Sspan}D_t^*$, $D_Q=P_{\Qspan}D_t^*$ and $D_W=P_{\Wspan}D_t^*$.

For the upper bound we build one feasible adapter. We pick $\gamma$ with $S\gamma = D_S$, possible because the atoms are an orthonormal basis of $\Sspan$, and the factor $d = T_{\rho_t}(D_W)$. This candidate lies in $\Hyp_t$: $d$ has rank at most $\rho_t$, and $\|\gamma\|_2^2+\norm{d}^2\le\norm{D_S}^2+\norm{D_W}^2\le\norm{D_t^*}^2\le b^2$, using that truncating singular values cannot increase the norm and Assumption~\ref{as:oracle}. Its $\Sspan$ part is exact and it has no $\Qspan$ part, so
\begin{align*}
\norm{D - D_t^*}^2
&= \norm{D_Q}^2 + \norm{P_{\Wspan}\big(D_W - T_{\rho_t}(D_W)\big)}^2
\le \norm{D_Q}^2 + \mathrm{tail}_{\rho_t}(D_W)^2 ,
\end{align*}
where the equality uses $D_W\in\Wspan$ and the inequality that projections do not increase norms, followed by Eckart--Young--Mirsky.

For the lower bound, every adapter in $\Hyp_t$ lies in $\Sspan\oplus\Wspan$ and has no component in $\Qspan$, so $\norm{D - D_t^*}\ge\norm{P_{\Qspan}(D - D_t^*)}=\norm{D_Q}$.
\end{proof}

\paragraph{Theorem B (Capacity loss under coherence).} \emph{Under Assumption~\ref{as:sc}, every $h\in\Hyp_t$ satisfies $\risk(h) - \risk(h^*) \ge \frac{\lambda}{2}\,\beta_t^2 \norm{D_t^*}^2$.}

\begin{proof}[Proof of Theorem B]
Let $h=h_D$. By the lower bound of Proposition S1, $\norm{D - D_t^*}\ge\norm{P_{\Qspan} D_t^*}=\beta_t\norm{D_t^*}$. Both $D$ and $D_t^*$ lie in the subspace of Assumption~\ref{as:sc} and $\nabla\risk(D_t^*)=0$ by Assumption~\ref{as:oracle}, so $\risk(h) - \risk(h^*) \ge \frac{\lambda}{2}\norm{D-D_t^*}^2\ge\frac{\lambda}{2}\beta_t^2\norm{D_t^*}^2$.
\end{proof}

We now bound the overlap when tasks are incoherent. Let $\widehat R_s=R_s/\norm{R_s}$. We say the stream is \emph{$\mu$-incoherent at task $t$} if $|\ip{\widehat R_s}{\widehat R_{s'}}|\le\mu$ for all $s\neq s'<t$ and $|\ip{\widehat R_s}{E_t}|\le\mu\norm{E_t}$ for all $s<t$. This is the incoherence of the main paper stated for the stored residuals, which are exactly the directions the constraint locks. Since residuals are orthogonal to the atoms, $\ip{\widehat R_s}{D_t^*}=\ip{\widehat R_s}{E_t}$. The proof uses Gershgorin's circle theorem \citep[Thm.~6.1.1]{horn2012}: every eigenvalue of a square matrix $G$ lies within $\sum_{k\ne j}|G_{jk}|$ of some diagonal entry $G_{jj}$.

\paragraph{Proposition S2 (Overlap under incoherence).} \emph{Let $G_t$ be the Gram matrix of the normalized stored residuals. If the stream is $\mu$-incoherent at task $t$ and $\lambda_{\min}(G_t)>0$, then}
\begin{equation*}
\norm{P_{\Qspan}D_t^*}\le\frac{\mu\sqrt{K_t}}{\sqrt{\lambda_{\min}(G_t)}}\,\norm{E_t}\le\frac{\mu\sqrt{K_t}}{\sqrt{1-\mu(K_t-1)}}\,\norm{E_t},
\end{equation*}
\emph{where the second inequality requires $\mu(K_t-1)<1$.}

\begin{proof}[Proof of Proposition S2]
Choose $K_t$ linearly independent normalized residuals $u_1,\dots,u_{K_t}$ among the $\widehat R_s$ that span $\Qspan$, and let $G_t$ be their Gram matrix, $(G_t)_{jk}=\ip{u_j}{u_k}$. With $w_j = \ip{u_j}{D_t^*}$, the projection onto the span of a non-orthonormal basis is $\norm{P_{\Qspan}D_t^*}^2 = w^\top G_t^{-1} w$. Incoherence gives $|w_j|\le\mu\norm{E_t}$, so $\|w\|_2^2\le K_t\mu^2\norm{E_t}^2$ and
\begin{equation*}
\norm{P_{\Qspan}D_t^*}^2
\le \frac{\|w\|_2^2}{\lambda_{\min}(G_t)}
\le \frac{K_t\,\mu^2 \norm{E_t}^2}{\lambda_{\min}(G_t)} .
\end{equation*}
For the second form, $G_t$ has unit diagonal and off-diagonal entries at most $\mu$ in absolute value, so Gershgorin gives $\lambda_{\min}(G_t) \ge 1 - \mu(K_t - 1)$. Taking square roots gives both claims.
\end{proof}

The bound increases with $K_t$, so it also holds with $K_t$ replaced by any larger count such as $\dim(\Sspan\oplus\Qspan)$, the form used in the main paper. In our streams $\lambda_{\min}(G_t)\ge0.34$ in every layer. Incoherence is also the typical case: a uniformly random direction in the $m=o\cdot i$ dimensions of a layer puts an expected fraction $K_t/m\le1.5\times10^{-4}$ of its energy into $\Qspan$ in every layer we adapt \citep[Ch.~5]{vershynin2018}.

For the estimation error we use two standard tools. Hoeffding's inequality states that for a fixed adapter, with loss values in $[0,\ell_{\max}]$, $\Pr\big(|\risk(D)-\erisk(D)|>\xi\big)\le2\exp(-2S_t\xi^2/\ell_{\max}^2)$. To apply it to the whole class at once we cover it by finitely many points. Candès and Plan \citep[Lemma~3.1]{candes2011tight} show that $o\times i$ matrices of rank at most $\rho$ and unit Frobenius norm admit an $\eta$-net of at most $(9/\eta)^{(o+i+1)\rho}$ points, and the same volumetric argument covers those of norm at most $b$ with $(9b/\eta)^{(o+i+1)\rho}$ points. A ball of radius $b$ in $\R^c$ needs at most $(3b/\eta)^c$ points \citep[Cor.~4.2.13]{vershynin2018}.

\paragraph{Theorem A (Learning under incoherence).} \emph{Under Assumptions~\ref{as:reg} and~\ref{as:oracle}, let $\hat h$ minimize the empirical risk over $\Hyp_t$ and let $p_t=c+(o+i+1)\rho_t$. If the stream is $\mu$-incoherent at task $t$ and $\lambda_{\min}(G_t)>0$, then with probability at least $1-\delta$}
\begin{align*}
\risk(\hat h)-\risk(h^*)\le\;&
\underbrace{\frac{8Lb}{S_t}+2\ell_{\max}\sqrt{\frac{p_t\ln(9S_t)+\ln(2/\delta)}{2S_t}}}_{\text{estimation}}\\
&+\underbrace{L\Big(\frac{\mu\sqrt{K_t}}{\sqrt{\lambda_{\min}(G_t)}}\norm{E_t}+\mathrm{tail}_{\rho_t}(P_{\Wspan}D_t^*)\Big)}_{\text{approximation}}.
\end{align*}

\begin{proof}[Proof of Theorem A]
Let $h_\circ\in\arg\min_{h \in \Hyp_t} \risk(h)$ be the best predictor in the class, which exists because the class is compact, and split the excess risk as
$\risk(\hat h) - \risk(h^*) = [\risk(\hat h) - \risk(h_\circ)] + [\risk(h_\circ) - \risk(h^*)]$.

\emph{Estimation.} We show that the empirical risk is close to the population risk for every adapter in the class at once, and then use that $\hat h$ minimizes the empirical risk. Let $\Delta=\sup_{h\in\Hyp_t}|\risk(h)-\erisk(h)|$. To control $\Delta$, we cover the class with finitely many adapters. Taking the $\eta$-nets above for $\gamma$ and for $d$ with $\eta=b/S_t$, and noting that $(\gamma,d)\mapsto S\gamma+P_{\Wspan}(d)$ moves the adapter by at most $\|\gamma-\gamma'\|_2+\norm{d-d'}$, every adapter in $\Hyp_t$ lies within $2\eta$ of one of $\mathcal N=(3S_t)^c(9S_t)^{(o+i+1)\rho_t}$ net adapters, so $\ln\mathcal N\le p_t\ln(9S_t)$. Hoeffding's inequality with a union bound over these $\mathcal N$ adapters, solved for the deviation at failure probability $\delta$, shows that with probability at least $1-\delta$ every net adapter has $|\risk-\erisk|\le\xi=\ell_{\max}\sqrt{(\ln\mathcal N+\ln(2/\delta))/(2S_t)}$. Then
\begin{align*}
\risk(\hat h)-\risk(h_\circ)
&=[\risk(\hat h)-\erisk(\hat h)]+[\erisk(\hat h)-\erisk(h_\circ)]\\&\quad+[\erisk(h_\circ)-\risk(h_\circ)]\\
&\le 2\Delta && \text{($\hat h$ minimizes $\erisk$)}\\
&\le 2(\xi+4L\eta) && \text{(Eq.~\eqref{eq:lip})}\\
&\le \frac{8Lb}{S_t}+2\ell_{\max}\sqrt{\frac{p_t\ln(9S_t)+\ln(2/\delta)}{2S_t}} . && \text{(value of $\eta$, $\mathcal N$)}
\end{align*}
The step using Eq.~\eqref{eq:lip} holds because, for any adapter $D$ in
  the class and its nearest net adapter $D'$ (within $2\eta$),
  \begin{equation*}
  |\risk(D)-\erisk(D)|\le|\risk(D)-\risk(D')|+|\risk(D')-\erisk(D')|+|\erisk(D')-\erisk(D)|\le 2L\eta+\xi+2L\eta ,
  \end{equation*}
  where the outer two terms use Eq.~\eqref{eq:lip} and the middle one the
  net bound, so $\Delta\le\xi+4L\eta$. 
  
  For $S_t\ge9$ we have $\ln(9S_t)\le2\ln S_t$ and $p_t\ln S_t\ge1$, so
  $1/S_t\le\sqrt{p_t\ln S_t/S_t}$ and
  $\ln(2/\delta)\le\ln(2/\delta)\,p_t\ln S_t$. Together with
  $p_t=c+(o+i+1)\rho_t\le2\big(c+\rho_t(o+i)\big)$, this gives
  \begin{equation*}
  \risk(\hat h)-\risk(h_\circ)
  \le C\sqrt{\frac{p_t\ln S_t}{S_t}}
  =\tilde{\mathcal O}\Big(\sqrt{\tfrac{c+\rho_t(o+i)}{S_t}}\Big),
  \qquad C=8Lb+2\ell_{\max}\sqrt{1+\tfrac12\ln(2/\delta)},
  \end{equation*}
  where $\tilde{\mathcal O}$ hides the constant $C$ and the factor
  $\ln S_t$. This is the estimation term of the main paper: it scales with
  the parameters of a rank-$\rho_t$ adapter plus $c$ coefficients rather
  than the $o\cdot i$ parameters of unconstrained fine-tuning.

\emph{Approximation.} Here we ask how close the best adapter in the class can get to the oracle. We compare $h_\circ$ with the candidate $D$ of Proposition S1, whose error splits into a locked part and a truncation part, and use $\sqrt{x^2+y^2}\le x+y$:
\begin{align*}
\risk(h_\circ)-\risk(h^*)
&\le \risk(h_D)-\risk(h^*) && \text{($h_\circ$ is best in $\Hyp_t$)}\\
&\le L\norm{D-D_t^*} && \text{(Eq.~\eqref{eq:lip})}\\
&\le L\Big(\norm{P_{\Qspan}D_t^*}+\mathrm{tail}_{\rho_t}(P_{\Wspan}D_t^*)\Big) && \text{(Prop.~S1)}\\
&\le L\Big(\frac{\mu\sqrt{K_t}}{\sqrt{\lambda_{\min}(G_t)}}\norm{E_t}+\mathrm{tail}_{\rho_t}(P_{\Wspan}D_t^*)\Big) . && \text{(Prop.~S2)}
\end{align*}
The first term is what the orthogonality constraint costs and vanishes as tasks become incoherent. The second is what the rank limit costs and vanishes once $\rho_t$ covers the free part of the oracle. Adding the two bounds proves the theorem.
\end{proof}

% ------------------------------------------------------------------------
  \subsection{Probe-Faithfulness in the Linearized Regime}

  The score reading compares short probe adapters instead of fully trained ones. Here we show that, in the linearized regime, the angle between two probes already tracks the angle between the fully trained
  adapters, and does so more closely the longer the probes train.

  \paragraph{Proposition S3 (Probe-faithfulness).} \emph{Fix a layer and $T$ tasks whose inputs share one distribution, so that the linearized objectives $\ell_t(v)=\E\lVert\Phi(x)\,v-y_t\rVert_2^2$ in
  $v=\mathrm{vec}(D)$ share the kernel $\Gamma=\E[\Phi^\top\Phi]$ and differ only in their targets. Let $v_t^*$ solve $\Gamma v_t^*=\E[\Phi^\top y_t]$, suppose $\mathcal V=\mathrm{span}\{v_1^*,\dots,v_T^*\}$
  is invariant under $\Gamma$ with eigenvalues in $[\kappa_-,\kappa_+]$ there, $\kappa_->0$, and let $v_t(\tau)$ be the probe after training time $\tau$ by gradient flow from $v=0$. With
  $f_\pm=1-e^{-\kappa_\pm\tau}$ and $r=f_+/f_-\ge1$, for every pair of tasks}
  \begin{equation*}
  \big|\cos\angle(v_s(\tau),v_t(\tau))-\cos\angle(v_s^*,v_t^*)\big|\le 2\big(r^2-1\big),
  \end{equation*}
  \emph{and $r$ decreases toward $1$ as the probes train longer.}

  \begin{proof}[Proof of Proposition S3]
  \emph{Every probe is the same filter applied to its oracle.} The gradient of $\ell_t$ is $2\Gamma(v-v_t^*)$, so gradient flow from $0$ gives $v_t(\tau)=F\,v_t^*$ with $F=I-e^{-\Gamma\tau}$ (absorbing the
  factor $2$ into $\tau$). The filter $F$ is the same for every task, and on $\mathcal V$ it is symmetric with eigenvalues in $[f_-,f_+]$. If all eigenvalues were equal ($r=1$), $F$ would only rescale and
  every angle would be preserved exactly. The bound measures how much the uneven stretching can change an angle.

  \emph{How much the filter bends an angle.} Let $a,b$ be the unit vectors along $v_s^*$ and $v_t^*$, and write $F^2/f_-^2=I+H$, where $H$ is symmetric with eigenvalues in $[0,\omega]$ and $\omega=r^2-1$. Then
  \begin{equation*}
  \cos\angle(Fa,Fb)=\frac{\langle Fa,Fb\rangle}{\|Fa\|_2\|Fb\|_2}=\frac{a^\top b+a^\top Hb}{\zeta},
  \end{equation*}
  where $\zeta=\sqrt{(1+a^\top Ha)(1+b^\top Hb)}$ lies in $[1,1+\omega]$. Subtracting $\cos\angle(a,b)=a^\top b$ gives
  \begin{equation*}
  \big|\cos\angle(Fa,Fb)-a^\top b\big|=\frac{\big|a^\top b\,(1-\zeta)+a^\top Hb\big|}{\zeta}\le\omega+\omega=2(r^2-1),
  \end{equation*}
  using $|a^\top b|\le1$, $|1-\zeta|\le\omega$, $|a^\top Hb|\le\omega$ and $\zeta\ge1$.

  \emph{Longer probes are more faithful.} Since $\frac{d}{d\tau}\ln(1-e^{-\kappa\tau})=\phi(\kappa\tau)/\tau$ with the decreasing function $\phi(x)=x/(e^x-1)$, we get $\frac{d}{d\tau}\ln
  r=\big(\phi(\kappa_+\tau)-\phi(\kappa_-\tau)\big)/\tau\le0$, so $r$ does not increase and tends to $1$.
  \end{proof}

\section{More Experiments}

\label{supp:results}

This section adds perceptual metrics, every continual-learning baseline
side by side, the ablations, the pre-flight task-probe validation, training
dynamics, strength control and more examples.

\subsection{Quality beyond PSNR}
\label{supp:metrics}

On the SD3.5 stream we score our model and the joint oracle on the same
40 validation images per task (Table~\ref{supp:tab:paired}). Ours
matches the oracle on PSNR, SSIM and LPIPS, even though the oracle sees
all 16 datasets at once and ours learns them one at a time.
Table~\ref{supp:tab:fullval} extends this to every baseline on the
8-task Sana stream with six metrics. Ours, the independent adapters and
PCA-recompute lead on every metric, ahead of the joint oracle, while
the methods that run all adapters together fall far behind, so their
collapse in Table~\ref{tab:main} holds for perceptual metrics too.
Tables~\ref{supp:tab:sd35full} and~\ref{supp:tab:backbones-pertask}
give per-task results for SD3.5 and for all six backbones.

\begin{table}[htbp!]\centering\small
\caption{SD3.5, 16 tasks: ours against the joint oracle on the same 40
validation images per task, averaged over tasks.}
\label{supp:tab:paired}
\begin{tabular}{lccc}
\toprule
& PSNR$\uparrow$ & SSIM$\uparrow$ & LPIPS$\downarrow$ \\
\midrule
Degraded input & 18.80 & 0.650 & 0.370 \\
Joint oracle & 24.16 & \best{0.759} & 0.178 \\
Ours & \best{24.24} & 0.756 & \best{0.176} \\
\bottomrule
\end{tabular}
\end{table}

\begin{table}[htbp!]\centering\footnotesize
\setlength{\tabcolsep}{4pt}
\caption{Sana, 8 tasks, full validation sets. Methods that keep all
adapters on are marked with $\dagger$.}
\label{supp:tab:fullval}
\begin{tabular}{lcccccc}
\toprule
& PSNR$\uparrow$ & SSIM$\uparrow$ & LPIPS$\downarrow$ & NIQE$\downarrow$ &
BRISQUE$\downarrow$ & MUSIQ$\uparrow$\\
\midrule
Ours & 21.75 & 0.624 & 0.211 & \best{4.07} & 17.0 & 60.9\\
Independent adapters & \best{21.89} & \best{0.629} & \best{0.207} & 4.12 & 17.1 & 61.3\\
PCA-recompute & 21.63 & 0.622 & 0.210 & \best{4.07} & \best{16.8} & \best{61.8}\\
Joint oracle & 20.96 & 0.614 & 0.230 & 4.22 & 18.4 & 60.8\\
Naive sequential & 16.92 & 0.509 & 0.392 & 5.33 & 29.8 & 56.3\\
Prefix-sequential GS$^\dagger$ & 16.30 & 0.522 & 0.364 & 5.20 & 27.4 & 56.8\\
O-LoRA$^\dagger$ & 10.44 & 0.377 & 0.633 & 12.9 & -- & 47.5\\
InfLoRA$^\dagger$ & 10.17 & 0.372 & 0.632 & 12.2 & -- & 47.9\\
\bottomrule
\end{tabular}\\[2pt]
{\footnotesize BRISQUE is undefined on some of the near-constant images
that O-LoRA and InfLoRA produce.}
\end{table}

\begin{table}[htbp!]\centering\footnotesize
\setlength{\tabcolsep}{4pt}
\caption{SD3.5, 16 tasks: our model per task on the full validation
sets. FID is given for the four generative tasks only.}
\label{supp:tab:sd35full}
\begin{tabular}{lccccccc}
\toprule
Task & $n$ & PSNR$\uparrow$ & SSIM$\uparrow$ & LPIPS$\downarrow$ &
NIQE$\downarrow$ & MUSIQ$\uparrow$ & FID$\downarrow$ \\
\midrule
Haze removal            & 100 & 26.67 & 0.877 & 0.048 & 3.94 & 63.2 & -- \\
Rain streaks            & 100 & 28.71 & 0.786 & 0.093 & 3.91 & 68.6 & -- \\
Desnowing               & 100 & 26.45 & 0.884 & 0.104 & 4.30 & 58.1 & -- \\
Raindrop (day)          & 100 & 18.96 & 0.445 & 0.379 & 4.82 & 64.3 & -- \\
Shadow removal          & 100 & 28.20 & 0.848 & 0.094 & 4.31 & 62.4 & -- \\
Denoise                 &  37 & 26.69 & 0.771 & 0.118 & 3.20 & 70.3 & -- \\
Motion deblur           & 100 & 26.97 & 0.770 & 0.132 & 5.56 & 42.9 & -- \\
Over-exposure           & 100 & 21.36 & 0.806 & 0.123 & 3.77 & 63.1 & -- \\
Defocus deblur          & 100 & 20.76 & 0.585 & 0.321 & 5.68 & 52.1 & -- \\
JPEG correction         &  54 & 26.52 & 0.774 & 0.087 & 3.24 & 71.6 & -- \\
Real super-resolution   &  71 & 30.11 & 0.881 & 0.083 & 5.83 & 64.0 & -- \\
Colorization            & 100 & 24.17 & 0.889 & 0.152 & 4.21 & 69.2 & 70.0 \\
Low-light               &  86 & 22.85 & 0.744 & 0.154 & 3.61 & 64.2 & -- \\
Old photo               & 100 & 21.90 & 0.821 & 0.207 & 4.60 & 69.0 & 82.6 \\
Face inpainting         & 100 & 24.11 & 0.863 & 0.155 & 5.64 & 52.3 & 60.2 \\
Extreme dark relighting & 100 & 17.77 & 0.471 & 0.534 & 6.61 & 38.2 & 279.7 \\
\midrule
Mean                    &     & 24.51 & 0.763 & 0.174 & 4.57 & 60.8 & -- \\
\bottomrule
\end{tabular}
\end{table}

\begin{table}[htbp!]\centering\footnotesize
\setlength{\tabcolsep}{4pt}
\caption{Per-task PSNR (dB) of our model on all six backbones after 16
tasks, grid protocol, tasks in stream order.}
\label{supp:tab:backbones-pertask}
\begin{tabular}{lcccccc}
\toprule
Task & SD1.5 & Sana & SD3.5-M & Sana-4.8B & FLUX.1-dev & PixelGen \\
\midrule
Haze removal            & 25.95 & 22.33 & 27.07 & 23.27 & 24.58 & 22.60 \\
Rain streaks            & 27.24 & 24.83 & 29.48 & 25.63 & 29.10 & 29.51 \\
Desnowing               & 24.98 & 22.66 & 27.44 & 22.78 & 25.76 & 23.51 \\
Raindrop (day)          & 18.12 & 17.59 & 20.35 & 17.76 & 19.90 & 18.74 \\
Shadow removal          & 24.04 & 22.38 & 24.48 & 22.16 & 25.31 & 23.37 \\
Denoise                 & 22.35 & 21.07 & 26.25 & 22.15 & 26.17 & 27.38 \\
Motion deblur           & 27.92 & 26.05 & 31.87 & 26.23 & 31.35 & 27.80 \\
Over-exposure           & 17.31 & 17.45 & 18.42 & 17.35 & 19.58 & 17.41 \\
Defocus deblur          & 18.76 & 18.15 & 17.89 & 18.11 & 17.38 & 18.28 \\
JPEG correction         & 21.98 & 20.59 & 25.30 & 20.74 & 24.66 & 26.46 \\
Real super-resolution   & 27.46 & 26.78 & 31.97 & 27.29 & 31.14 & 32.88 \\
Colorization            & 26.35 & 25.51 & 25.78 & 25.74 & 26.33 & 20.94 \\
Low-light               &  7.73 & 18.45 & 19.76 & 19.87 & 18.43 & 17.26 \\
Old photo               & 18.56 & 17.47 & 21.54 & 18.15 & 23.43 & 19.32 \\
Face inpainting         & 20.20 & 19.25 & 22.63 & 21.80 & 21.65 & 21.60 \\
Extreme dark relighting & 12.27 & 16.09 & 15.67 & 17.12 & 17.91 & 18.05 \\
\midrule
Mean                    & 21.33 & 21.04 & 24.12 & 21.63 & 23.92 & 22.82 \\
\bottomrule
\end{tabular}
\end{table}

\subsection{Continual-learning baselines}
\label{supp:clbaselines}

\begin{figure}[htbp!]\centering
\includegraphics[width=\linewidth]{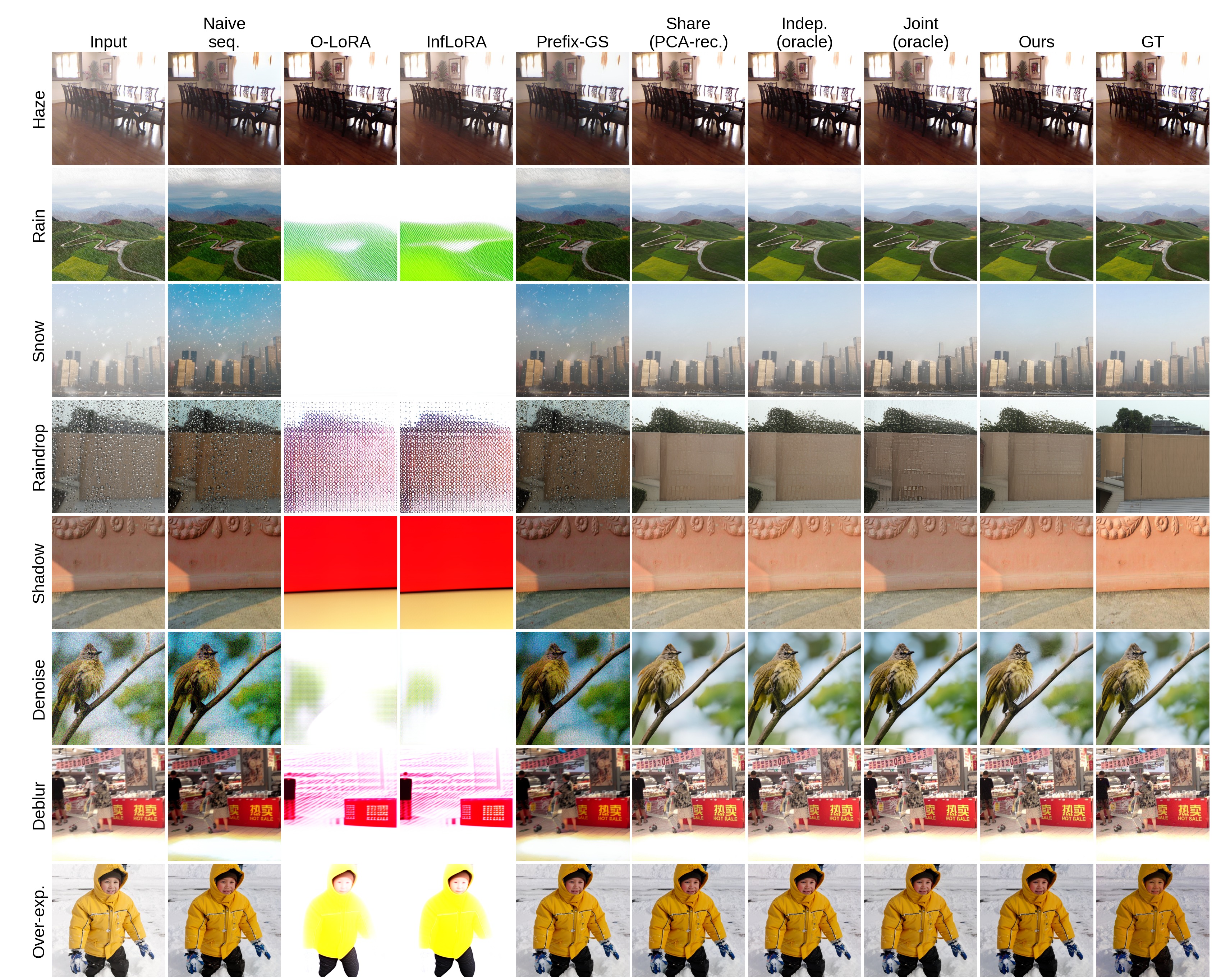}
\caption{All continual-learning baselines on the 8-task Sana stream,
one validation image per task. Prefix-sequential GS is shown with
every adapter on.}
\label{supp:fig:clbaselines}
\end{figure}

\begin{figure}[htbp!]\centering
\includegraphics[width=\linewidth]{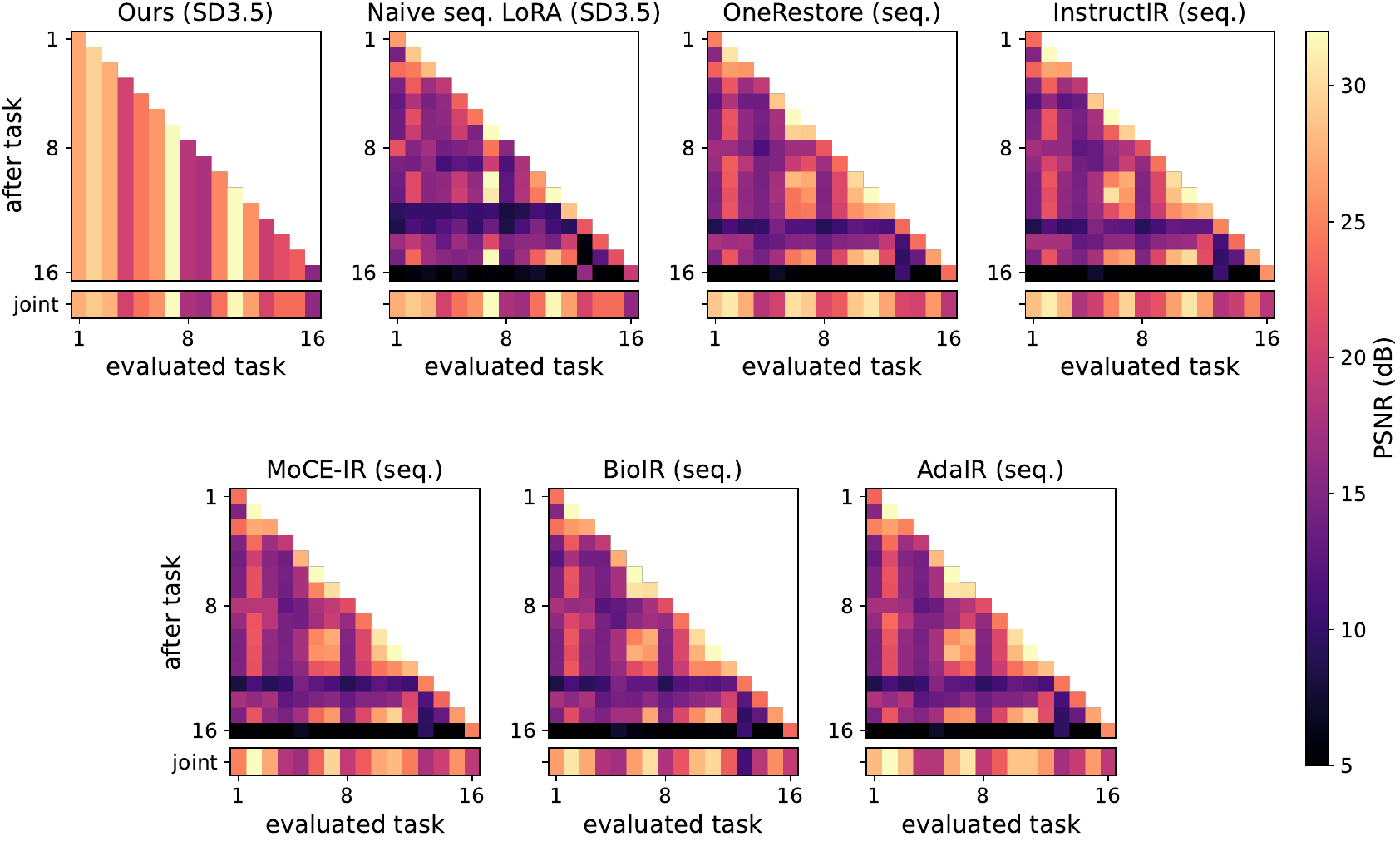}
\caption{PSNR of every task (columns) after every training stage
(rows) on the 16-task stream, with the joint oracle below each map.}
\label{supp:fig:forgetting}
\end{figure}

Figure~\ref{supp:fig:clbaselines} shows one image per task for every
method on the 8-task Sana stream. O-LoRA and InfLoRA turn many images
into flat color or noise, naive sequential training and
prefix-sequential GS with all adapters on leave the degradation in
place, and ours restores the scene as well as the oracles do.
Figure~\ref{supp:fig:forgetting} follows every task after every stage of
the 16-task stream. Each of our columns stays at its arrival quality,
while naive sequential training and all five all-in-one models lose
earlier tasks as new ones arrive. Those models learn each new task well,
at 19 to 38\,dB, and reach 23.6 to 25.5\,dB on the first 8 tasks when
trained jointly, yet they end at 6.3 to 6.7\,dB after the 16-task
stream. Approximate orthogonality does not prevent this either. O-LoRA
pushes the cosine between its adapters down to $4.3\times10^{-4}$ and
InfLoRA makes its down-projections orthogonal to $6.4\times10^{-9}$, yet
both lose more than 6\,dB when their adapters run together, because the interference lives in the full
update, which ours keeps orthogonal to $9.5\times10^{-9}$. In standard
continual-learning terms our backward transfer is exactly zero, and on
SD3.5 our final accuracy of 24.12\,dB comes within 0.5\,dB of what
naive sequential training reaches right after learning each task, while
the naive learner itself ends at 6.98\,dB.

\rev{yUhn, Wske}{
% \textbf{Task-aware evaluation.}
\latestrev{Wske}{\textbf{Ground-truth task-ID comparison.}}
The inference configuration affects methods that accumulate adapters across tasks. O-LoRA and InfLoRA learn task $k$ with adapters $1,\ldots,k$ active. We therefore evaluate these methods both with all 16 adapters active and with only the adapters available when each task was trained. The latter uses the known task identity to select the corresponding adapter configuration. \latestrev{Wske}{
This additional comparison uses ground-truth task identities
and does not replace the original all-adapters-active
evaluation in Table~2.
}

Table~\ref{supp:tab:taskid} compares these inference settings on held-out images from the 16-task Sana benchmark. All methods are evaluated on identical degraded inputs. With known task identities, COLORS achieves 21.30\,dB compared with 19.89\,dB for O-LoRA and 19.74\,dB for InfLoRA. When all adapters are active, COLORS also retains substantially higher quality (16.46\,dB compared with 9.73 and 9.98\,dB). Independent adapters, Share, and prefix-sequential GS achieve comparable reconstruction quality in the task-aware setting.
}

\begin{table}[htbp!]
\centering
\footnotesize
{\revcolor
\caption{\rev{yUhn, Wske}{
Ground-truth task-ID adapter selection and
all-adapters-active inference on the 16-task Sana benchmark. All methods are evaluated on identical degraded inputs.
}}
\label{supp:tab:taskid}
\begin{tabular}{llccc}
\toprule
Method & Task ID & PSNR$\uparrow$ & SSIM$\uparrow$ & LPIPS$\downarrow$\\
\midrule
Degraded input & -- & 18.93 & 0.659 & 0.364\\
O-LoRA, all adapters active & no & 9.73 & 0.461 & 0.510\\
InfLoRA, all adapters active & no & 9.98 & 0.453 & 0.485\\
Ours, all adapters active & no & 16.46 & 0.501 & 0.428\\
\midrule
O-LoRA, adapters $1..k$ & yes & 19.89 & 0.606 & 0.278\\
InfLoRA, adapters $1..k$ & yes & 19.74 & 0.601 & 0.288\\
Prefix-sequential GS, adapters $1..k$ & yes & 21.36 & 0.631 & 0.218\\
Independent adapters & yes & 21.19 & 0.628 & 0.224\\
PCA-recompute (Share) & yes & 21.33 & 0.630 & 0.227\\
Ours & yes & 21.30 & 0.625 & 0.231\\
\bottomrule
\end{tabular}
}
\end{table}

\rev{5byY}{
\textbf{Matched training budgets.}
The Sana configurations use 20k steps per task in
main-paper Table~2 and 25k in Table~4, compared with
15k for the continual-learning baselines (Table~7). To isolate the effect of this difference, we additionally evaluate all methods on an 8-task Sana stream using the same 15k-step budget per task.

As shown in Table~\ref{supp:tab:matched}, COLORS achieves 21.40 and 21.42\,dB across two seeds, outperforming O-LoRA (20.83\,dB) and InfLoRA (20.34\,dB). Share and independent adapters achieve 21.68 and 21.89\,dB, respectively. The SD3.5-M comparisons already use matched budgets of 40k steps per task.
}

\begin{table}[htbp!]
\centering
\footnotesize
{\revcolor
\caption{\rev{5byY}{
Comparison under matched training budgets on the 8-task Sana stream. All methods use 15k steps per task and are evaluated on identical inputs.
}}
\label{supp:tab:matched}
\begin{tabular}{lc}
\toprule
Method & PSNR$\uparrow$\\
\midrule
O-LoRA & 20.83\\
InfLoRA & 20.34\\
PCA-recompute (Share) & 21.68\\
Independent adapters & 21.89\\
Ours (two seeds) & 21.40 / 21.42\\
\bottomrule
\end{tabular}
}
\end{table}

\subsection{Ablations}
\label{supp:ablations}

% Table~\ref{supp:tab:ablations} changes one design choice at a time on
% Sana. Adaptive rank is essential. Keeping every task at rank 16 fills
% the space that later tasks need, and the stream ends 1\,dB below its
% input instead of 2.4\,dB above it. Adapting cross-attention as well
% also hurts and ends 2\,dB below the input. Gram--Schmidt is what makes
% the guarantees hold, since without it the residuals overlap the shared
% atoms by 0.77 instead of $3\times10^{-6}$. Doubling the atom cap to 48
% changes nothing, so the default cap of 24 is enough. The task order does not matter either. Trained on the 16-task Sana
%   stream in reverse order, ours ends at the same 21.04\,dB as in the
%   forward order, with every exactness check passing. Over three seeds
% our re-expression error stays at $3.0$ to $3.1\times10^{-6}$ and the
% atoms stay orthonormal to $10^{-8}$, while PCA-recompute drifts by 37 to
% 39\% on its worst task every time and naive sequential training ends
% anywhere between 14.4 and 17.1\,dB.

 Table~\ref{supp:tab:ablations} changes one design choice at a time on
Sana. Three choices matter. Letting the rank shrink is essential: if
every task keeps rank 16, early tasks use up the room that later tasks
need, and the stream ends 1\,dB below its input instead of 2.4\,dB above
it. Restricting adapters to self-attention also matters, since adding
cross-attention drops the stream to 2\,dB below its input. Finally,
Gram--Schmidt maintains the separation between shared atoms and
task-specific residuals. Without it, PSNR barely changes, but residual
overlap with the shared atoms increases from $3\times10^{-6}$ to 0.77,
and the \rev{Wske}{relative storage-error bound of
Prop.~\ref{prop:forget} no longer follows. Nevertheless, append-only
consolidation still re-expresses stored adapters accurately (error
$5.8\times10^{-8}$ in a separate 5k-step run without GS).}
\rev{Wske}{Gram--Schmidt also separates shared from task-specific
structure: on the fixed test set, the shared basis carries 79\% of
each task with it and 54\% without it
(Table~\ref{supp:tab:separation}).}
The remaining choices do not matter much. Doubling the shared atom cap
from 24 to 48 has negligible effect, suggesting that the original cap
does not limit performance on this stream. Training the 16-task stream
in reverse order ends at the same 21.04\,dB as the forward order.
Across three random 16-task orderings used for training, our
re-expression error stays at $3.0$ to $3.1\times10^{-6}$ every time,
while PCA-recompute drifts by 37 to 39\% on its worst task and naive
sequential training ends anywhere between 14.4 and 17.1\,dB.

\begin{table}[htbp!]\centering\footnotesize
\setlength{\tabcolsep}{4pt}
\caption{Ablations on Sana, grid protocol. Gain is the PSNR improvement over the degraded input for each run. \rev{Wske}{Table~\ref{supp:tab:separation} additionally compares Gram--Schmidt with and without orthogonalization on identical evaluation inputs.}}
\label{supp:tab:ablations}
\begin{tabular}{llccc}
\toprule
Stream & Variant & PSNR & Gain & Residual overlap \\
\midrule
16 tasks, 25k steps & Ours & 21.04 & $+2.37$ & $2.9\times10^{-6}$ \\
& Fixed rank 16 & 17.40 & $-0.99$ & $2.5\times10^{-6}$ \\
\midrule
8 tasks, 20k steps & Ours & 21.95 & $+0.50$ & $3.0\times10^{-6}$ \\
& With cross-attention & 18.58 & $-2.00$ & $3.0\times10^{-6}$ \\
\midrule
16 tasks, 5k steps & Ours & 20.01 & $+1.87$ & $3.1\times10^{-6}$ \\
& Atom cap 48 & 19.99 & $+1.70$ & -- \\
& No Gram--Schmidt & 19.98 & $+1.23$ & 0.77 \\
\bottomrule
\end{tabular}
\end{table}

\begin{table}[htbp!]\centering\footnotesize{\revcolor
\caption{\rev{Wske, 5byY}{Gram--Schmidt ablation on the 16-task Sana stream (5k steps per task, 80 layers). Both settings use identical evaluation inputs. Overlap and shared-basis fractions are median values.}}
\label{supp:tab:separation}
\begin{tabular}{lcc}
\toprule
 & With GS & Without GS\\
\midrule
Private part vs shared basis (overlap) & $7.5\times10^{-9}$ & 0.37\\
Private parts of different tasks ($|\cos|$) & $9.8\times10^{-10}$ & 0.14\\
Fraction of each task in the shared basis & 0.79 & 0.54\\
PSNR (dB) & 20.32 & 20.34\\
Gain over degraded input (dB) & $+1.39$ & $+1.41$\\
\bottomrule
\end{tabular}}
\end{table}

\subsection{Validating the score reading}
  \label{supp:cert}

  Before a new task is trained, we want to know whether it overlaps with
  tasks we have already stored, because a task that mostly repeats a
  stored one cannot gain much under our orthogonality constraint. The
  score reading answers this cheaply. It trains a small probe adapter for
  each task for a few hundred steps and scores how much the probes of two
  tasks overlap. We check two things: that this cheap score predicts the
  overlap of the fully trained adapters, and that its verdict holds up
  when we actually train the tasks.

  The score is a reliable stand-in for full training. Across all 120
  task pairs it ranks the fully trained overlaps with a Spearman
  correlation of 0.71 to 0.73, and 0.81 when the probes train for 3000
  steps. It barely depends on the random seed, since scores from
  different seeds agree at 0.97 to 0.98. It also transfers across
  architectures: probes trained on SD~1.5 still rank Sana's overlaps at
  0.71, so the score reflects the tasks rather than the network.
  Cheaper shortcuts do not work, as overlaps measured on CLIP or VAE features of task inputs (images) correlate at only 0.02 and $-0.10$.

  Table~\ref{supp:tab:certbattery} then checks the verdicts in practice.
  Each row trains the listed tasks in order and reports how the last task
  fares compared with training it alone. Every natural pair, chain and
  sibling passes, and keeps 99 to 149\% of the gain it reaches on its
  own, so passing tasks lose nothing by being learned after others. The
  three deliberately duplicated tasks are all flagged before training,
  with scores of 0.74 to 0.78, well above the highest natural pair at
  0.60. Once trained, each flagged task either loses part of its gain or
  is absorbed by the shared atoms with a single new atom, which is
  exactly what a task with nothing new to add should do. In short, the
  score reading separates new tasks from repeated ones before any
  training, with a wide margin between the two.

  \begin{table}[htbp!]\centering\footnotesize
  \setlength{\tabcolsep}{3pt}
  \caption{Score-reading validation on Sana, 5k steps per stage. The
  last task of each stream is the one being tested. ``Kept'' is its gain
  over the degraded input relative to the same task trained alone.}
  \label{supp:tab:certbattery}
  \begin{tabular}{llccl}
  \toprule
  Case & Stream & Score & Verdict & Outcome\\
  \midrule
  Pair & haze $\to$ extreme dark & 0.02 & pass & 115\% kept\\
  Pair & JPEG $\to$ colorization & 0.10 & pass & 149\% kept\\
  Pair & rain $\to$ snow & 0.19 & pass & 103\% kept\\
  % Pair & motion blur $\to$ defocus & 0.23 & pass & 18.3\,dB, alone 18.0\\
  Chain & face inpainting, haze $\to$ extreme dark & 0.02 & pass & 111\% kept\\
  Chain & extreme dark, JPEG $\to$ colorization & 0.10 & pass & 131\% kept\\
  Chain & extreme dark, rain $\to$ snow & 0.19 & pass & 99\% kept\\
  Sibling & face inpainting, extreme dark $\to$ low-light & 0.13 & pass & 107\% kept\\
  Duplicate & haze, rain $\to$ rain & \best{0.78} & flag & loses 44\%\\
  Duplicate & face inpainting, low-light $\to$ low-light & \best{0.75} & flag & absorbed, one new atom\\
  Duplicate & extreme dark, face inpainting $\to$ face inpainting & \best{0.74} & flag & absorbed, one new atom\\
  \bottomrule
  \end{tabular}\\[2pt]

  \end{table}

\subsection{Training dynamics and strength control}
\label{supp:dynamics}\label{supp:control}

\begin{figure}[htbp!]\centering
\includegraphics[width=.52\linewidth]{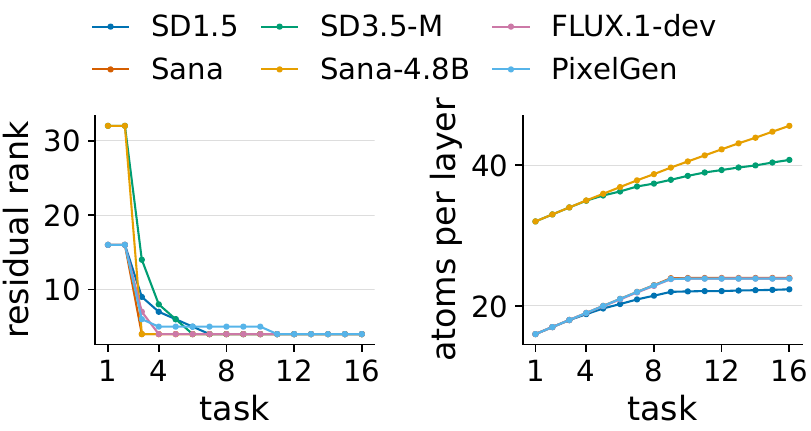}\hfill
\includegraphics[width=.46\linewidth]{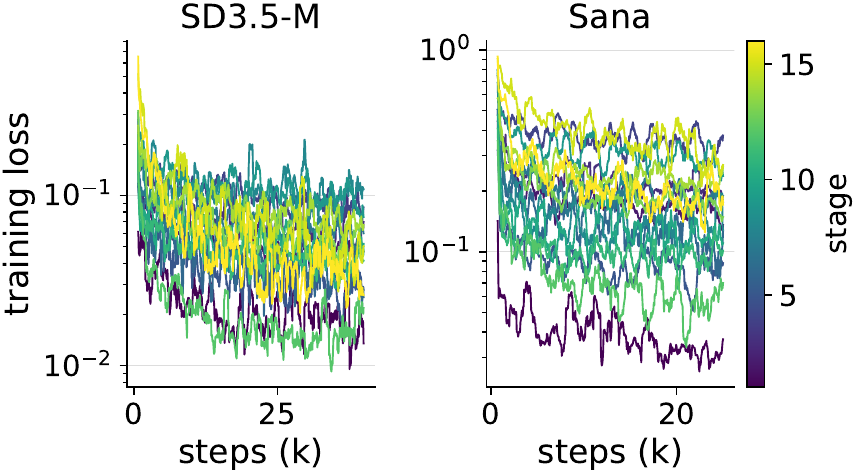}
\caption{Left: residual rank and atoms per layer over the 16-task
stream on all backbones. Right: training loss within each stage,
colored by stage.}
\label{supp:fig:dynamics}
\end{figure}

Figure~\ref{supp:fig:dynamics} shows how the model grows. The residual
rank drops to 4 or 5 within three to seven tasks and ends at 4 on every
backbone, the atoms grow steadily until they reach their cap, and the training loss settles within the first two thousand steps
of every stage. Every stored task can also be scaled at inference by a
strength $\alpha_t$,
\begin{equation}
y=W_0x+\alpha_t\big(S\gamma_t+R_t\big)x,
\label{eq:compose}
\end{equation}
where $\alpha_t=0$ gives the frozen backbone and $\alpha_t=1$ the full
task. Since stored adapters never change, turning one dial cannot
affect any other task. On Sana the rain dial raises PSNR at every step
on every image, from about 8 to about 25\,dB, and the haze dial rises
just as steadily with a Spearman correlation of 1.0. 
Intermediate strengths have no ground truth, so for all 16 tasks we
  use two heuristic checks. The LPIPS
  distance to the fully restored output shrinks at 98.7\% of all dial
  steps, and the KID (Kernel Inception Distance) between our outputs and clean images falls from
  0.063 at $\alpha=0$ to 0.010 at $\alpha=0.5$ and 0.001 at $\alpha=1$,
  so the dial moves every image steadily towards the clean distribution.

\begin{figure}[htbp!]\centering
\includegraphics[width=\linewidth]{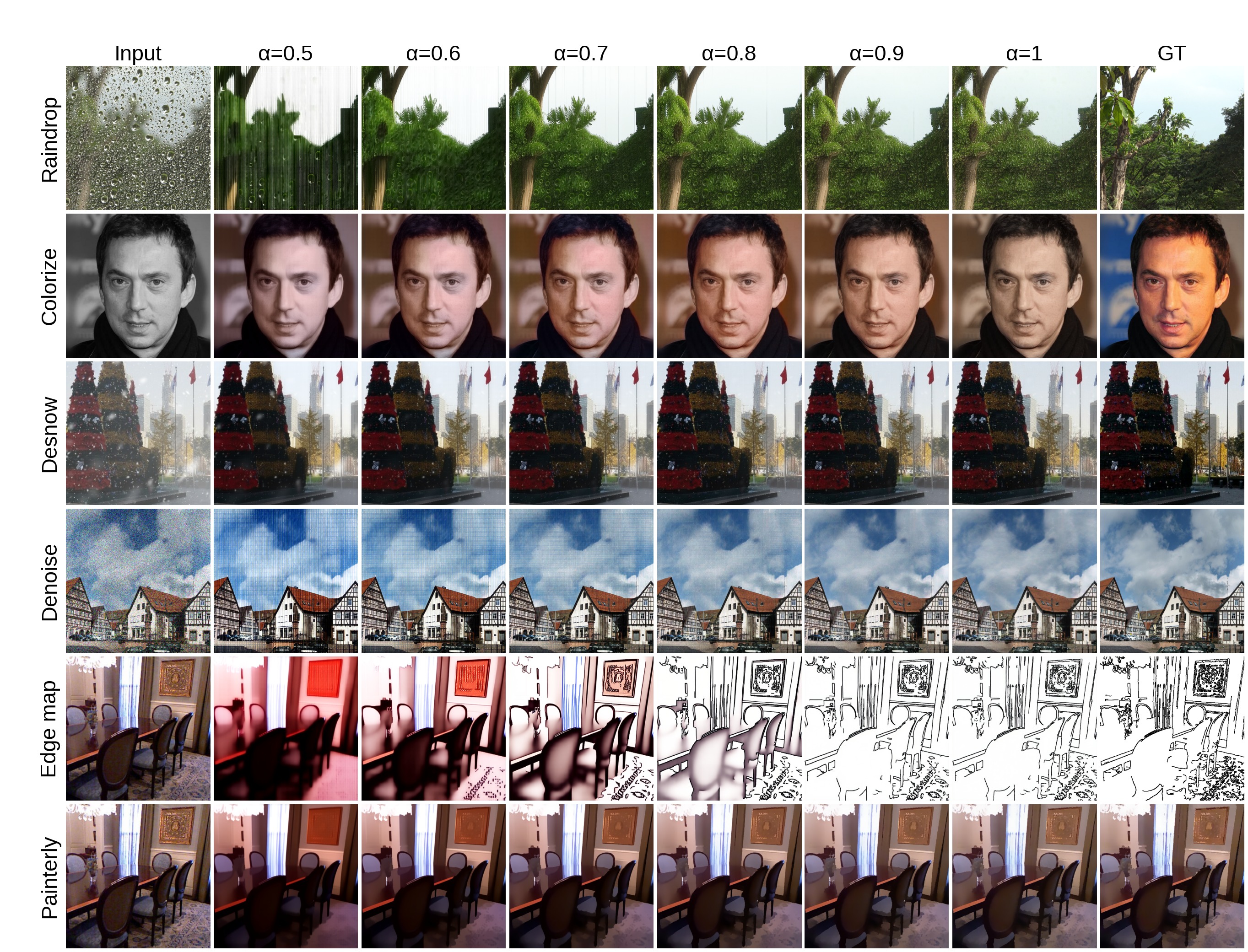}
\caption{Strength control on the remaining tasks, from half strength to
the full adapter at $\alpha=1$. Desnowing and denoising already finish
at about half strength.}
\label{supp:fig:alpha}
\end{figure}

Figure~\ref{supp:fig:alpha} shows the dial on the remaining tasks.

\subsection{Video restoration}
  \label{supp:videoresults}

\begin{figure}[htbp!]\centering
  \includegraphics[width=.7\linewidth]{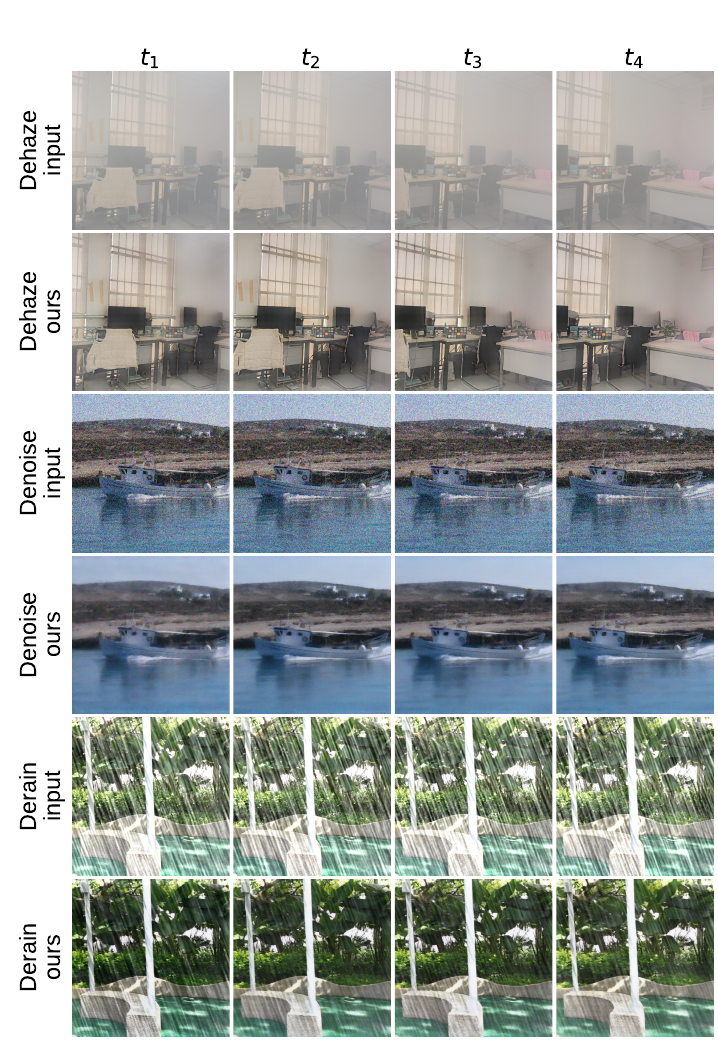}
  \caption{Video restoration on real benchmarks with SANA-Video-2B:
  dehazing on REVIDE, denoising on DAVIS and deraining on RainMotion.
  Each pair of rows shows four evenly spaced frames of one test clip.}
  \label{supp:fig:video}
  \end{figure}

  Our method carries over to video without any change to the code. We
  attach it to SANA-Video-2B, a video diffusion model, and train it on
  five standard video benchmarks one after another: REVIDE for dehazing,
  GoPro for deblurring, KITTI-snow for desnowing, DAVIS with strong
  Gaussian noise for denoising and RainMotion for deraining. Each task
  works on 17-frame clips at 480p, and just as on images, every stored
  task stays exact and the rank of each new task drops to 4 after the
  first two. On the test clips, dehazing lifts PSNR from 14.6 to
  19.5\,dB, denoising from 14.9 to 23.7\,dB and deraining from 15.8 to
  18.8\,dB. Figure~\ref{supp:fig:video} follows one clip per task over
  time, and the restored frames stay consistent from one frame to the
  next.

  We also trained a second video model on DAVIS clips with synthetic
  haze, low light and noise. Across its 12 validation clips, PSNR rises
  from 12.1 to 18.3\,dB for haze, from 8.0 to 18.8\,dB for low light and
  from 20.9 to 24.1\,dB for noise (Figure~\ref{supp:fig:videosyn}). The
  videos in the supplementary material show both models on longer
  stretches, with the input, our result and the ground truth side by
  side.

  \begin{figure}[htbp!]\centering
  \includegraphics[width=.7\linewidth]{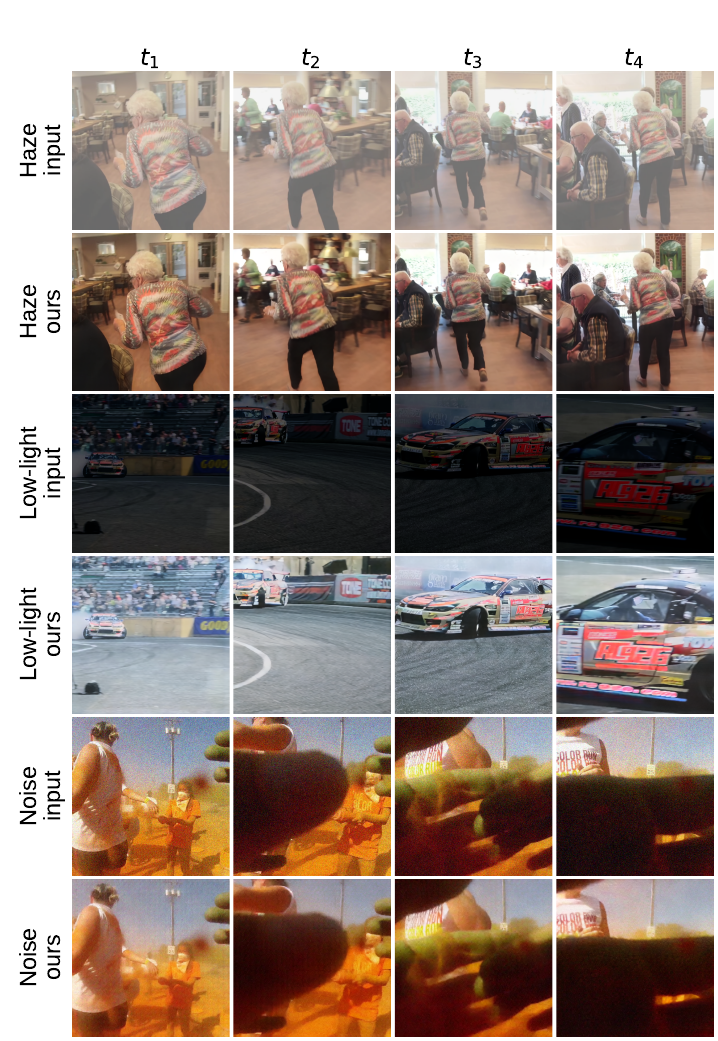}
  \caption{Video restoration with synthetic degradations on DAVIS
  validation clips. Each pair of rows shows four evenly spaced frames of
  one clip.}
  \label{supp:fig:videosyn}
  \end{figure}

\subsection{More examples}
\label{supp:gallery}

\begin{figure}[htbp!]\centering
\includegraphics[width=.85\linewidth]{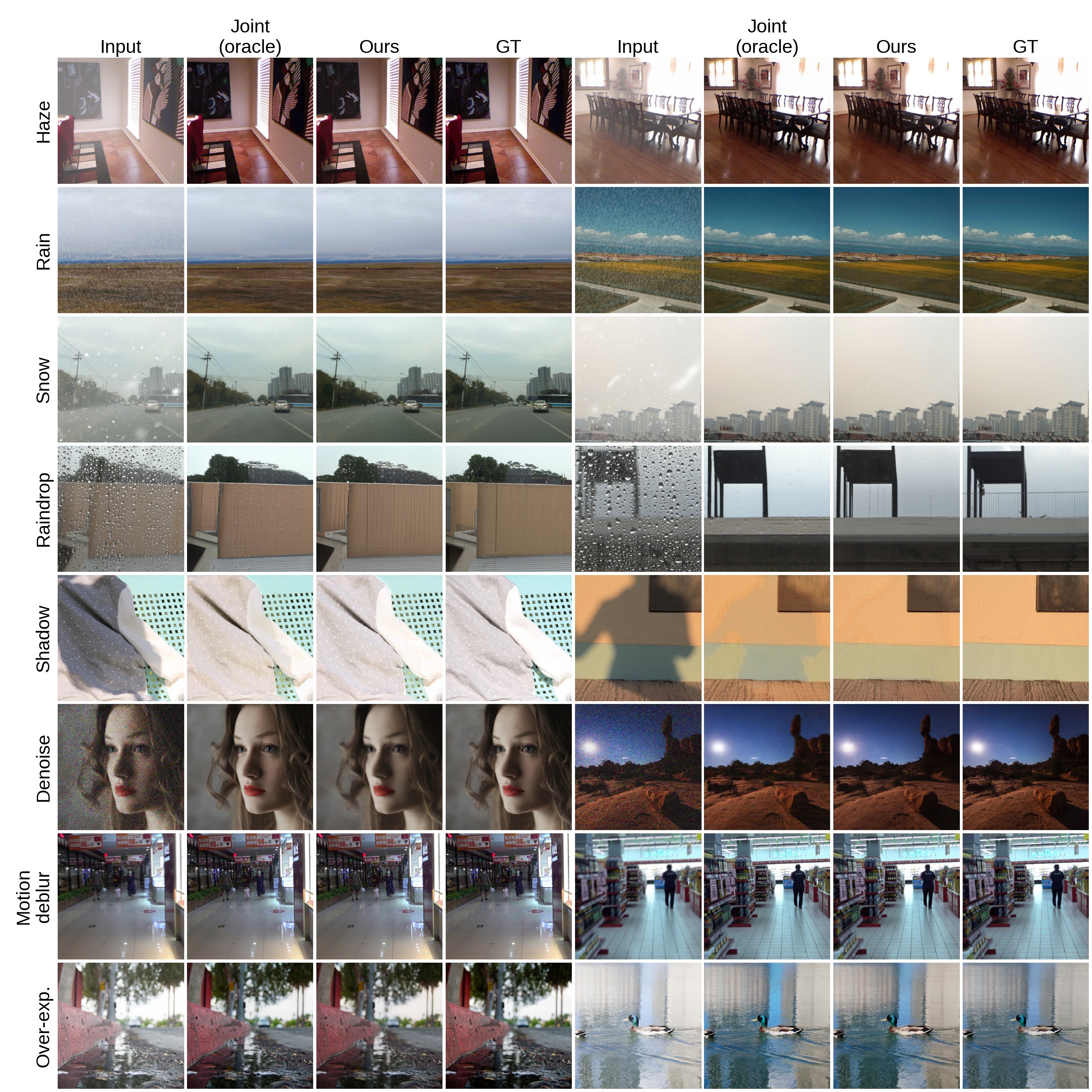}
\caption{SD3.5, first eight tasks of the 16-task stream: input, joint
oracle, ours and ground truth, two images per task.}
\label{supp:fig:gallery}
\end{figure}

\begin{figure}[htbp!]\centering
\includegraphics[width=\linewidth]{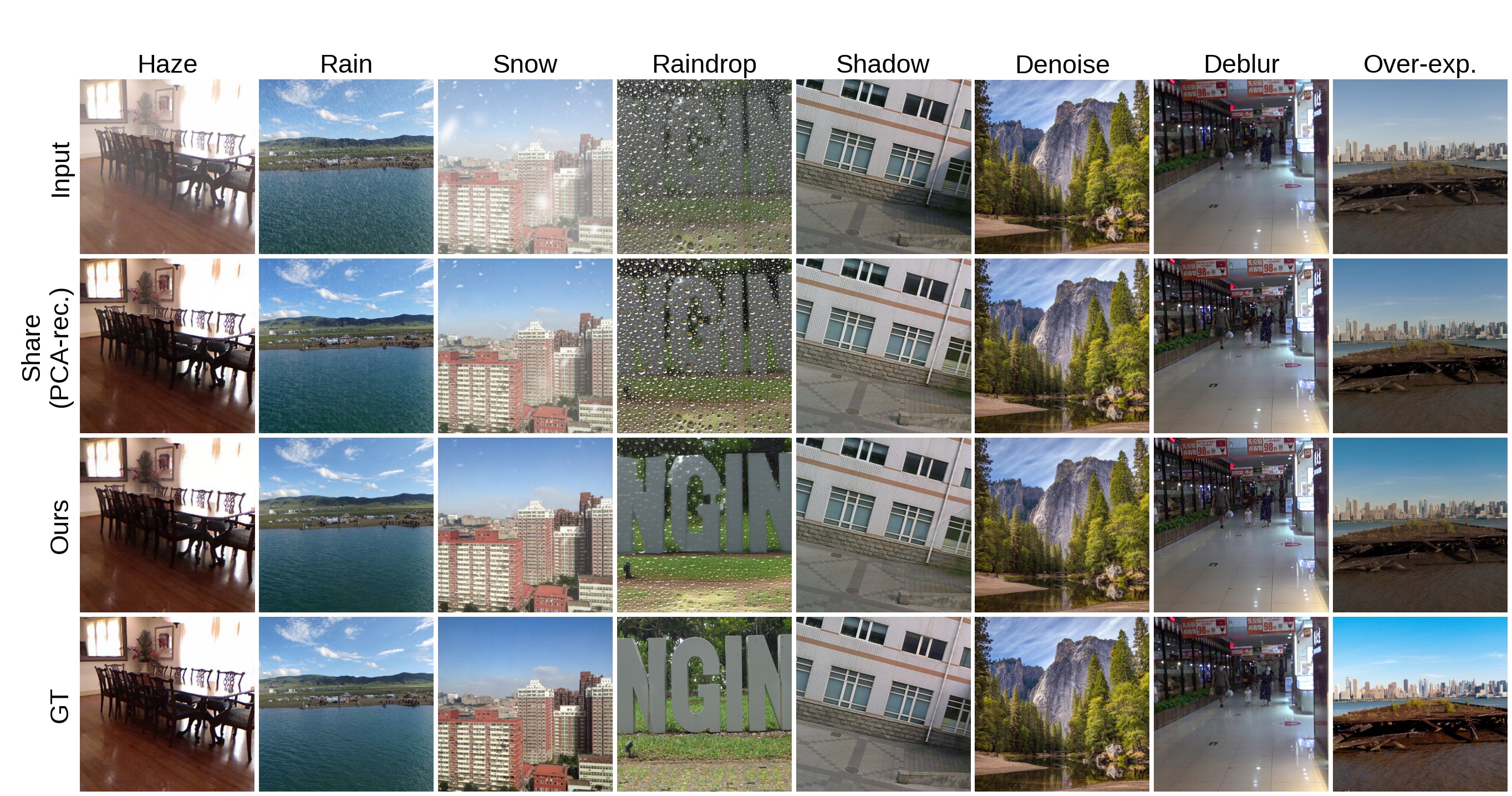}\\[4pt]
\includegraphics[width=\linewidth]{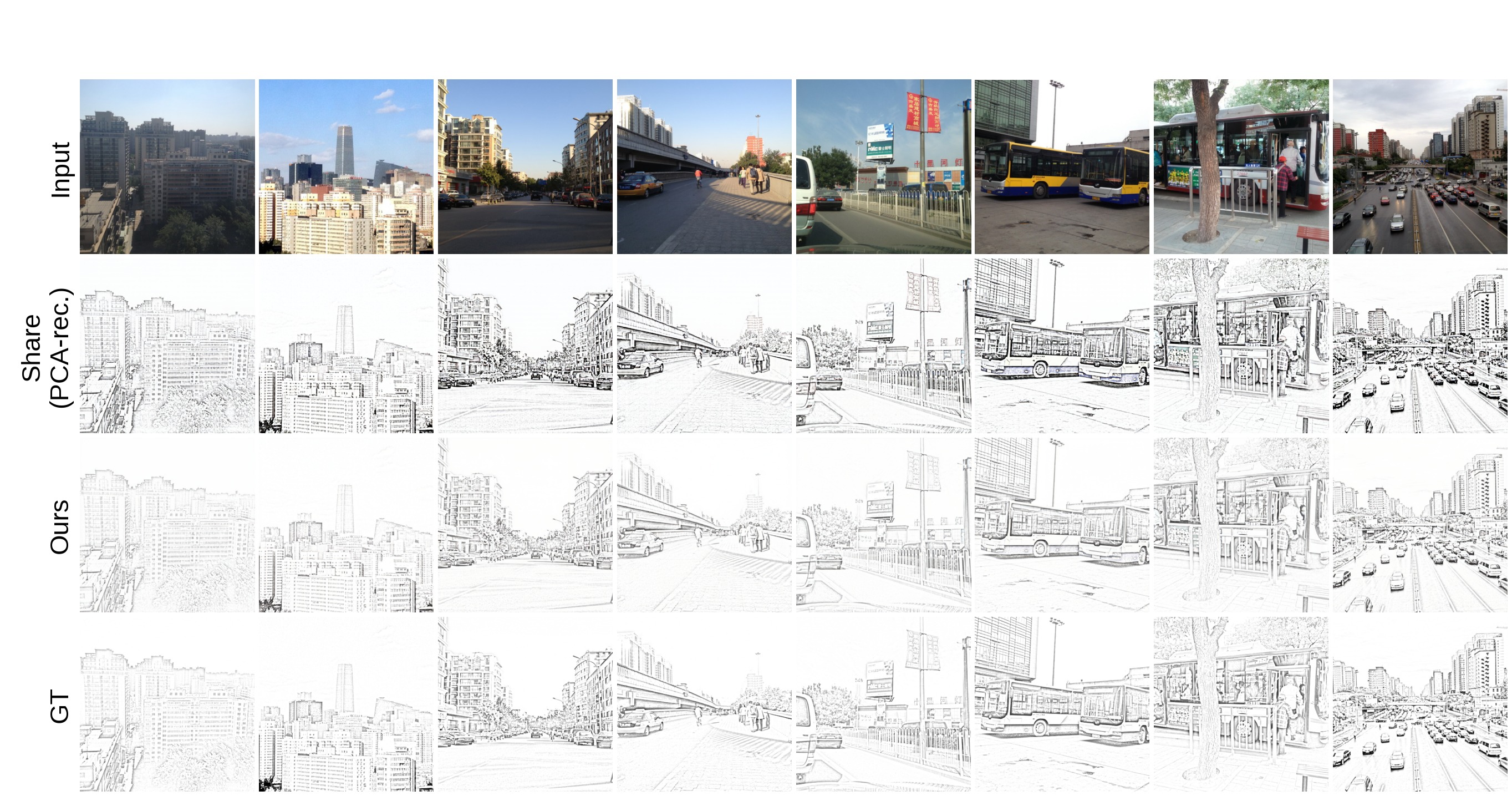}
\caption{Restoration to stylization stream on SD3.5. Top: the eight
restoration tasks after all style tasks are learned. Bottom: pencil
sketch on eight scenes. Rows show input, PCA-recompute, ours and
ground truth.}
\label{supp:fig:diverse}
\end{figure}

Figure~\ref{supp:fig:gallery} compares our SD3.5 model with the joint
oracle on the first eight tasks, and Figure~\ref{supp:fig:diverse}
shows the stream that moves from restoration to stylization. Our styles
follow their targets and the earlier restoration tasks keep their
quality, while PCA-recompute rebuilds its basis for every new style.

\subsection{Consolidating public adapters}
\label{supp:zoo}

\begin{figure}[htbp!]\centering
\includegraphics[width=\linewidth]{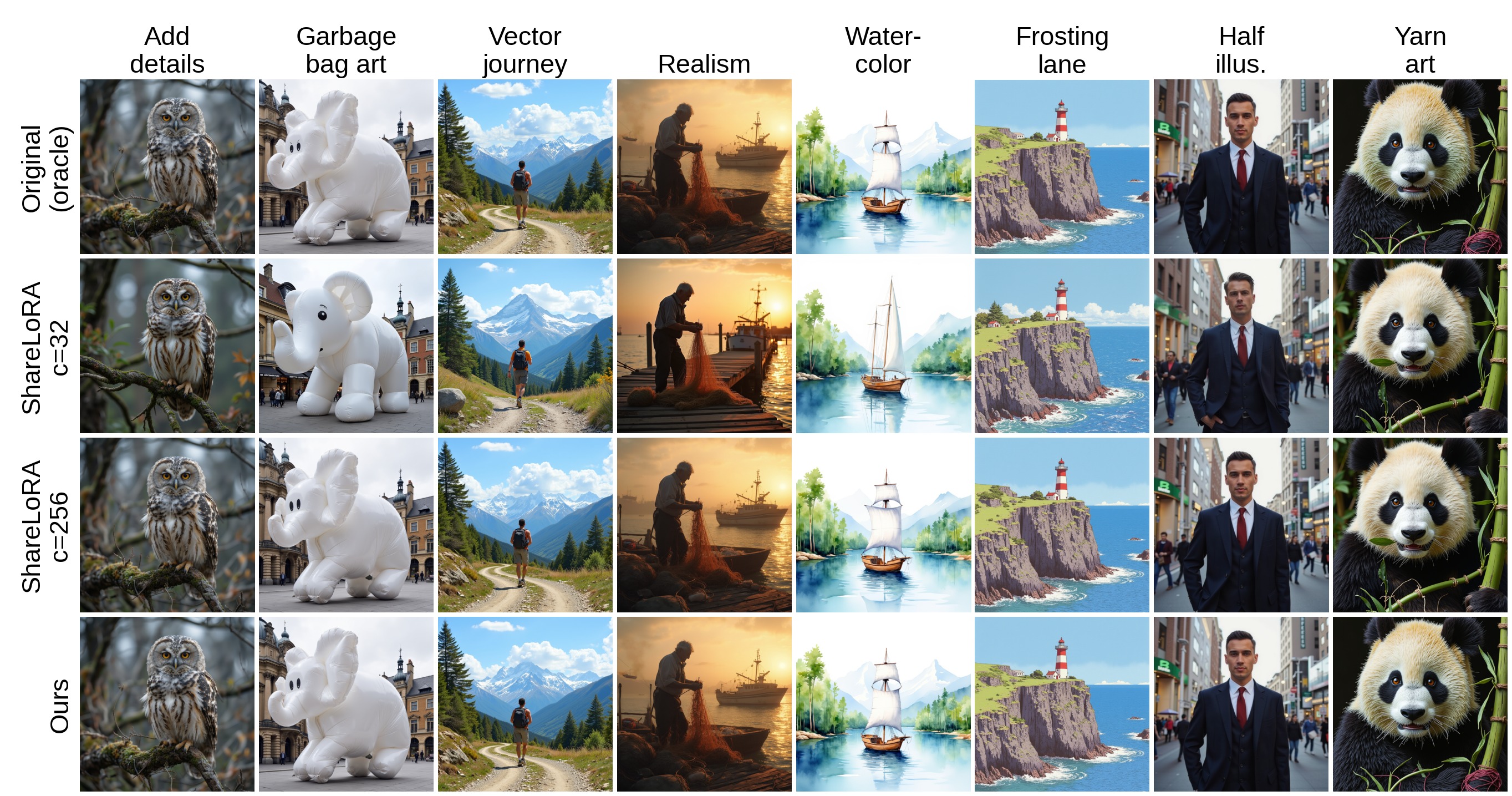}
\caption{The remaining eight public adapters, same layout as the main-paper
figure: original adapter, Share at its
default budget, and ours after all 16 are stored.}
\label{supp:fig:zoo}
\end{figure}

The 16 public FLUX.1-dev adapters are consolidated one at a time in a
fixed order with no training. The one-shot optimum knows all adapters up
front and projects every adapter onto the best shared subspace of each
layer, which is the lowest error a shared basis can reach at a given
budget. Table~\ref{supp:tab:zoo} lists the exact parameter counts behind
each budget of Table~\ref{tab:zoo}, and Figure~\ref{supp:fig:zoo} shows
the eight adapters not in the main paper.

\begin{table}[htbp!]\centering\footnotesize
\caption{Exact storage behind main Table~\ref{tab:zoo} (M
parameters) and mean end-of-stream error (\%) over all 16 adapters.}
\label{supp:tab:zoo}
\begin{tabular}{@{}lrrrrr@{}}
\toprule
budget column & 0.18G & 0.34G & 0.77G & 1.06G & 1.5G \\
\midrule
Share, components $c$ & 32 & 58 & 130 & 180 & 256 \\
Share, parameters & 189 & 343 & 768 & 1064 & 1513 \\
ours, parameters & 163 & 326 & 769 & 1064 & 1423 \\
ours, error & 34.4 & 22.7 & 6.4 & 4.7 & 2.2 \\
\bottomrule
\end{tabular}
\end{table}

\subsection{Additional Comparisons}
\label{supp:additional}

\rev{yUhn,Wske}{
\textbf{Composition on mixed degradations.}
We evaluate whether previously learned task adapters can be combined to restore images with multiple degradations. We use 210 images from CDD-11~\citep{guo2024onerestore}, with 30 images from each of seven mixed-degradation sets. These include haze with rain or snow, low-light with haze, rain or snow, and low-light with haze and either rain or snow. None of the methods were trained on these mixed-degradation images.

For each image, we activate the adapters corresponding to all its degradations with $\alpha_k=1$. COLORS combines the stored updates as $\sum_k(S\gamma_k+R_k)$, while the baselines sum their corresponding task adapters. We also apply each task adapter individually and select the output with the highest ground-truth PSNR. This provides the best possible single-task reference for each image. All methods are evaluated on identical inputs using their trained Sana models.

Table~\ref{supp:tab:compose} shows that COLORS achieves the highest composed PSNR of 15.83\,dB. It is also the only method whose composition improves upon the best single-task result, with an average gain of 0.12\,dB. The improvement reaches 2.71\,dB on low-light and haze (16.23 vs.\ 13.52\,dB). Composition is not beneficial for every combination. For haze with rain or snow, the best single-task result remains 1.3--1.9\,dB higher.
}

\begin{table}[htbp!]
\centering
\footnotesize
{\revcolor
\caption{\rev{yUhn,Wske}{
Composition of stored task adapters on 210 mixed-degradation images from CDD-11. Results are averaged across seven degradation sets. The best single-task result is selected using ground-truth PSNR for each image.
}}
\label{supp:tab:compose}
\begin{tabular}{lcc}
\toprule
Method & Composed PSNR (dB)$\uparrow$ & vs.\ best single (dB)\\
\midrule
Degraded input & 14.88 & --\\
O-LoRA & 13.81 & $-0.04$\\
InfLoRA & 13.25 & $-0.15$\\
Independent adapters (summed) & 15.66 & $-0.19$\\
Ours & 15.83 & $+0.12$\\
\bottomrule
\end{tabular}
}
\end{table}

\rev{Wske}{
\textbf{Independent adapters at matched storage.}
We additionally compare COLORS with independent adapters under the same parameter budget. Each rank-16 independent adapter is compressed to rank 6 using truncated SVD, matching the 34.4M parameters stored by COLORS. This compression preserves at least 99.98\% of each adapter's energy.

On the same evaluation inputs, the rank-6 adapters retain the original rank-16 performance, achieving 21.19\,dB PSNR, 0.628 SSIM and 0.224 LPIPS. COLORS achieves 21.30\,dB, 0.625 and 0.231, respectively. Thus, both methods achieve comparable single-task quality at matched storage. COLORS additionally provides a shared representation that supports task composition (Table~\ref{supp:tab:compose}) while preserving previously learned adapters without drift (Fig.~\ref{fig:curves}d).
}

\rev{Wske}{
\textbf{Selection of shared atom candidates.}
Section~\ref{sec:consolidation} proposes new shared atoms using the mean residual and evaluates them using the squared-energy score in Eq.~\eqref{eq:explained}. We examine why the mean is used to generate candidates rather than directly optimizing this score.

For mutually orthogonal residuals $R_s$, Bessel's inequality bounds the sum of squared projections onto their normalized directions. For a unit atom $A$, this gives
\[
\sum_s \frac{\langle R_s,A\rangle_F^2}
{\|R_s\|_F^2} \leq 1.
\]
Consequently, the score in Eq.~\eqref{eq:explained} cannot exceed the largest residual's fraction of the total energy. For nearly orthogonal residuals, this remains an approximate bound. Direct optimization can therefore favor a direction dominated by a single task rather than one shared across tasks.

We examine this behavior on all 80 layers of the final 16-task Sana model. Table~\ref{supp:tab:eq7} compares the mean-based candidate with one obtained by directly optimizing Eq.~\eqref{eq:explained} through alternating maximization. For the optimized candidates, a single task contributes more than 80\% of the score in every layer. Their median score is 0.197, close to the Bessel bound of 0.215. In comparison, the mean-based candidates have a median effective contribution from 2.96 tasks, with the largest task accounting for 50\% of the score.

These results motivate using the mean residual to propose directions supported by multiple tasks. Equation~\eqref{eq:explained} is then used to determine whether the candidate captures sufficient residual energy to be added to the shared basis.
}

\begin{table}[htbp!]
\centering
\footnotesize
{\revcolor
\caption{\rev{Wske}{
Comparison of shared atom candidates on all 80 layers of the final 16-task Sana model. Values are medians unless otherwise indicated. The Bessel bound is computed from the largest residual's fraction of total energy.
}}
\label{supp:tab:eq7}
\begin{tabular}{lcccc}
\toprule
Candidate & Eq.~\eqref{eq:explained} score & Largest-task share & Effective tasks & Layers $>80\%$ one task\\
\midrule
Mean residual (ours) & 0.088 & 0.50 & 2.96 & 17\%\\
Alternating maximization & 0.197 & 1.00 & 1.00 & 100\%\\
\midrule
Bessel bound & 0.215 & -- & -- & --\\
\bottomrule
\end{tabular}
}
\end{table}

\section{Adaptor Analysis}
\label{supp:analysis}

\begin{figure}[htbp!]\centering
\includegraphics[width=.82\linewidth]{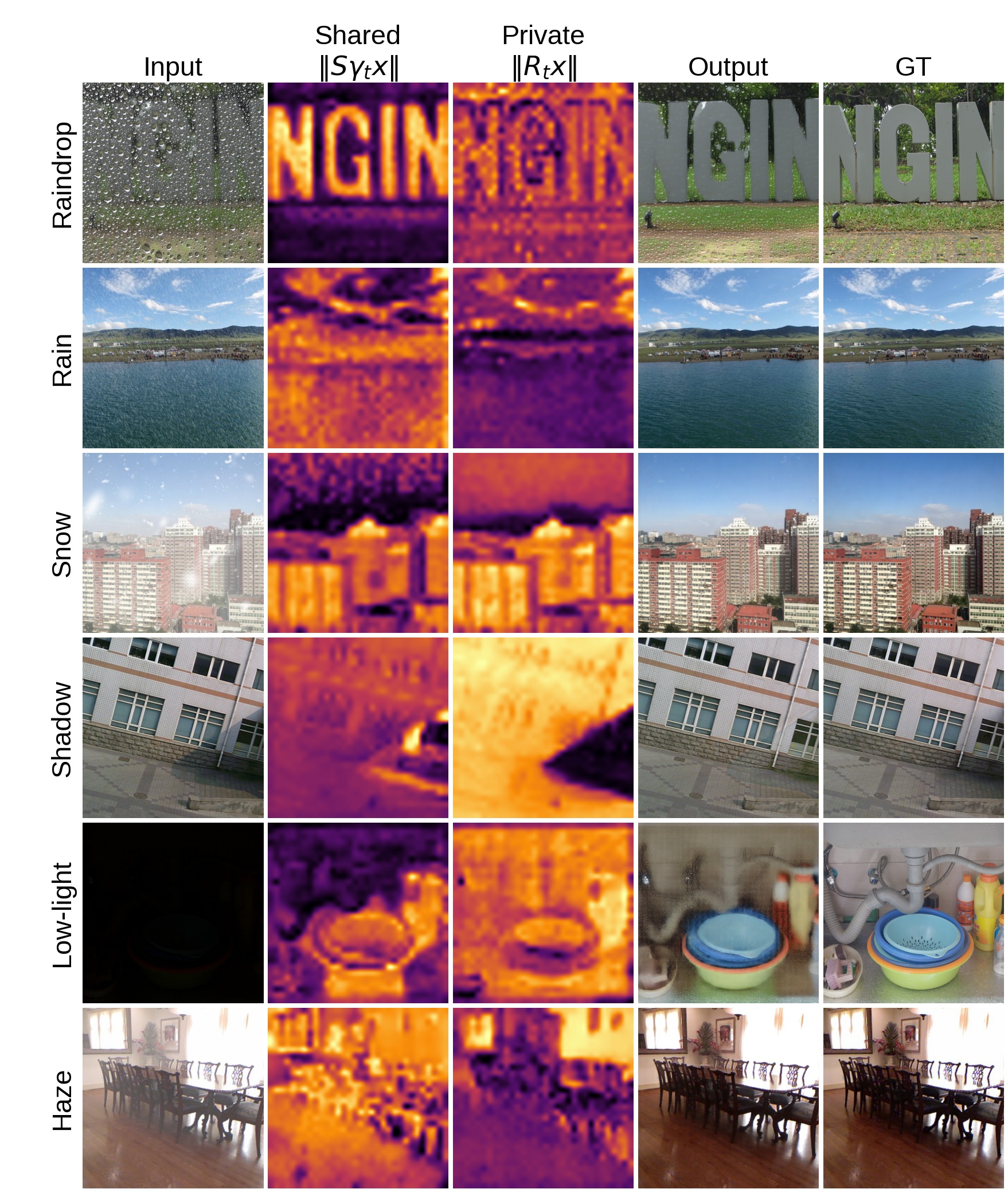}
\caption{Response of the shared part $\lVert S\gamma_t x\rVert$ and the
private part $\lVert R_t x\rVert$ of each task at every image location,
SD3.5 after 16 tasks. Brighter means a stronger response.}
\label{supp:fig:analysis}
\end{figure}

Each stored task has two parts, its coefficients on the shared atoms and
its private residual. To see what each part does, we record how strongly
each one responds at every image location, measured as the size of its
output at the attention layers of the SD3.5 model and averaged over the
sampling steps (Figure~\ref{supp:fig:analysis}). The two parts look at
different things. The shared part follows the structure of the scene,
such as the letters behind the raindrops, the outlines of the buildings
behind the snow and the bowls in the dark kitchen. The private part
spreads over the regions that are specific to the degradation, such as
the sky that snow and haze wash out, the whole area affected by the
shadow and the droplet texture on the glass. The residual therefore
carries what is specific to the degradation, while the shared part
responds to the image content itself.

% \section{Limitations}

% ========================================================================
\clearpage

\end{document}